\documentclass[preprint,12pt,authoryear,fleqn]{elsarticle}
\biboptions{round,sort}

\usepackage[margin=1in]{geometry}
\usepackage{amsmath,amsfonts,amssymb}
\usepackage{graphicx}
\usepackage{setspace}
\usepackage{tocloft}
\usepackage{lineno}
\usepackage{caption}
\usepackage{titlesec}
\usepackage{indentfirst}
\usepackage{charter}
\usepackage{float}
\usepackage{xr-hyper}
\usepackage[hidelinks]{hyperref}
\usepackage{tabularx}
\usepackage{booktabs}
\usepackage{array}
\usepackage{xcolor}
\usepackage{soul}
\definecolor{FieldEmbeddingHighlight}{RGB}{255,245,145}
\sethlcolor{FieldEmbeddingHighlight}

\makeatletter
\newcommand*{\addFileDependency}[1]{\typeout{(#1)}\@addtofilelist{#1}\IfFileExists{#1}{}{\typeout{No file #1.}}}
\makeatother

\makeatletter
\@namedef{r@stab:drainmod_parameters}{{S1}{3}{DRAINMOD parameters included in the genetic-algorithm calibration, with\ldots }{table.caption.1}{}}
\@namedef{r@sfig:pa_weir_management}{{S1}{4}{Weir management and cropping at the PA site, including the free drainage\ldots }{figure.caption.2}{}}
\@namedef{r@sfig:bl_weir_management}{{S2}{5}{Weir management and cropping at the BL site, including the free drainage\ldots }{figure.caption.3}{}}
\@namedef{r@sfig:wy_blocked_cv}{{S3}{6}{WY-blocked cross-validation design for the free-drainage (FD) and\ldots }{figure.caption.4}{}}
\@namedef{r@sfig:forecast_errors}{{S4}{7}{Distribution of normalized weather-forecast residuals}{figure.caption.5}{}}
\@namedef{r@sfig:two_year_evaluation}{{S5}{8}{Two-year rolling-origin evaluation and model-development schemes used\ldots }{figure.caption.6}{}}
\@namedef{r@ssec:direct_recursive}{{S1}{9}{}{section.1}{}}
\@namedef{r@sfig:bfd_direct_recursive}{{S6}{9}{Comparison between average performance of DNN's direct multi-horizon\ldots }{figure.caption.7}{}}
\@namedef{r@sfig:bcd_direct_recursive}{{S7}{10}{Comparison between average performance of DNN's direct multi-horizon\ldots }{figure.caption.8}{}}
\@namedef{r@sfig:pfd_direct_recursive}{{S8}{10}{Comparison between average performance of DNN's direct multi-horizon\ldots }{figure.caption.9}{}}
\@namedef{r@sfig:pcd_direct_recursive}{{S9}{11}{Comparison between average performance of DNN's direct multi-horizon\ldots }{figure.caption.10}{}}
\@namedef{r@ssec:noise_training}{{S2}{12}{}{section.2}{}}
\@namedef{r@sfig:bfd_noise_train_1d}{{S10}{12}{Sensitivity of the Direct model regularized with MMD to increasing\ldots }{figure.caption.11}{}}
\@namedef{r@sfig:bfd_noise_train_3d}{{S11}{13}{Sensitivity of the Direct model regularized with MMD to increasing\ldots }{figure.caption.12}{}}
\@namedef{r@sfig:bfd_noise_train_7d}{{S12}{13}{Sensitivity of the Direct model regularized with MMD to increasing\ldots }{figure.caption.13}{}}
\@namedef{r@sfig:bcd_noise_train_1d}{{S13}{14}{Sensitivity of the Direct model regularized with MMD to increasing\ldots }{figure.caption.14}{}}
\@namedef{r@sfig:bcd_noise_train_3d}{{S14}{14}{Sensitivity of the Direct model regularized with MMD to increasing\ldots }{figure.caption.15}{}}
\@namedef{r@sfig:bcd_noise_train_7d}{{S15}{15}{Sensitivity of the Direct model regularized with MMD to increasing\ldots }{figure.caption.16}{}}
\@namedef{r@sfig:pfd_noise_train_1d}{{S16}{15}{Sensitivity of the Direct model regularized with MMD to increasing\ldots }{figure.caption.17}{}}
\@namedef{r@sfig:pfd_noise_train_3d}{{S17}{16}{Sensitivity of the Direct model regularized with MMD to increasing\ldots }{figure.caption.18}{}}
\@namedef{r@sfig:pfd_noise_train_7d}{{S18}{16}{Sensitivity of the Direct model regularized with MMD to increasing\ldots }{figure.caption.19}{}}
\@namedef{r@sfig:pcd_noise_train_1d}{{S19}{17}{Sensitivity of the Direct model regularized with MMD to increasing\ldots }{figure.caption.20}{}}
\@namedef{r@sfig:pcd_noise_train_3d}{{S20}{17}{Sensitivity of the Direct model regularized with MMD to increasing\ldots }{figure.caption.21}{}}
\@namedef{r@sfig:pcd_noise_train_7d}{{S21}{18}{Sensitivity of the Direct model regularized with MMD to increasing\ldots }{figure.caption.22}{}}
\makeatother

\usepackage{tikz}
\usepackage{pgfplots}
\usepackage{float}
\usepgfplotslibrary{groupplots}
\usetikzlibrary{plotmarks}
\pgfplotsset{compat=1.18}
\usepackage{graphicx}

\titleformat{\section}
  {\normalfont\bfseries\fontsize{12}{14}\selectfont}
  {\thesection}{0.6em}{}

\titleformat{\subsection}
  {\normalfont\bfseries\fontsize{12}{14}\selectfont}
  {\thesubsection}{0.6em}{}

\titleformat{\subsubsection}
  {\normalfont\bfseries\fontsize{11}{13}\selectfont}
  {\thesubsubsection}{0.6em}{}

\titlespacing*{\section}{0pt}{2.0ex plus 0.5ex minus 0.2ex}{1.0ex}
\titlespacing*{\subsection}{0pt}{1.8ex plus 0.4ex minus 0.2ex}{0.8ex}
\titlespacing*{\subsubsection}{0pt}{1.5ex plus 0.3ex minus 0.2ex}{0.6ex}

\cftpagenumbersoff{figure}
\cftpagenumbersoff{table}

\newcommand{\keywords}[1]{\vspace{1ex}\noindent{\footnotesize\textbf{Keywords:} #1}\par
}

\newenvironment{manuscriptabstract}{\small
  \begin{center}\bfseries Abstract\end{center}\quotation
}{\endquotation
}

\newcommand{\papertitle}{Short-Term Forecasting of Subsurface Drainage Flow and Water-Table Depth Using Deep Learning}

\begin{document}

{\raggedright
{\bfseries\fontsize{16}{19}\selectfont \papertitle\par}
\vspace{18pt}

{\bfseries \fontsize{12}{14} \selectfont
Ashkan Tehrani$^{a}$,
Ramin Akbari$^{b}$,
Ehsan Ghane$^{a,*}$,
and Jiyoon Yi$^{a}$\par}
\vspace{6pt}

{\fontsize{10}{12}\selectfont
$^{a}$Michigan State University, Department of Biosystems and Agricultural Engineering,
East Lansing, MI 48824, USA\par
$^{b}$Michigan State University, Department of Computer Science and Engineering,
East Lansing, MI 48824, USA\par}
\vspace{12pt}
}

{\noindent \footnotesize\textbf{*}Corresponding author:  \href{mailto:ghane@msu.edu}{ghane@msu.edu} }

\begin{manuscriptabstract}

Accurate short-term forecasting of agricultural subsurface drainage flow and water-table depth (WTD) can support adaptive water management, yet the robustness of data-driven approaches under real-world constraints requires evaluation. The objective was to develop and evaluate a deep learning approach for predicting field hydrologic responses under free and controlled drainage (CD) conditions. A long short-term memory (LSTM)-based deep neural network (DNN) was developed for 1-, 3-, and 7-day prediction of flow and WTD using meteorological information and field observations from four southeastern Michigan fields. Performance was evaluated through cross-validation under ideal conditions using observed future weather inputs and compared with the process-based DRAINMOD model. Additional analyses examined forecast uncertainty, limited field-specific data, and information transfer among fields. Under ideal conditions, direct multi-horizon and sliding DNN formulations achieved comparable accuracy, while maximum mean discrepancy regularization improved average DNN performance. Under the evaluated configurations, the DNN generally outperformed DRAINMOD, with greater improvements for WTD. Mean Nash--Sutcliffe efficiency (NSE) for WTD ranged from 0.70--0.91 for DNN and 0.29--0.60 for DRAINMOD, while mean Kling--Gupta efficiency (KGE) ranges were 0.83--0.92 and 0.57--0.76, respectively. Flow predictions showed mean NSE ranges of 0.64--0.78 for DNN and 0.58--0.71 for DRAINMOD, with mean KGE ranges of 0.68--0.75 and 0.54--0.70, respectively. Weather-input uncertainty reduced DNN performance, particularly for sliding prediction and longer horizons, whereas noise-augmented training improved resilience to weather forecast errors. With two years of observations, allocating more data to training generally improved DNN performance, with the 1.5-year-training/0.5-year-validation scheme outperforming the 1-year-training/1-year-validation scheme. Pooling data across fields improved performance, approaching that of field-specific models trained on longer records. Overall, the DNN achieved strong performance with fewer input requirements, while multi-field learning and noise-augmented training improved robustness to data scarcity and forecast uncertainty, supporting future applications in adaptive drainage management decisions.

\end{manuscriptabstract}

\keywords{Water management, Controlled drainage, DRAINMOD, Long short-term memory, time-series forecasting}

\begin{spacing}{1}
\pagebreak

\section{Introduction}
\label{sect:intro}

Subsurface drainage systems are widely used in temperate humid regions to remove excess soil water and maintain soil conditions favorable for agricultural production \citep{Blann2009, Ghane2016Comparison}. By regulating soil-water conditions, these systems influence field trafficability, crop productivity, soil-water availability, and the transport of water and nutrients from agricultural fields to downstream ecosystems \citep{evans1999effects,Istok1983,King2014,Williams2015}. Despite their agronomic benefits, conventional subsurface drainage systems can contribute to downstream water-quality concerns by facilitating nutrient transport from agricultural fields to receiving water bodies \citep{Boyce1987,Jaynes2001}. Conservation drainage practices, particularly controlled drainage (CD), have therefore been developed to regulate flow (drainage discharge) and water-table depth (WTD) through management of the outlet elevation \citep{TEHRANI2026}. Effective management of CD systems requires an understanding of their hydrologic response to meteorological conditions, antecedent soil-water status, and drainage management \citep{Miller2022,Shedekar2021,Skaggs2010,Williams2015}. In this context, reliable short-term prediction of drainage flow and WTD could provide advance information on field hydrologic conditions and serve as a foundation for future forecast-informed adaptive CD management.

Process-based models have traditionally been used to simulate the hydrologic response of subsurface-drained agricultural fields. Among these models, DRAINMOD has been extensively applied to simulate flow, WTD dynamics, and nutrient transport under a range of soil, climatic, and drainage-management conditions \citep{Dialameh2025,Youssef2018,Youssef2005, Ghane&Askar2021}. A major advantage of process-based models is their explicit representation of the processes governing water movement, which allows model parameters and responses to be interpreted in relation to the physical characteristics of the system \citep{NOROUZI2026}. However, their application generally requires detailed characterization of soil hydraulic properties, drainage-system characteristics, boundary conditions, and management practices. Model performance may also depend strongly on calibration and validation against field observations \citep{Skaggs2012}. Consequently, obtaining site-specific information and calibrating and validating these models can be time- and resource-intensive, particularly across multiple fields with differing hydrologic characteristics.

Data-driven modeling provides an alternative approach in which relationships between hydrologic responses and their controlling variables are learned directly from observations. Machine-learning (ML) methods have received increasing attention in hydrology because of their ability to represent complex and nonlinear relationships without explicitly parameterizing the underlying physical processes \citep{Arajo2023, Norouzi2026_Physics_informed}. Regression-based ML approaches have been successfully applied to streamflow, water-level, and other hydrologic predictions \citep{Li2019,Truong2021,AdliZakaria2023}. For example, random forest models have been used to forecast streamflow from antecedent streamflow and meteorological variables \citep{Moges2024} and to predict tile-drainage flow using meteorological, soil, and landscape characteristics \citep{Motarjemi2021}. However, conventional ML approaches may require substantial feature engineering to represent temporal dependencies and can be limited in capturing the persistence and autocorrelation inherent in hydrologic time series \citep{Mosavi2018}.

Deep-learning (DL) approaches provide additional capability for representing temporal relationships in hydrologic systems. Recurrent neural networks incorporate information from preceding time steps when predicting subsequent responses, while long short-term memory (LSTM) networks are designed to retain relevant information over longer sequences. This capability is particularly relevant to subsurface drainage systems, where flow and WTD depend not only on current meteorological conditions but also on antecedent soil-water conditions and previous hydrologic responses. LSTM-based models have demonstrated strong predictive performance across a range of hydrologic applications and have compared favorably with conventional statistical and process-based approaches \citep{Arsenault2023,Ghimire2021,Gholizadeh2023,Kratzert2018}. Their ability to represent temporal dependencies and nonlinear hydrologic relationships has contributed to their increasing application to hydrologic time-series prediction \citep{Arsenault2023,Latif2023,Sit2020}.

The potential of DNNs for hydrologic forecasting has been demonstrated across different prediction horizons and hydrologic systems. LSTM-based and hybrid recurrent models have been applied successfully to streamflow and water-level forecasting using antecedent hydrologic states and meteorological inputs. \citet{Ghimire2021} applied a CNN--LSTM model for streamflow forecasting, while \citet{Kashem2024} evaluated recurrent architectures for river-water-level prediction over multiple forecast horizons. \citet{Parisouj2022} demonstrated the applicability of an LSTM-based approach to 1-day-ahead streamflow forecasting, and \citet{vu2023large} extended LSTM-based discharge prediction to longer forecast horizons. Collectively, these studies demonstrate the capability of DNNs to represent complex hydrologic dynamics and generate predictions across multiple lead times, highlighting their potential for applications requiring advance information on future hydrologic conditions.

Despite the increasing application of ML and DL in hydrology, most studies have focused on rivers, watersheds, or relatively large spatial domains, whereas applications to field-scale subsurface drainage systems remain limited \citep{Grenon2022,Motarjemi2021,Ritter2025}. Field-scale drainage systems exhibit distinct behavior because flow and WTD can respond rapidly to precipitation, antecedent wetness, and drainage management. These characteristics are particularly important under CD, where outlet management introduces an additional influence on field hydrologic responses. Developing reliable short-term predictions under CD conditions is therefore an important step toward forecast-informed drainage management. Evaluating predictive performance under both FD and CD conditions can also help establish the applicability of DNNs across different drainage conditions. However, field-scale monitoring records are commonly shorter and more limited than watershed-scale datasets, increasing the need to evaluate whether data-driven models can provide reliable predictions from relatively limited observations.

Important uncertainties remain regarding the practical application of DNNs to agricultural subsurface drainage systems. Their predictive capability for short-term field-scale flow and WTD has received limited evaluation across different drainage-management conditions, and relatively little information is available on how DNN performance compares with established process-based drainage models such as DRAINMOD.  Before DNN predictions can be considered for use in forecast-informed CD management, their accuracy and robustness should first be established under conditions representative of practical applications. Such applications rely on future meteorological inputs from weather forecasts, introducing uncertainty that is absent when measured future weather is used. Limited field-specific observations may further constrain model development and reliability. Therefore, evaluating DNN performance under both ideal and realistic input conditions, as well as under limited data availability, is necessary to determine their potential as a forecasting component of future adaptive CD management systems.

Accordingly, the overall goal of this study was to develop and evaluate an LSTM-based DNN for short-term prediction of drainage flow and WTD under FD and CD conditions. Such predictions could provide advance information relevant to drainage management and serve as a foundation for forecast-informed adaptive CD management. The objectives were to: (1) evaluate the predictive performance of the DNN for 1-, 3-, and 7-day forecast horizons under alternative model-development and training schemes and compare its performance with the process-based DRAINMOD model; and (2) assess the robustness of DNN predictions under conditions representative of practical applications, particularly meteorological forecast uncertainty and limited field-specific observations. Rather than evaluating specific outlet-management strategies, this study focuses on establishing the predictive capability and robustness of DNN-based forecasting for field-scale subsurface drainage systems, providing a foundation for the development of practical data-driven tools to support future adaptive agricultural water-management decisions.

\section{Material and methods}
\label{sec:materials_methods}

\subsection{Site descriptions and management}

\begin{figure}[H]
    \centering
    \includegraphics[width=0.9\linewidth]{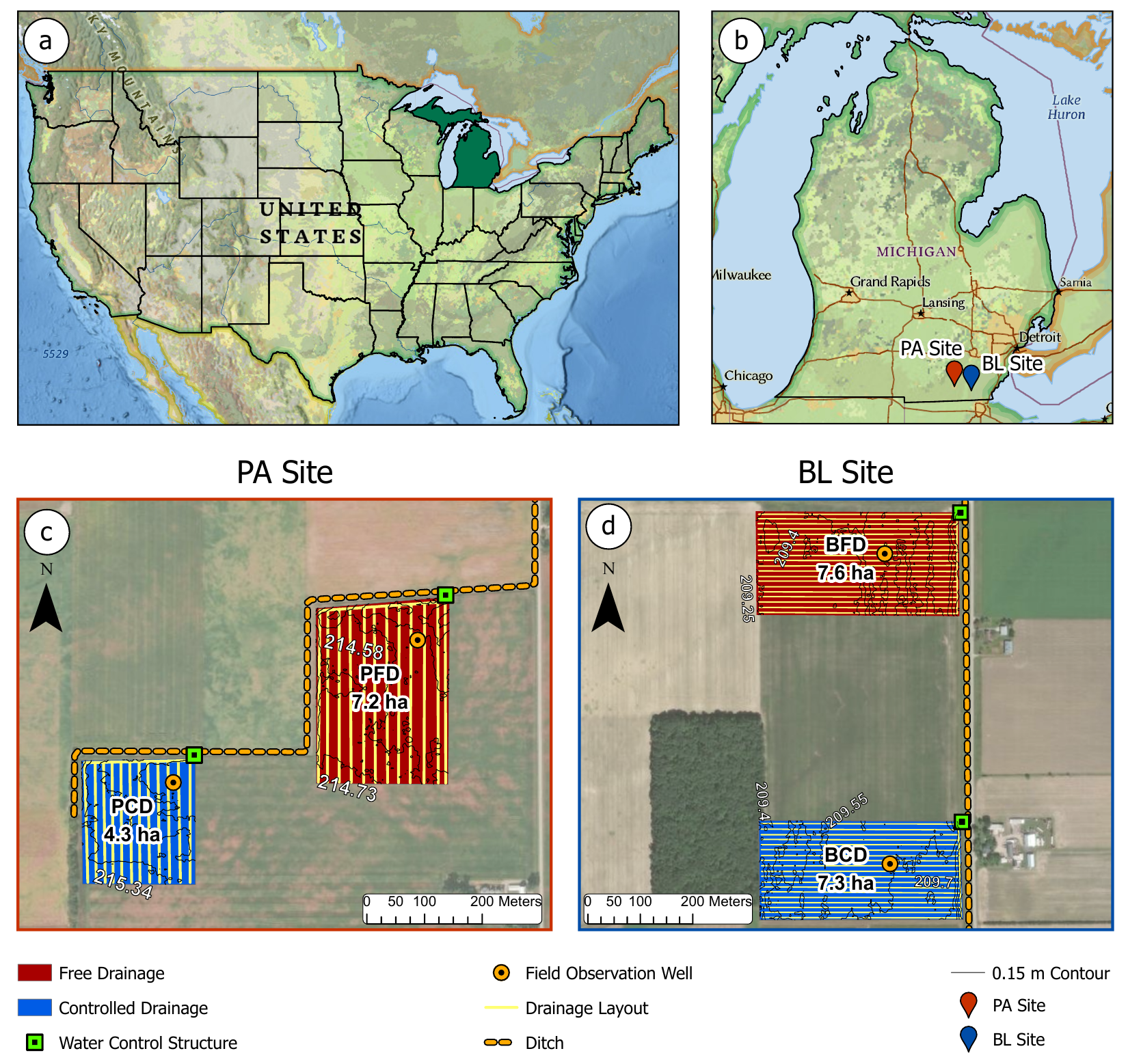}
    \caption{Study-site locations and drainage field layouts. (a) Michigan within the United States, (b) locations of the PA and BL sites in southeastern Michigan, (c) PA site with free drainage (PFD) and controlled drainage (PCD) fields, and (d) BL site with free drainage (BFD) and controlled drainage (BCD) fields.}
    \label{fig:fig1}
\end{figure}

The study was conducted at two on-farm experimental sites, designated PA and BL, located in Lenawee County in southeastern Michigan, USA (Figure~\ref{fig:fig1}). Each site consisted of one free-drainage (FD) field and one CD field.

At the PA site, the FD field (PFD) and CD field (PCD) covered 7.24 and 4.30 ha, respectively. The dominant soil profile in both fields consisted of sandy loam from the soil surface to a depth of approximately 90 cm, underlain sequentially by loamy sand and loam. The restrictive layer occurred at an average depth of 160 cm. Both fields had slopes of less than 1\%, an average drain spacing of 15 m, and an average drain depth of 82 cm. The drainage systems discharged into a trapezoidal ditch. The cropping system followed corn (\textit{Zea mays} L.) - soybean (\textit{Glycine max} L.) rotation, with commercial fertilizer applied using variable-rate technology (VRT). Additional information on PA site is available in \citet{TEHRANI2026}.

At the BL site, the FD field (BFD) and CD field (BCD) covered 7.6 and 7.3 ha, respectively. Both fields had slopes of less than 1\%, an average drain spacing of 10 m, and an average drain depth of 82 cm. The soil profile was characterized by a relatively uniform clay loam texture, with the restrictive layer occurring at an average depth of 170 cm. The cropping system was similar to that at the PA site and consisted of a corn--soybean rotation. Further details regarding the BL experimental sites are available in \citet{Dialameh2025}.

Agronomic management and monitoring periods were organized by water year (WY), defined as the period from October 1 through September 30 of the following calendar year. Field monitoring began at the start of WY 2019 on October 1, 2018, when all four fields were operated under FD conditions. Controlled drainage was subsequently implemented in the BCD and PCD fields on May 1, 2020, while the BFD and PFD fields remained under FD management. The weir depths at the control structures of the BCD and PCD fields were adjusted to retain drainage water for extended periods. These depths were measured relative to the ground surface near the field edge, close to the control structures. The structures were periodically lowered to allow free drainage and facilitate field operations, particularly during spring and fall. Monitoring continued through the end of WY 2025 on September 30, 2025. Detailed weir-management records for PA and BL sites are available in Supplementary Figures~\ref*{sfig:pa_weir_management} and ~\ref*{sfig:bl_weir_management}, respectively.

\subsection{Data collection and measurements}
Hourly air temperature and precipitation data were recorded using microclimate sensor suite ATMOS-41 (METER Group, Inc.) located at both BL and PA sites. Subsequently, daily precipitation and minimum and maximum air temperature were derived from the hourly data.

Hourly drainage discharge was measured using two complementary methods to cover low- and high-flow conditions. A sharp-crested 45-degree V-notch weir (manufactured by Agri Drain Crop.) was used when flow remained within the capacity of the V-notch and the downstream water level did not exceed the height of the V-notch apex. Hourly water head within the V-notch weir was measured using a HYDROS-21 water-level sensor (produced by METER Group), and drainage discharge was calculated using the calibrated V-notch equation of \citet{Shokrana2021}. When flow exceeded the V-notch capacity or the downstream water level surpassed the height of the V-notch apex, hourly drainage discharge was measured using a TIENET-350 area-velocity sensor (manufactured by Teledyne ISCO) positioned inside the drainage outlet pipe downstream of the control structure.

Hourly WTD was monitored using HYDROS-21 sensors installed in observation wells located midway between lateral drains in each field, as illustrated in Figure~\ref{fig:fig1}. Finally, the hourly drainage discharge and WTD data were converted to daily values for model development.

\subsection{Modeling framework and prediction targets}
\label{sec:modeling_framework}

Two modeling approaches were evaluated for short-term prediction of field-scale drainage flow and WTD: an LSTM-based deep neural network (DNN) and the process-based DRAINMOD model. Both models were evaluated at 1-, 3-, and 7-day forecast horizons using identical target definitions. These horizons were selected to represent immediate, intermediate, and weekly forecasting periods relevant to field-scale water management. The 1-day horizon represents the near-term hydrologic response, while the 3-day horizon provides additional lead time for short-term management decisions. The 7-day horizon extends the prediction period to a weekly planning scale and provides a more challenging assessment of model performance as meteorological forecast uncertainty increases. Longer horizons were not considered because increasing uncertainty in precipitation and temperature forecasts would be expected to further increase uncertainty in the resulting flow and WTD predictions.

For each reference day (\(t\)), drainage flow was normalized by field area and expressed as cumulative drainage depth over the prediction horizon, whereas WTD was represented by the mean WTD over the same period:
\begin{align}
Q_{H,t} &= \sum_{j=1}^{H} q_{t+j},
\qquad H\in\{1,3,7\},
\label{eq:flow_target}\\
W_{H,t} &= \frac{1}{H}\sum_{j=1}^{H} w_{t+j},
\qquad H\in\{1,3,7\},
\label{eq:wtd_target}
\end{align}

where \(Q_{H,t}\) is the cumulative drainage depth and \(W_{H,t}\) is the mean WTD over the \(H\)-day prediction horizon following reference day \(t\); \(q_{t+j}\) and \(w_{t+j}\) are the daily drainage flow (drainage volume per unit field area) and WTD on day \(t+j\), respectively; and \(j\) is the day index within the prediction horizon. For \(H=1\), the equations correspond directly to drainage flow and WTD on day \(t+1\). For the 3- and 7-day horizons, cumulative drainage flow represents the total drainage volume expected over the forecast period, whereas mean WTD represents the average field water-table condition during that period. The same target definitions were applied to both DNN and DRAINMOD to enable direct comparison between the two modeling approaches.

\begin{figure}[H]
\centering
\includegraphics[width=\textwidth]{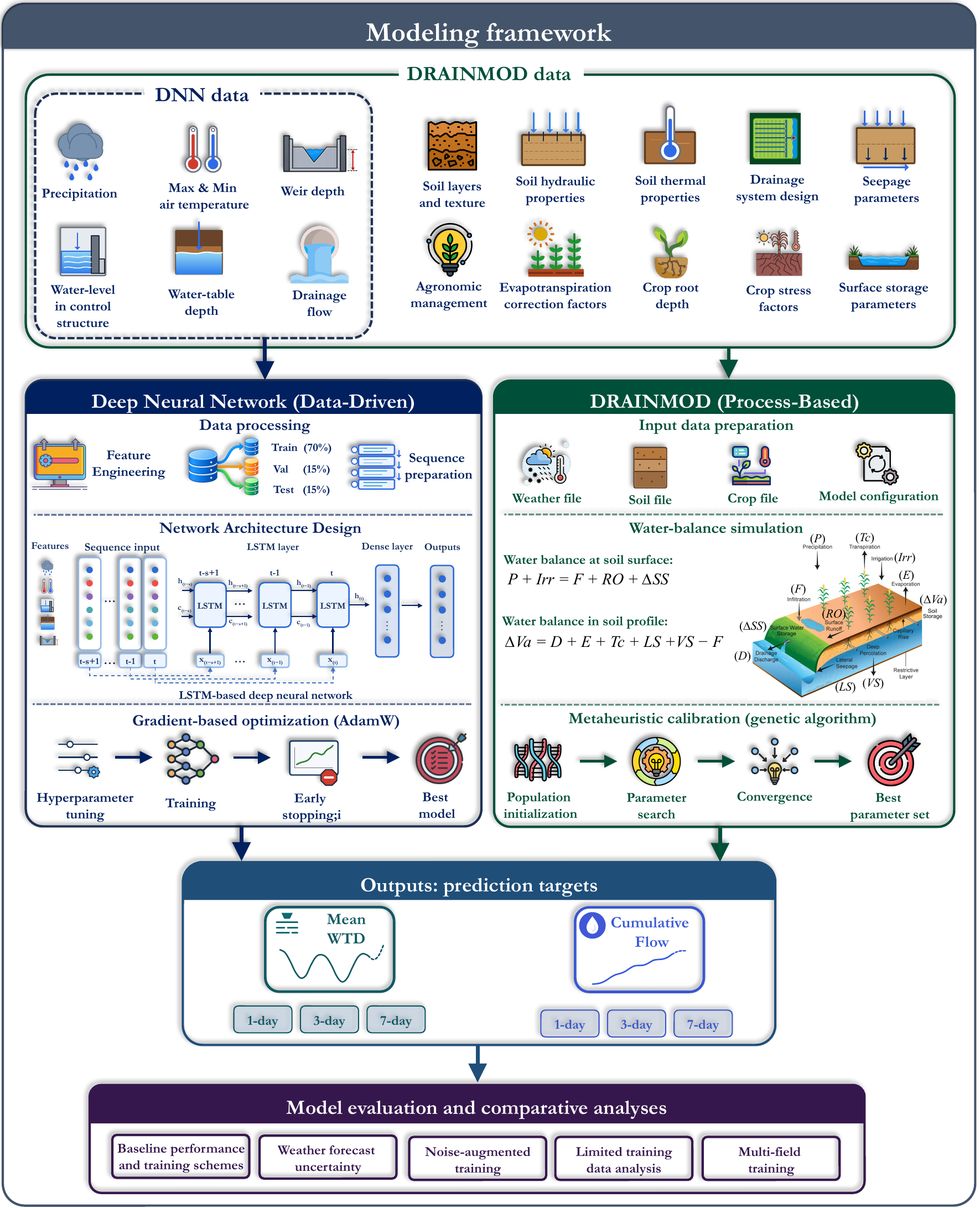}
\caption{Overview of modeling framework for short-term prediction of drainage flow and water-table depth (WTD) using deep neural network (DNN) and DRAINMOD.}
\label{fig:modeling_framework}
\end{figure}

The analysis was organized into an ideal-condition evaluation followed by experiments representing constraints expected in operational applications (real-world conditions). Under ideal conditions, measured meteorological observations for future days were supplied to the DNN as future-weather inputs. The real-world experiments subsequently evaluated sensitivity to weather-forecast uncertainty, performance with only two years of field data, and training a multi-field DNN from pooled data across fields. The overall modeling framework is summarized in Figure~\ref{fig:modeling_framework}.

\subsection{Model performance metrics}
\label{sec:performance_metrics}

Model performance was evaluated using mean absolute error (MAE), Nash--Sutcliffe efficiency (NSE), percent bias (PBIAS), and Kling--Gupta efficiency (KGE):
\begin{align}
\mathrm{MAE} &=
\frac{1}{n}\sum_{i=1}^{n}\left|P_i-O_i\right|,
\label{eq:mae_new}\\
\mathrm{NSE} &=
1-
\frac{\sum_{i=1}^{n}(P_i-O_i)^2}
{\sum_{i=1}^{n}(O_i-\bar{O})^2},
\label{eq:nse_new}\\
\mathrm{PBIAS} &=
100\,
\frac{\sum_{i=1}^{n}(P_i-O_i)}
{\sum_{i=1}^{n}O_i},
\label{eq:pbias_new}\\
\mathrm{KGE} &=
1-\sqrt{(r-1)^2+(\alpha-1)^2+(\beta-1)^2},
\label{eq:kge_new}
\end{align}

where \(O_i\) and \(P_i\) are the observed and predicted values, respectively; \(n\) is the number of observations; \(\bar{O}\) is the mean observed value; \(r\) is the linear correlation coefficient; \(\alpha\) is the variability ratio; and \(\beta\) is the mean ratio. Positive PBIAS values indicate overall overprediction and negative values indicate underprediction. Missing observed target values were excluded pairwise from metric calculations. The four metrics were selected to characterize complementary aspects of predictive performance, including absolute prediction error, reproduction of observed variability, systematic bias, and overall agreement \citep{Moriasi2015,Skaggs2012,Abdalaal2026,Youssef2021}.

For qualitative interpretation, model performance can be classified, as excellent, good, or acceptable according to the following thresholds. For daily WTD, the corresponding MAE ranges were \(<10\), \(10\text{--}<15\), and \(15\text{--}<20\) cm, and the NSE ranges were \(>0.75\), \(>0.60\text{--}0.75\), and \(>0.40\text{--}0.60\), respectively. For daily drainage flow, the same NSE ranges were used. The corresponding KGE ranges were \(\geq0.70\), \(0.60\text{--}<0.70\), and \(0.50\text{--}<0.60\), while the PBIAS ranges for drainage flow were within \(\pm2.5\%\), between \(\pm2.5\%\) and \(\pm15\%\), and between \(\pm15\%\) and \(\pm35\%\), respectively \citep{Moriasi2015,Skaggs2012,Abdalaal2026,Youssef2021}.

\subsection{Data availability and WY-blocked cross-validation}
\label{sec:wy_cv}

The available modeling record differed between the FD and CD fields. For the FD fields (BFD and PFD), data were available from October 1, 2018 through September 30, 2025, corresponding to WY 2019 through WY 2025 and providing seven WYs. For the CD fields (BCD and PCD), CD data were available from October 1, 2019, through September 30, 2025, corresponding to WY 2020 through WY 2025 and providing six WYs.

WY-blocked cross-validation was performed to keep training, validation, and test years separate and evaluate model performance on independent, held-out water years (Supplementary Figure~\ref*{sfig:wy_blocked_cv}). For the FD fields, each fold used five WYs for model training, one WY for validation, and one WY for testing (5--1--1), resulting in 42 folds per field. For the CD fields, each fold used four WYs for model training, one WY for validation, and one WY for testing (4--1--1), resulting in 30 folds per field. These WY-blocked partitions correspond approximately to 70\% training, 15\% validation, and 15\% testing. All feasible combinations of validation and test WYs were evaluated. The validation WY was used for model and parameter-set selection, whereas the test WY remained independent and was excluded from all model-development and selection procedures. Because multiple cross-validation folds shared the same test WY while differing in the validation WY, these folds were not treated as statistically independent test periods when summarizing performance variability. For each field, model configuration, forecast horizon, and performance metric, results from folds sharing the same test WY were first averaged.

\subsection{DNN model development}
\label{sec:dnn_methods}

\subsubsection{Input preparation and standardization}
\label{sec:dnn_inputs}

Daily predictor variables consisted of meteorological variables and field-state information available at the forecast issue time. The meteorological predictors included precipitation and maximum and minimum air temperature. Hydrologic state information included the monitored water-level in upstream chamber of control structure  and WTD variables used for each field, and weir depth was additionally included for the CD fields to represent drainage-management conditions. Future meteorological inputs were constructed to match the prediction targets: 1-day-ahead precipitation and temperature were represented by their daily values, whereas 3- and 7-day precipitation were represented as cumulative totals and maximum and minimum air temperature were represented as averages over the corresponding future periods. Thus, the model received both antecedent field conditions and weather information describing the prediction period.

Both predictors and targets were standardized independently within each WY-blocked cross-validation fold using the mean and standard deviation calculated from the training data only:
\begin{equation}
x^{*}=\frac{x-\mu_{\mathrm{tr}}}{s_{\mathrm{tr}}},
\label{eq:zscore_new}
\end{equation}
where \(x\) is the original predictor or target value, \(x^{*}\) is its standardized value, and \(\mu_{\mathrm{tr}}\) and \(s_{\mathrm{tr}}\) are the corresponding training-set mean and standard deviation, respectively. The same training statistics were applied to the validation and test data, and model predictions were transformed back to the original units before calculating performance metrics. Missing WTD values in the input predictors were replaced with the maximum standardized WTD value from the training set, whereas missing WTD targets were excluded from loss and performance-metric calculations. Input sequences were constructed only from consecutive daily observations within the same WY. Samples were excluded if the historical input sequence or the subsequent prediction window, including future meteorological inputs and targets, crossed a WY boundary or contained a date gap. The six evaluated forecast targets were flow and WTD at 1, 3, and 7 days, with the 3- and 7-day targets defined by Eqs.~\ref{eq:flow_target} and~\ref{eq:wtd_target}. The input-sequence length was treated as a tunable hyperparameter rather than fixed a priori, as described in Section~\ref{sec:dnn_hyperparameter_tuning}.

\subsubsection{Network architecture design and training}
\label{sec:dnn_architecture_methods}

\begin{figure}[H]
    \centering
    \includegraphics[width=\linewidth]{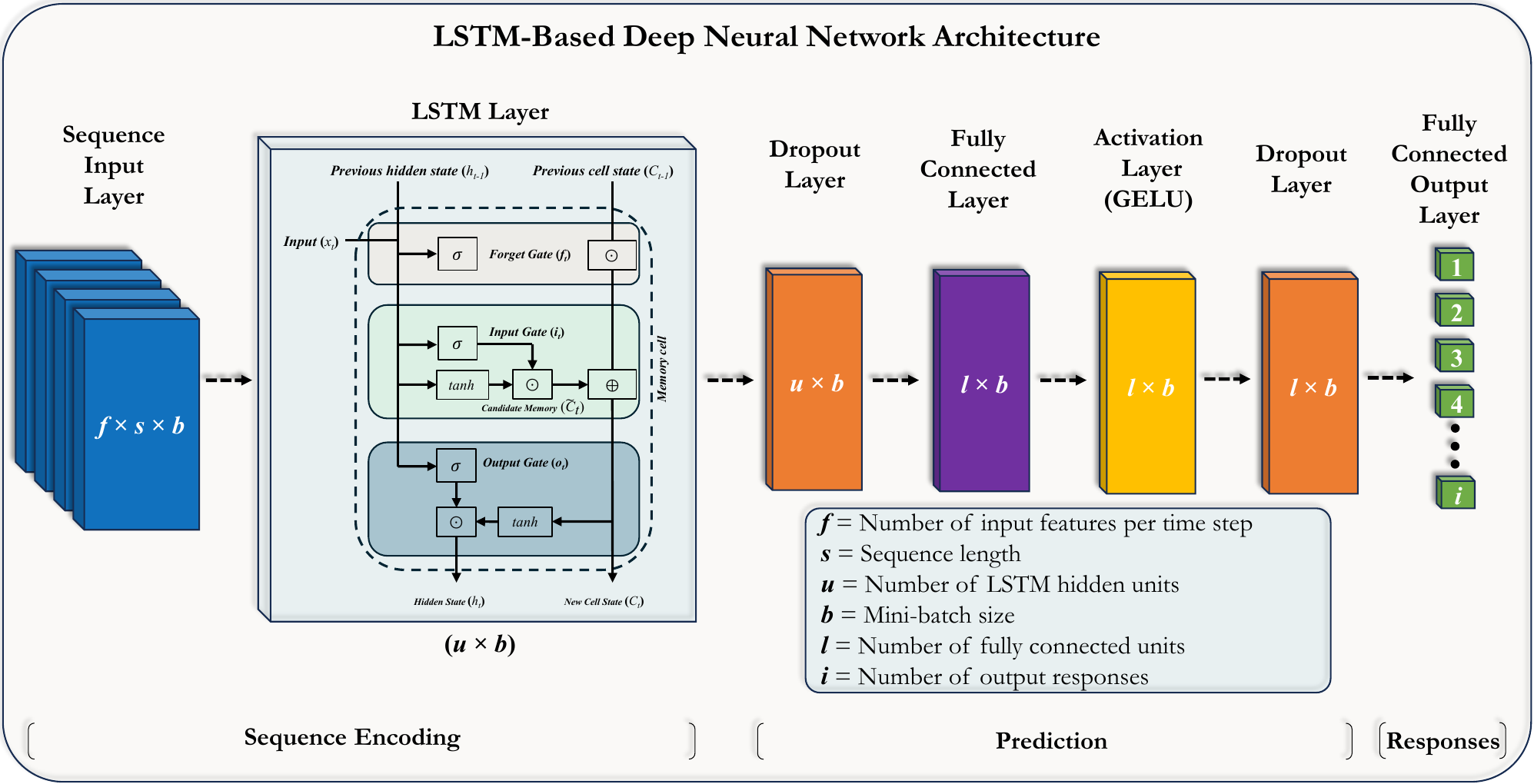}
    \caption{LSTM-based deep neural network architecture. Input features and layer dimensions vary among model configurations.}
    \label{fig:dnn_architecture}
\end{figure}

An LSTM-based DNN was developed as LSTM units are designed to retain temporal information in sequential data \citep{Hochreiter1997}. The same layer sequence was retained across fields and modeling experiments, while the principal architecture hyperparameters were selected separately using the full-factorial hyperparameter grid search. The network consisted of a sequence input layer, LSTM layer with last-step output, dropout layers, fully connected layers, and Gaussian error linear unit (GELU) activation layer (Figure~\ref{fig:dnn_architecture}). 

The input-sequence length, number of LSTM hidden units, and number of neurons in the fully connected hidden layer were treated as tunable hyperparameters. The evaluated search space and fixed training settings are summarized in Table~\ref{tab:dnn_hyperparameters}. Model weights and biases were optimized using AdamW, and validation MSE was used for early stopping and selection of the best network state. The models were implemented using the MATLAB Deep Learning Toolbox (MATLAB R2025b).

\begin{table}[H]
\centering
\caption{Deep neural network hyperparameter search space and fixed training settings.}
\label{tab:dnn_hyperparameters}
\small
\begin{tabular}{ll}
\hline
Setting & Value \\
\hline
Input sequence length, \emph{s} & \(\{2,4,6,8,10\}\) days; grid searched \\
LSTM hidden units, \emph{u} & \(\{32,64,128,256\}\); grid searched \\
Fully connected units, \emph{l} & \(\{32,64,128,256\}\); grid searched \\
LSTM output mode & Last \\
Activation function & GELU \\
Dropout rate & 0.2 \\
Optimizer & AdamW \\
Learning rate & \(1\times10^{-3}\) \\
Gradient decay & 0.9 \\
Squared-gradient decay & 0.999 \\
Decoupled weight-decay coefficient & 1.0 \\
Maximum epochs & 1000 \\
Mini-batch size, \emph{b} & 64 \\
Early-stopping patience & 100 epochs \\
Early-stopping criterion & Mean squared error of validation set\\
Hyperparameter-selection criterion & Four-metric validation score (Eq.~\ref{eq:dnn_hyperparameter_selection}) \\
\hline
\end{tabular}
\end{table}

\subsubsection{Hyperparameter tuning and model selection}
\label{sec:dnn_hyperparameter_tuning}

A full-factorial hyperparameter grid search was conducted to optimize the principal DNN architecture hyperparameters. The search space included five input-sequence lengths, four LSTM hidden units, and four fully connected units, resulting in 80 candidate configurations (Table~\ref{tab:dnn_hyperparameters}). Each configuration was trained using an identical optimization procedure. Within each candidate configuration, validation MSE in the standardized target space was used for early stopping and identification of the best-performing network epoch. Selection of the optimal hyperparameter configuration was subsequently based on a composite validation score derived from MAE, absolute PBIAS, NSE, and KGE, as defined in Section~\ref{sec:performance_metrics}.

For each candidate configuration \(j\), the validation values of the four performance metrics were averaged across the prediction targets, with MAE first scaled by the corresponding target's training-set standard deviation. The resulting averaged metrics are denoted by \(\overline{\mathrm{MAE}}_j\), \(\overline{|\mathrm{PBIAS}|}_j\), \(\overline{\mathrm{NSE}}_j\), and \(\overline{\mathrm{KGE}}_j\).
To place the four metrics on a common scale and preserve their respective optimization directions, min--max normalization was applied across the candidate configurations within each WY-blocked cross-validation fold. For MAE and absolute PBIAS, for which lower values indicate better performance, the normalized score was calculated as
\begin{equation}
s^{\mathrm{low}}_{m,j}
=
\frac{\bar{m}_j-\bar{m}_{\min}}
{\bar{m}_{\max}-\bar{m}_{\min}},
\qquad m\in\{\mathrm{MAE},|\mathrm{PBIAS}|\},
\label{eq:dnn_score_lower}
\end{equation}
whereas NSE and KGE, for which higher values indicate better performance, were transformed as
\begin{equation}
s^{\mathrm{high}}_{m,j}
=
\frac{\bar{m}_{\max}-\bar{m}_j}
{\bar{m}_{\max}-\bar{m}_{\min}},
\qquad m\in\{\mathrm{NSE},\mathrm{KGE}\}.
\label{eq:dnn_score_higher}
\end{equation}

Here, \(m\) denotes a performance metric, \(j\) indexes the candidate hyperparameter configurations, and \(\bar{m}_j\) is the corresponding averaged validation metric. The terms \(\bar{m}_{\min}\) and \(\bar{m}_{\max}\) represent the minimum and maximum averaged values of metric \(m\) across all candidate configurations within the same cross-validation fold. The normalized scores \(s_{m,j}^{\mathrm{low}}\) and \(s_{m,j}^{\mathrm{high}}\) correspond to metrics for which lower and higher original values indicate better performance, respectively.
Under these transformations, lower normalized values represent better validation performance for all four metrics. The normalized metric scores were assigned equal weight and summed to obtain the composite validation score ($S_{\mathrm{val},j}$):
\begin{equation}
S_{\mathrm{val},j}
=
s_{\mathrm{MAE},j}
+
s_{|\mathrm{PBIAS}|,j}
+
s_{\mathrm{NSE},j}
+
s_{\mathrm{KGE},j}.
\label{eq:dnn_validation_score}
\end{equation}

where \(s_{m,j}\) denotes the corresponding normalized score calculated using Eq.~\ref{eq:dnn_score_lower} or Eq.~\ref{eq:dnn_score_higher}, depending on the metric.
The candidate configuration yielding the minimum composite score was selected independently within each WY-blocked cross-validation fold:
\begin{equation}
\boldsymbol{\theta}^{*}
=
\underset{\boldsymbol{\theta}_j}{\operatorname{arg\,min}}\;
S_{\mathrm{val},j}.
\label{eq:dnn_hyperparameter_selection}
\end{equation}

where \(\boldsymbol{\theta}_j\) represents the hyperparameter configuration consisting of input-sequence length, LSTM hidden units, and fully connected units, and \(\boldsymbol{\theta}^{*}\) is the configuration yielding the lowest composite validation score.
This multi-metric criterion incorporated complementary aspects of predictive performance, including absolute error magnitude, systematic bias, reproduction of observed variability, and overall agreement. Validation MSE remained the criterion for early stopping and best-epoch selection within each candidate configuration, whereas the composite four-metric score was used to select the final hyperparameter configuration.

\subsubsection{Direct multi-horizon and sliding one-step prediction}
\label{sec:direct_recursive_methods}

\begin{figure}[H]
    \centering
    \includegraphics[width=\textwidth]{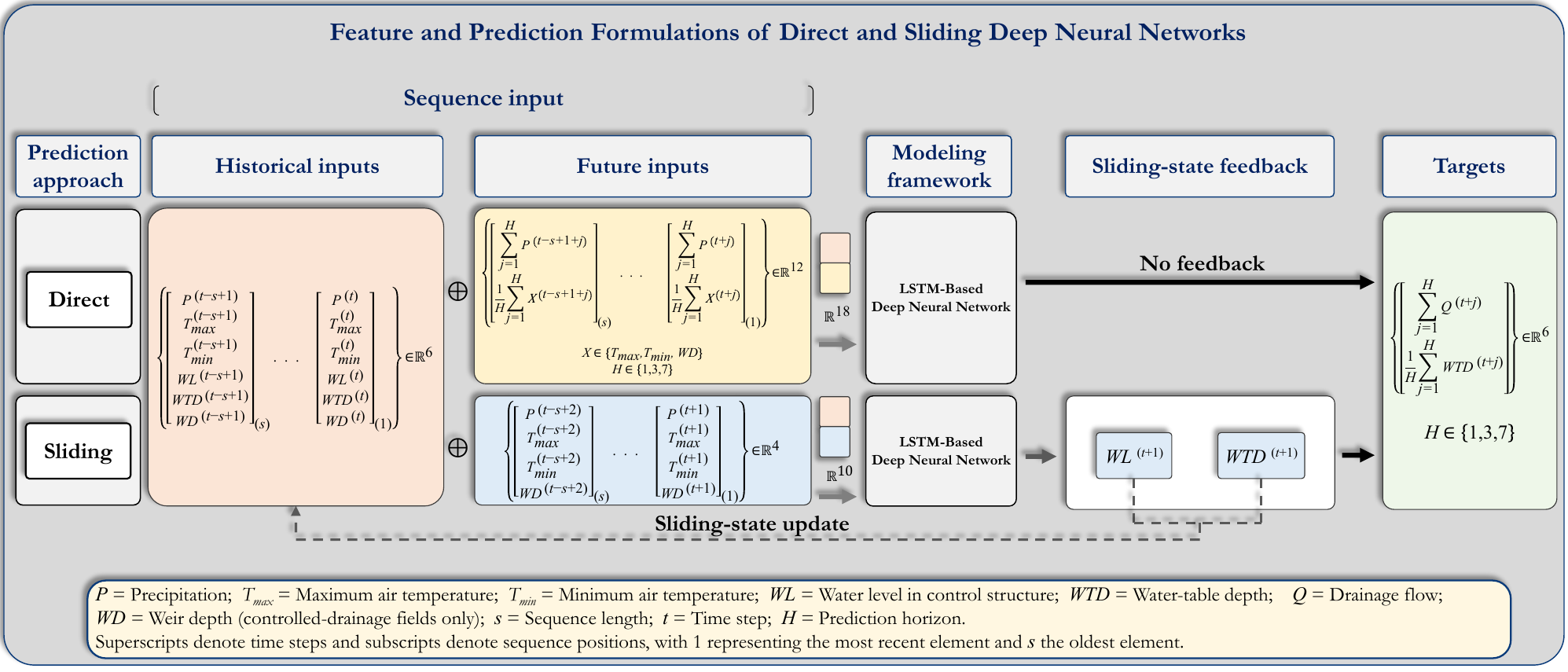}
    \caption{Summary of the feature and prediction formulations of the direct multi-horizon and sliding one-step deep neural networks.}
    \label{fig:direct_recursive_features}
\end{figure}

Two forecast formulations were evaluated. In the direct multi-horizon formulation, separate outputs represented the desired 1-, 3-, and 7-day flow and WTD targets, allowing each forecast horizon to be estimated directly from the predictor sequence. In the sliding one-step formulation, the model first generated 1-day-ahead flow, water level in upstream chamber of the control structure, and WTD predictions. These predictions were then supplied as inputs information for the next forecast step, and the procedure was repeated until the desired horizon was reached. The resulting daily sliding one-step predictions were summed for multi-day flow and averaged for multi-day WTD so that the sliding one-step outputs were evaluated using the same target definitions as the direct multi-horizon model. The direct multi-horizon formulation avoids propagation of predicted states between forecast steps, whereas the sliding one-step formulation provides a continuous daily trajectory of future flow and WTD. For the CD fields, future weir depth was treated as a prescribed management input, with the recorded weir settings used to represent the future management schedule. The feature engineering and target definitions for the two approaches are summarized in Figure~\ref{fig:direct_recursive_features}.

\subsubsection{Maximum mean discrepancy regularization}
\label{sec:dnn_mmd_methods}

\begin{figure}[H]
    \centering
    \includegraphics[width=\textwidth]{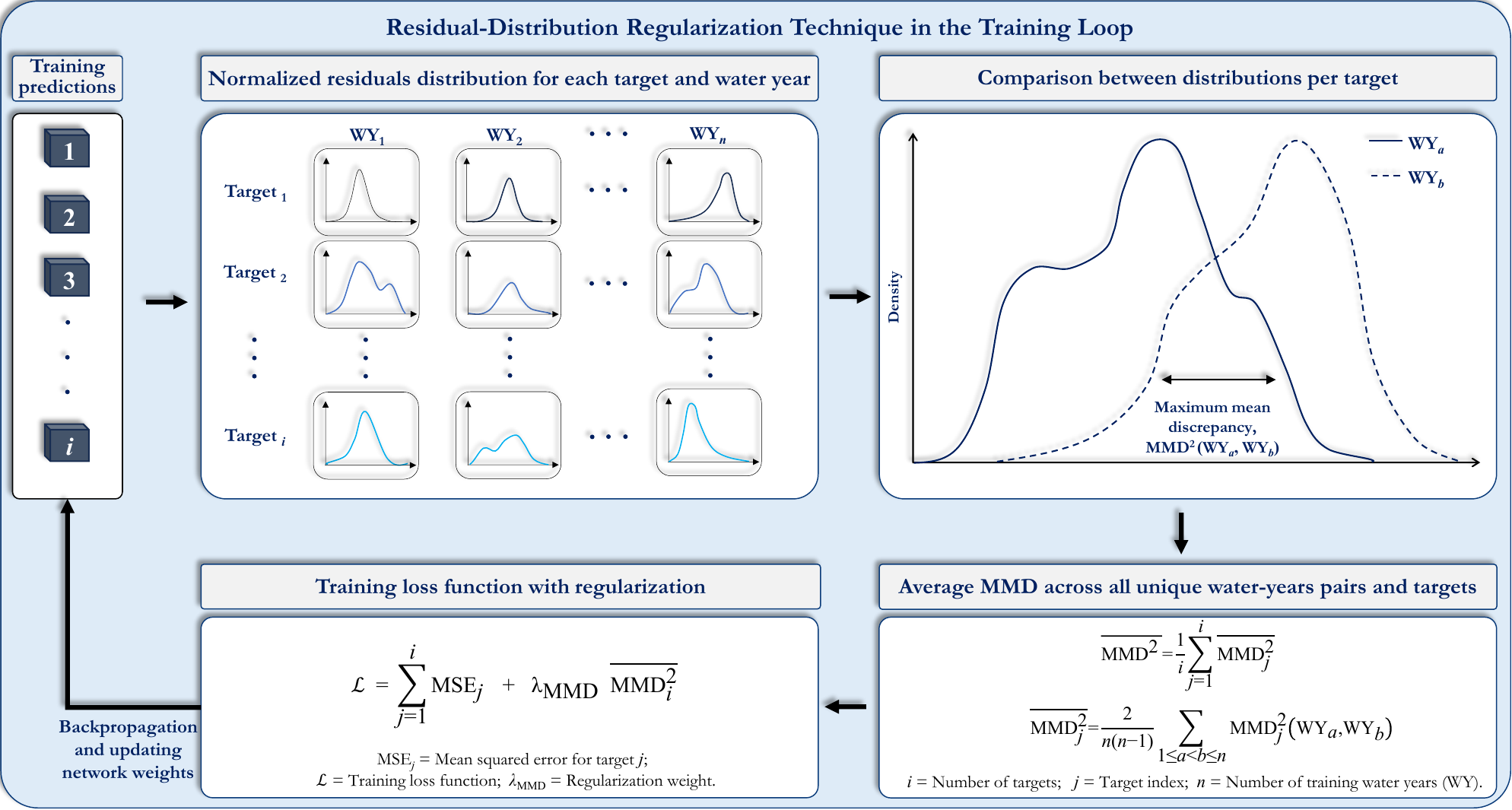}
    \caption{Residual-distribution regularization within the training loop. Maximum mean discrepancy (MMD) is computed from normalized residual distributions across training water years and incorporated into the loss function to guide model parameter updates during training.}
    \label{fig:dnn_mmd_regularization}
\end{figure}

In addition to the standard prediction-error loss, a maximum mean discrepancy (MMD) regularization term was evaluated to promote consistent model behavior among water years with different hydrologic conditions. The unregularized DNN minimized the sum of MSE across the targets. For the MMD-regularized DNN, residuals were calculated separately for each prediction target and training WY, then centered and scaled using the mean and standard deviation calculated across all training WYs combined for that target. For each target \(j\), MMD was calculated between the normalized residual distributions of every unique pair of training WYs. For two residual samples \(A=\{a_p\}_{p=1}^{n_A}\) and \(B=\{b_q\}_{q=1}^{n_B}\), representing a pair of training WYs, the unbiased squared MMD with a radial-basis-function (RBF) kernel was calculated as
\begin{align}
\mathrm{MMD}_{j}^{2}(A,B) =\;&
\frac{1}{n_A(n_A-1)}
\sum_{p\neq p'} k(a_p,a_{p'})
+
\frac{1}{n_B(n_B-1)}
\sum_{q\neq q'} k(b_q,b_{q'}) \nonumber\\
&-
\frac{2}{n_A n_B}
\sum_{p=1}^{n_A}
\sum_{q=1}^{n_B}
k(a_p,b_q),
\label{eq:mmd}
\end{align}
with
\begin{equation}
k(a,b)=
\exp\left[
-\frac{(a-b)^2}
{2\sigma_{\mathrm{MMD}}^2}
\right].
\label{eq:mmd_kernel}
\end{equation}

where \(a_p\) and \(b_q\) represent normalized residuals for target \(j\) from the two training WYs, with \(p\) and \(q\) indexing observations within their respective samples. The indices \(p'\) and \(q'\) refer to other observations in the same samples, while \(n_A\) and \(n_B\) are the corresponding sample sizes. The function \(k(a,b)\) is the RBF kernel evaluated between normalized residual values \(a\) and \(b\), and \(\sigma_{\mathrm{MMD}}\) is the kernel bandwidth. For each target, the MMD values were averaged across all unique pairs of training WYs:
\begin{equation}
\overline{\mathrm{MMD}}_{j}^{2}
=
\frac{2}{n(n-1)}
\sum_{1\leq a<b\leq n}
\mathrm{MMD}_{j}^{2}
\left(\mathrm{WY}_{a},\mathrm{WY}_{b}\right),
\label{eq:mmd_wy_average}
\end{equation}

where \(n\) is the number of training WYs, \(\mathrm{WY}_a\) and \(\mathrm{WY}_b\) denote the \(a\)th and \(b\)th training WYs, respectively, and \(a<b\) ensures that each unique pair of WYs is included only once. The resulting target-specific values were then averaged across all evaluated targets:
\begin{equation}
\overline{\mathrm{MMD}}^{2}
=
\frac{1}{i}
\sum_{j=1}^{i}
\overline{\mathrm{MMD}}_{j}^{2},
\label{eq:mmd_target_average}
\end{equation}
where \(i\) is the number of evaluated targets and \(j\) is the target index. The final training loss was calculated as follows:
\begin{equation}
\mathcal{L}_{\mathrm{DNN}}
=
\sum_{j=1}^{i}\mathrm{MSE}_{j}
+
\lambda_{\mathrm{MMD}}
\overline{\mathrm{MMD}}^{2},
\label{eq:dnn_loss}
\end{equation}

where \(\mathcal{L}_{\mathrm{DNN}}\) is the overall DNN training loss, \(\mathrm{MSE}_j\) is the mean squared prediction error for target \(j\) in standardized units, and \(\lambda_{\mathrm{MMD}}\) is the regularization weight controlling the contribution of the MMD term relative to the prediction-error loss. For the MMD-regularized models, $\lambda_{\mathrm{MMD}}$ was included in the hyperparameter grid search and evaluated at values of $\{0.5, 1, 2\}$, with the optimal value selected using the same validation-based criterion described in Section~\ref{sec:dnn_hyperparameter_tuning}. The RBF-kernel bandwidth was fixed at $\sigma_{\mathrm{MMD}}=1$. During training, prediction MSE was calculated using mini-batches of 64 sequences, whereas the MMD term was calculated from the full residual distributions of the training WYs at each optimization step. Validation loss contained only the prediction MSE; therefore, early stopping and model selection remained based on predictive performance rather than the regularization term. The MMD regularization procedure is summarized in Figure~\ref{fig:dnn_mmd_regularization}.

\subsubsection{DNN training schemes and performance evaluation under ideal conditions}
\label{sec:dnn_scheme_methods}

WY-blocked cross-validation was performed to preserve temporal independence among model-development and test periods. The ideal-condition analysis used measured meteorological observations for future days as forecast inputs. Four DNN configurations were evaluated using identical WY-blocked cross-validation folds: unregularized direct multi-horizon prediction (Direct), MMD-regularized direct multi-horizon prediction (Direct + MMD), unregularized sliding one-step prediction (Sliding), and MMD-regularized sliding one-step prediction (Sliding + MMD). The corresponding training objectives and WY-blocked cross-validation structure are summarized in Table~\ref{tab:dnn_ideal_schemes}.

\begin{table}[H]
\centering
\caption{DNN configurations and WY-blocked cross-validation structure used under ideal conditions. The number of folds is reported per field.}
\label{tab:dnn_ideal_schemes}
\small
\resizebox{\textwidth}{!}{\begin{tabular}{p{2.8cm}p{5.7cm}p{4.6cm}p{2.5cm}p{2.2cm}}
\hline
Configuration & Forecast formulation & Training objective & Train--validation--test WYs & Number of folds \\
\hline

Direct &
Direct multi-horizon prediction of 1-, 3-, and 7-day targets &
\(\displaystyle \sum_{j=1}^{i}\mathrm{MSE}_{j}\) &
FD: 5--1--1\newline
CD: 4--1--1 &
FD: 42\newline
CD: 30 \\

Direct + MMD &
Direct multi-horizon prediction of 1-, 3-, and 7-day targets &
\(\displaystyle \sum_{j=1}^{i}\mathrm{MSE}_{j}
+\lambda_{\mathrm{MMD}}\overline{\mathrm{MMD}}^{2}\)
(Eq.~\ref{eq:dnn_loss}) &
FD: 5--1--1\newline
CD: 4--1--1 &
FD: 42\newline
CD: 30 \\

Sliding &
One-day prediction followed by sliding one-step updates for multi-day targets &
\(\displaystyle \sum_{j=1}^{i}\mathrm{MSE}_{j}\) &
FD: 5--1--1\newline
CD: 4--1--1 &
FD: 42\newline
CD: 30 \\

Sliding + MMD &
One-day prediction followed by sliding one-step updates for multi-day targets &
\(\displaystyle \sum_{j=1}^{i}\mathrm{MSE}_{j}
+\lambda_{\mathrm{MMD}}\overline{\mathrm{MMD}}^{2}\)
(Eq.~\ref{eq:dnn_loss}) &
FD: 5--1--1\newline
CD: 4--1--1 &
FD: 42\newline
CD: 30 \\
\hline
\end{tabular}}
\end{table}
\subsection{DRAINMOD simulation and calibration}
\label{sec:drainmod_methods}

\subsubsection{Model setup and calibrated parameters}
\label{sec:drainmod_setup}

DRAINMOD was used as the process-based benchmark for simulating daily drainage flow and WTD \citep{Skaggs2012}. A separate DRAINMOD configuration was developed for each of the four fields. Field geometry, drainage-system properties, soil profile information, crop and weather inputs, and drainage-control information were assigned from the site measurements and existing field-specific model files. Monthly evapotranspiration coefficients were held fixed during calibration \citep{Dialameh2025,TEHRANI2026}.

Seventeen parameters controlling subsurface drainage, seepage, soil-water storage, and upward flux were included in the calibration. These parameters were maximum surface-storage depth, Kirkham depth, five layer-specific lateral saturated hydraulic conductivity parameters, three lateral-seepage parameters, five incremental volume-drained parameters associated with WTD intervals from 0 to 160 cm, and two coefficients describing upward flux. The cumulative volume-drained curve was reconstructed from positive increments between successive specified WTD values so that the relationship remained monotonic.

Upward flux was represented as
\begin{equation}
U(W)=b_1\exp(b_2 W),
\label{eq:upflux}
\end{equation}

where \(U(W)\) represents upward water flux as a function of WTD, \(W\) is WTD, and \(b_1\) and \(b_2\) are optimized coefficients.

Field-specific parameter bounds were selected to maintain physically realistic parameter combinations and to constrain the genetic-algorithm search to ranges appropriate for each site. Detailed information for all calibrated parameters are provided in Supplementary Table~S1.

\subsubsection{Genetic-algorithm automated calibration of DRAINMOD}
\label{sec:drainmod_ga}

DRAINMOD calibration was automated using a genetic algorithm (GA) implemented in MATLAB. For each candidate parameter set, the field-specific model input files were modified, DRAINMOD was executed, and the simulated daily drainage flow and WTD were compared with observations. Seventeen parameters were optimized on field-specific discrete search grids, with the optimized parameter groups and principal GA settings summarized in Table~\ref{tab:drainmod_ga_settings}. A population size of 80 and a maximum of 40 generations were selected based on preliminary convergence assessments. Increasing either setting produced negligible additional reductions in the calibration objective; therefore, the selected configuration provided stable calibration solutions while limiting the computational demand associated with repeated DRAINMOD simulations.

\begin{table}[H]
\centering
\caption{Genetic-algorithm specifications and DRAINMOD parameter groups included in automated calibration.}
\label{tab:drainmod_ga_settings}
\small
\begin{tabular}{p{5.0cm}p{9.6cm}}
\hline
Setting & Specification \\
\hline
Number of optimized parameters & 17 \\
Search space & Field-specific discrete bounds and increments (Supplementary Table~S1) \\
Search representation & Integer-coded discrete parameter grid \\
Initial population & Field-specific initial parameter set plus randomly generated feasible candidates \\
Population size & 80 \\
Maximum generations & 40 \\
Elite count & 4 \\
Maximum stall generations & 100 \\
Function tolerance & \(1\times10^{-3}\) \\
Constraint tolerance & \(1\times10^{-6}\) \\
Mutation function & Adaptive feasible \\
Calibration objective & Scheme dependent; summarized in Table~\ref{tab:drainmod_cv_schemes} \\
\hline
\end{tabular}
\end{table}

\subsubsection{DRAINMOD calibration schemes and performance evaluation under ideal conditions}
\label{sec:drainmod_cv}

A combination of three DRAINMOD calibration and model-selection schemes were evaluated under the ideal-condition analysis: validation-based calibration (Validation-based), calibration without a validation period (No validation), and MMD-regularized calibration without a validation period (No validation + MMD). The schemes differed in the allocation of WYs to calibration and validation, the calibration objective, and the procedure used to select the final parameter set (Table~\ref{tab:drainmod_cv_schemes}).

The Validation-based scheme used the same WY-blocked structure as the DNN, with one WY reserved for validation and one for independent testing. The remaining WYs were used for calibration, resulting in 5--1--1 and 4--1--1 calibration--validation--test structures for the FD and CD fields, respectively. The GA generation with the best validation performance was retained. In the No validation and No validation + MMD schemes, all non-test WYs were used for calibration, resulting in 6--0--1 and 5--0--1 structures for FD and CD fields, respectively, and the parameter set with the best calibration performance was retained.

To place drainage flow and WTD on a common scale, observed and simulated values were standardized using calibration-period statistics. The same statistics were applied to the corresponding validation and test periods, and simulated values were back-transformed before calculation of performance metrics.

For the Validation-based and No validation schemes, the calibration objective was the weighted sum of MSE for standardized drainage flow and WTD:
\begin{equation}
\mathcal{L}_{\mathrm{MSE}}
=
\lambda_Q\,\mathrm{MSE}_{Q}
+
\lambda_W\,\mathrm{MSE}_{W},
\label{eq:drainmod_mse_loss}
\end{equation}

where \(\mathcal{L}_{\mathrm{MSE}}\) is the calibration objective, \(\mathrm{MSE}_Q\) and \(\mathrm{MSE}_W\) are the mean squared errors for standardized drainage flow and WTD, respectively, and \(\lambda_Q=\lambda_W=1\) are their corresponding weights.

For the No validation + MMD scheme, the same residual-distribution formulation used for the DNN was applied separately to drainage flow and WTD across calibration WYs. The resulting MMD terms were added to the calibration MSE:
\begin{equation}
\mathcal{L}_{\mathrm{DM}}
=
\mathcal{L}_{\mathrm{MSE}}
+
\lambda_{D,Q}\,\overline{\mathrm{MMD}}_{Q}^{2}
+
\lambda_{D,W}\,\overline{\mathrm{MMD}}_{W}^{2},
\label{eq:drainmod_regularized_loss}
\end{equation}

where \(\mathcal{L}_{\mathrm{DM}}\) is the MMD-regularized DRAINMOD calibration objective, \(\overline{\mathrm{MMD}}_{Q}^{2}\) and \(\overline{\mathrm{MMD}}_{W}^{2}\) are the MMD terms averaged across calibration WY pairs for drainage flow and WTD, respectively, and \(\lambda_{D,Q}=1\) and \(\lambda_{D,W}=4\) are their corresponding regularization weights. Thus, the MSE components preserved overall agreement with the observations, whereas the MMD terms favored parameter sets with more consistent residual distributions across calibration WYs.

\begin{table}[H]
\centering
\caption{DRAINMOD calibration schemes and WY-blocked cross-validation structure used under ideal conditions. The number of folds is reported per field.}
\label{tab:drainmod_cv_schemes}
\small
\resizebox{\textwidth}{!}{\begin{tabular}{p{2.8cm}p{4.6cm}p{5.0cm}p{2.6cm}p{2.0cm}}
\hline
Configuration & Calibration objective & Model-selection procedure & Calibration--validation--test WYs & Number of folds \\
\hline

Validation-based &
\(\displaystyle
\mathcal{L}_{\mathrm{MSE}}
=
\lambda_Q\,\mathrm{MSE}_{Q}
+
\lambda_W\,\mathrm{MSE}_{W}
\) &
Parameter set from the generation with the best validation performance among all GA generations &
FD: 5--1--1\newline
CD: 4--1--1 &
FD: 42\newline
CD: 30 \\

No validation &
\(\displaystyle
\mathcal{L}_{\mathrm{MSE}}
=
\lambda_Q\,\mathrm{MSE}_{Q}
+
\lambda_W\,\mathrm{MSE}_{W}
\) &
Parameter set from the generation with the best calibration performance among all GA generations &
FD: 6--0--1\newline
CD: 5--0--1 &
FD: 7\newline
CD: 6 \\

No validation + MMD &
\(\displaystyle
\mathcal{L}_{\mathrm{DM}}
=
\mathcal{L}_{\mathrm{MSE}}
+
\lambda_{D,Q}\overline{\mathrm{MMD}}_{Q}^{2}
+
\lambda_{D,W}\overline{\mathrm{MMD}}_{W}^{2}
\) &
Parameter set from the generation with the best calibration performance among all GA generations &
FD: 6--0--1\newline
CD: 5--0--1 &
FD: 7\newline
CD: 6 \\
\hline
\end{tabular}}
\end{table}

For all schemes, the test WY remained independent of calibration and model selection. Daily DRAINMOD outputs were aggregated to the same 1-, 3-, and 7-day flow and WTD targets defined for the DNN, using cumulative flow and mean WTD for the multi-day horizons. Model execution, calibration, and data processing were implemented in MATLAB (R2025b).

\subsection{Evaluation under real-world constraints}
\label{sec:real_world_methods}

\subsubsection{Weather-forecast uncertainty and noise augmentation}
\label{sec:weather_uncertainty_methods}

The ideal-condition DNN experiments assumed measured data as future weather. To represent operational weather-forecast uncertainty, forecast errors for precipitation and maximum and minimum air temperature were first characterized by forecast lead time. Forecast residuals were transformed to the same standardized space used for DNN inputs. Because the normalized forecast residuals were approximately centered on zero and followed near-Gaussian distributions, weather uncertainty was represented using additive Gaussian noise:
\begin{equation}
x_{\mathrm{noisy}}^{*}
=
x^{*}
+
\eta\,\epsilon,
\qquad
\epsilon\sim\mathcal{N}(0,\sigma_f^2),
\label{eq:weather_noise}
\end{equation}

where \(x^{*}\) is the standardized weather input, \(x_{\mathrm{noisy}}^{*}\) is the corresponding perturbed input, \(\epsilon\) is a random error drawn from a normal distribution \(\mathcal{N}\) with zero mean and standard deviation \(\sigma_f\), representing the empirical standard deviation of the normalized forecast errors for the corresponding variable and horizon, and \(\eta\) is a noise-strength multiplier.

Historical weather forecasts were obtained from the Open-Meteo Previous Model Runs API \citep{zippenfenig2023open}. For the selected ECMWF Integrated Forecasting System (IFS) product, archived forecast data were available from February 2024 through September 2025; therefore, the entire available period was used to characterize weather-forecast uncertainty. Forecast precipitation and air temperature were extracted for lead times corresponding to the prediction horizons evaluated in this study. For the 3- and 7-day horizons, precipitation forecasts were accumulated over the corresponding forecast period, whereas maximum and minimum air-temperature forecasts were averaged.

Forecast residuals were calculated as the difference between forecast and observed meteorological values and were normalized before characterizing their distributions. The resulting empirical forecast-error distributions were used to parameterize additive Gaussian noise applied to the future meteorological inputs of the DNN. Noise was generated separately for precipitation and air temperature according to forecast horizon and was added in the standardized DNN input space. After transformation back to the original scale, perturbed precipitation values were constrained to remain nonnegative. Only future-weather predictors were perturbed, whereas field-state and drainage-management variables were retained without modification. For each WY-blocked cross-validation fold and evaluated noise strength, random noise generation was repeated 20 times using different random seeds, and the resulting performance metrics were averaged.

The direct multi-horizon and sliding one-step DNN formulations, each in unregularized and MMD-regularized configurations, were first evaluated under noisy test inputs to quantify sensitivity to forecast uncertainty. A second experiment evaluated noise-augmented training. In this experiment, Gaussian perturbations with the empirical forecast-error strength were added to the future-weather variables in the training sequences, forcing the model to learn the target response under uncertain inputs. The resulting models were then evaluated over noise strengths from 0\% to 100\% of the empirical forecast-error level to quantify the trade-off between accuracy under ideal inputs and robustness under realistic weather uncertainty. This experiment represents an empirically parameterized sensitivity analysis of forecast-input uncertainty rather than a direct evaluation using archived meteorological forecasts as DNN inputs.

\subsubsection{Evaluation of model performance with limited field-data availability}
\label{sec:limited_data_methods}

To evaluate model applicability when long field records are unavailable, a separate two-year rolling-origin evaluation was conducted using only two years of data for model development (Supplementary Figure~\ref*{sfig:two_year_evaluation}). For each eligible test WY, the two preceding years formed the model-development window and the following WY was retained as the independent test period.

Two DNN partitioning schemes were evaluated. The first used one year for training and one year for validation. The second increased the training period to 1.5 years and reduced the validation period to six months. Candidate six-month validation blocks within the two-year development period were rotated, and validation performance was used to select the validation block; the remaining 18 months were used for model training. The validation subset continued to provide early stopping and model selection without using information from the subsequent test WY. Thus, the two schemes differed in both training-data allocation and validation-block selection.

Two corresponding DRAINMOD schemes were evaluated. The first used one year for calibration and one year for validation. The second used both available years for calibration without reserving an independent validation period. The same field-specific parameter bounds and GA settings described above were retained. This design allowed the effect of allocating a larger fraction of a limited dataset to parameter estimation to be compared between the DNN and DRAINMOD approaches.

\subsubsection {Evaluation of multi-field learning under limited field-data availability}
\label{sec:global_embedding_methods}

A pooled-data DNN was developed to investigate whether pooling observations across fields could improve predictive performance under limited-data conditions, approaching that of field-specific models trained on longer time-series records. The two-year datasets from BFD, BCD, PFD, and PCD were combined to train a single network using observations from all four fields. For this pooled analysis, predictor and target variables were standardized jointly using the mean and standard deviation calculated from the combined training dataset. Field identity was represented by a trainable two-dimensional embedding vector, which was incorporated into the input sequence alongside the time-series predictors. This enabled the shared network to capture field-specific characteristics while learning hydrologic relationships common across fields.

The pooled-data DNN was evaluated using the same independent test water years (WYs) as the field-specific DNNs trained on limited data (Section~\ref{sec:limited_data_methods}). Each test WY was excluded from both training and model selection across all four fields to ensure independent evaluation. To enable direct comparison with field-specific DNNs trained on longer multi-year records, performance was also evaluated using the corresponding test WYs available for those models. Apart from the field-specific embeddings, the DNN architecture, prediction targets, and performance metrics remained consistent with those used in the field-specific analyses.

\subsection{Cross-horizon harmonic-mean performance and model comparison}
\label{sec:model_comparison_methods}

To facilitate comparison of model performance across forecast horizons, horizon-specific evaluation metrics were further aggregated to characterize overall predictive skill and cross-horizon consistency. NSE and KGE were selected for this analysis because they capture complementary aspects of model performance. NSE quantifies the ability of predictions to reproduce observed variability and is sensitive to relatively large errors, whereas KGE integrates correlation, relative variability, and bias within a single metric.

Because model performance was evaluated at 1-, 3-, and 7-day forecast horizons, a single aggregate measure was used to represent consistency across horizons. The harmonic mean was selected because it gives greater influence to lower values than the arithmetic mean, thereby increasing the contribution of weak-performing horizons and reducing the extent to which poor performance at one horizon can be offset by stronger performance at another. For each test WY, metric values were first averaged across folds sharing the same test WY. Because NSE and KGE can take nonpositive values, the metric values were shifted to a positive scale before harmonic aggregation and subsequently returned to their original scale.

The resulting cross-horizon NSE and KGE values were used to characterize model performance across the 1-, 3-, and 7-day forecast horizons. Their joint distributions across independent test WYs were visualized using two-dimensional density plots with corresponding marginal distributions and model-mean points, providing a basis for comparing the magnitude and consistency of DNN and DRAINMOD performance.

\section{Results and discussion}
\label{sec:results_discussion}
The Results and Discussion section is organized into two main parts. The first part evaluates the predictive performance of models under ideal conditions, in which measured meteorological data are used to represent future weather conditions. The performance of the DNN models is first assessed under different DNN configurations to determine the influence of data partitioning and model-development strategies. DRAINMOD performance is then evaluated using different calibration and validation schemes. Finally, the predictive performance of the DNN and DRAINMOD models is compared across fields, variables, and forecast horizons.

The second part examines conditions that may affect the application of DNN models in real-world applications. Under ideal conditions, measured weather data are used for future days; however, in operational applications, these model inputs must be obtained from weather forecasts, which are inherently uncertain. This uncertainty is represented by introducing noise into the weather inputs of the test dataset, followed by an evaluation of noise injection during training as a strategy for improving model robustness. The effect of limited data availability is also investigated by training the models with two years of observations under different data partitioning and model-development strategies. To address potential performance losses associated with limited field-specific data, a pooled-data DNN is subsequently developed by combining data from multiple fields.

\subsection{Model performance under ideal conditions}
\label{sec:idealized_performance}

\subsubsection{DNN model development}
\label{sec:dnn_development}

\begin{figure}[H] 
    \centering 
    \includegraphics[width=\textwidth]{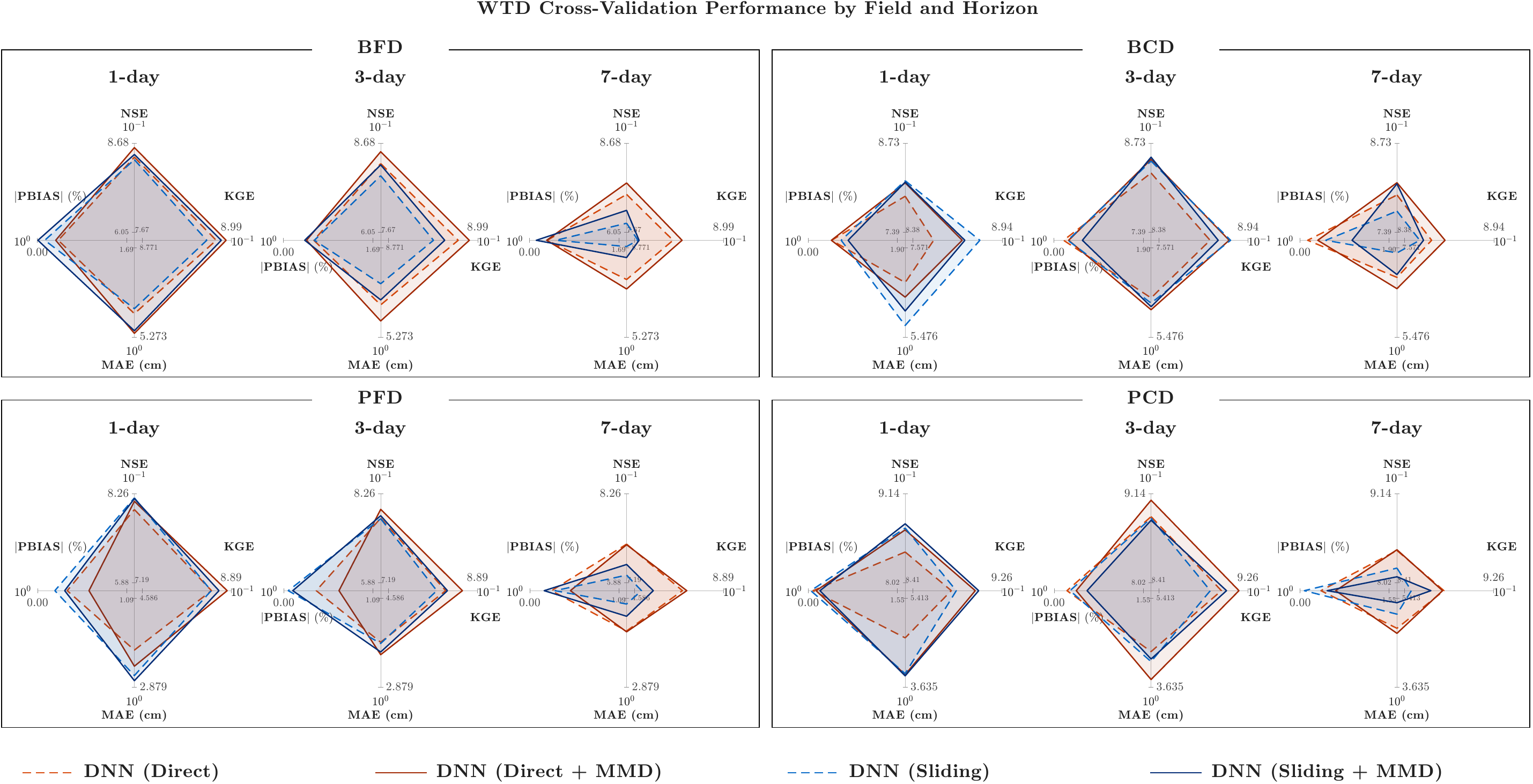} 
   \caption{WY-blocked cross-validation performance of DNN models for water-table depth (WTD) prediction at the BFD, BCD, PFD, and PCD fields across the 1-, 3-, and 7-day forecast horizons. DNN (Direct) denotes the multi-horizon approach that predicts each forecast horizon directly, whereas DNN (Sliding) denotes the one-step approach that advances recursively day by day to reach the selected horizon. DNN (Direct + MMD) and DNN (Sliding + MMD) represent the corresponding approaches with maximum mean discrepancy (MMD) regularization. The radar axes show the mean model performance across the test water years.}
    \label{fig:wtd_cv_dnn_performance} 
\end{figure}

\begin{figure}[H] 
    \centering 
    \includegraphics[width=\textwidth]{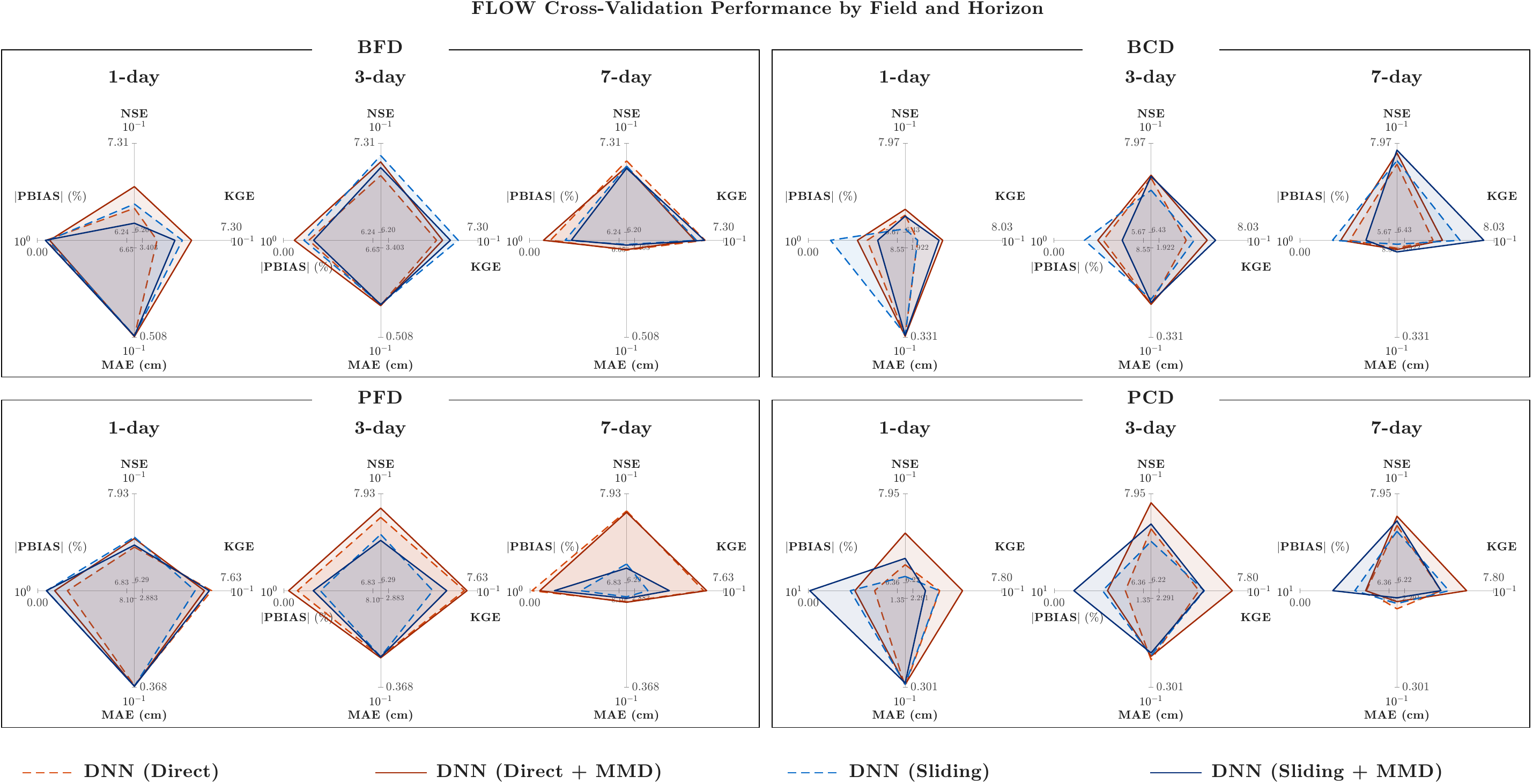} 
   \caption{WY-blocked cross-validation performance of DNN models for flow prediction at the BFD, BCD, PFD, and PCD fields across the 1-, 3-, and 7-day forecast horizons. DNN (Direct) denotes the multi-horizon approach that predicts each forecast horizon directly, whereas DNN (Sliding) denotes the one-step approach that advances recursively day by day to reach the selected horizon. DNN (Direct + MMD) and DNN (Sliding + MMD) represent the corresponding approaches with maximum mean discrepancy (MMD) regularization. The radar axes show the mean model performance across the test water years.}
    \label{fig:flow_cv_dnn_performance} 
\end{figure}

Mean WY-blocked cross-validation performance of the DNN models for WTD and flow prediction is presented in Figures~\ref{fig:wtd_cv_dnn_performance} and~\ref{fig:flow_cv_dnn_performance}, respectively. All DNN configurations used one water year for validation to support early stopping and reduce overfitting. The evaluated schemes differed in the prediction approach and in whether MMD regularization was included in the loss function. All DNN configurations produced acceptable to excellent predictive performance across the four fields and three forecast horizons. Mean NSE values ranged between 0.59--0.78 for flow and 0.63--0.91 for WTD, while mean KGE values were between 0.65--0.79 for flow and 0.74--0.92 for WTD. Absolute PBIAS values were generally close to zero for WTD and remained less than 10\% for flow, although the magnitude varied among the fields. These results indicate that the DNN models were able to represent both drainage-flow and WTD dynamics under the ideal condition in which measured future weather data were provided as model inputs.

The direct multi-horizon and sliding one-step approaches produced generally comparable performance, particularly at shorter forecast horizons. However, sliding one-step performance tended to decline more as the forecast horizon increased, although the differences remained relatively small under ideal conditions. This pattern is consistent with \citet{Jiang2025}, who found greater performance drop with increasing lead time for recursive LSTM forecasting than for alternative multi-step strategies. The relatively small differences observed here may partly reflect the use of measured future weather, which removes meteorological forecast uncertainty as an additional source of error accumulation.

The sliding one-step approach nevertheless provides a continuous sequence of daily flow and WTD predictions, which can be useful for evaluating future drainage responses and alternative weir-management strategies. Its sequential structure can also propagate prediction errors, potentially increasing sensitivity to uncertain meteorological inputs; this effect is evaluated in Section~\ref{sec:weather_forecast_uncertainty}.

Including MMD regularization generally improved the average performance of both the direct multi-horizon and sliding one-step models compared with their corresponding unregularized configurations. The improvement was not uniform for every field, horizon, and metric, but the MMD-regularized models more often produced higher average NSE , KGE, and lower MAE values across folds. Minimizing prediction error alone can allow the model to fit some water years more closely than others, particularly when the years differ in their hydrologic conditions. The additional MMD regularization term reduced the distance between the normalized residual distributions of different groups of water years. Consequently, the model was encouraged to maintain more consistent error behavior across contrasting years rather than being optimized primarily for a subset of the training conditions.

The more balanced residual behavior produced by the MMD-regularized loss function likely improved model generalization to unseen years. Overall, the results show that direct multi-horizon and sliding one-step prediction were similarly effective under ideal conditions, while MMD regularization can provide additional improvement in average predictive performance.

\subsubsection{DRAINMOD performance}
\label{sec:drainmod_results}

\begin{figure}[H]
    \centering
     \includegraphics[width=\textwidth]{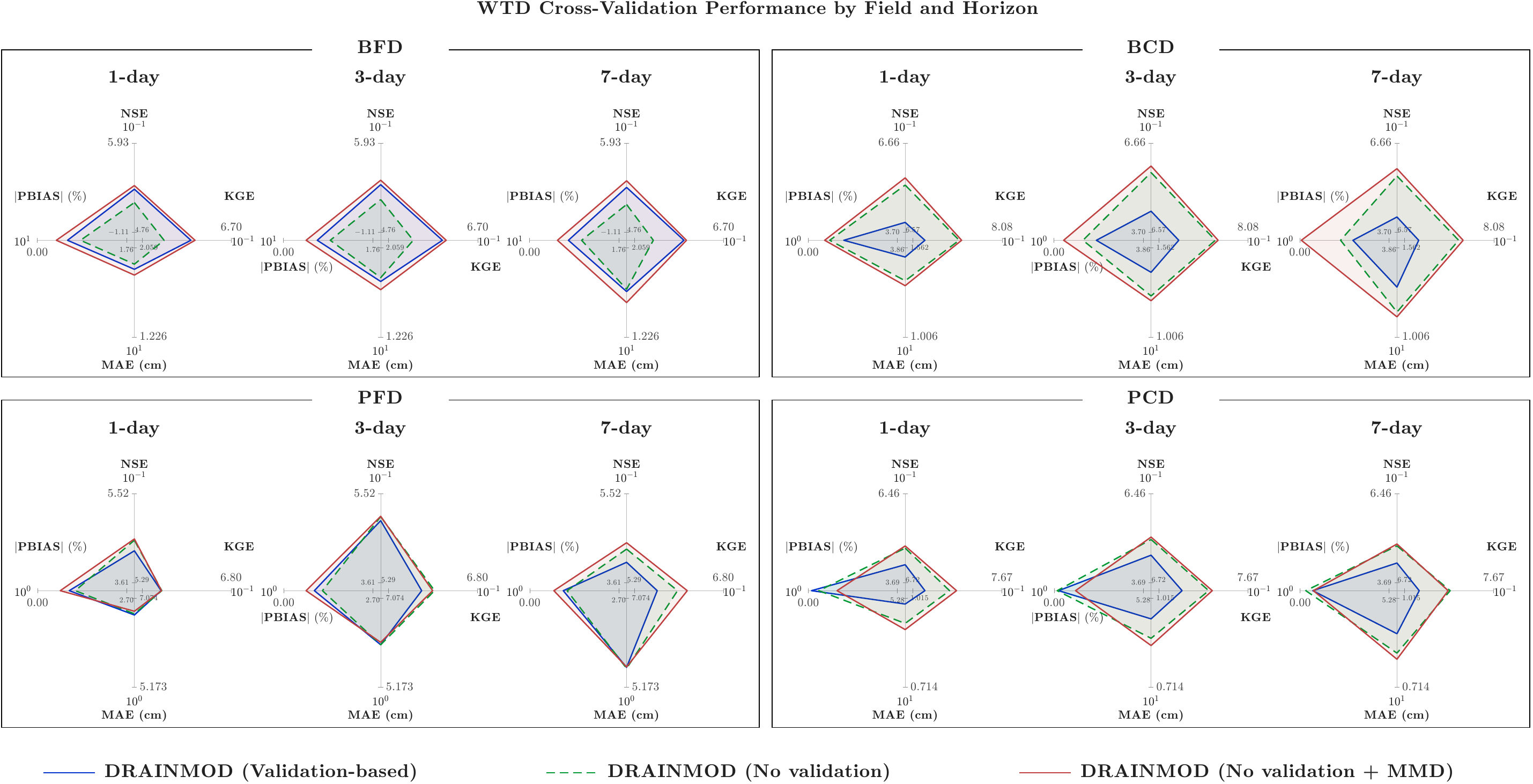} 
        \caption{WY-blocked cross-validation performance of DRAINMOD for water-table depth (WTD) prediction at the BFD, BCD, PFD, and PCD fields across the 1-, 3-, and 7-day forecast horizons. DRAINMOD (Validation-based) denotes calibration using a separate validation period for model selection, DRAINMOD (No validation) denotes calibration using all available training data without a separate validation period, and DRAINMOD (No validation + MMD) denotes the same no-validation configuration with maximum mean discrepancy (MMD) included in the calibration objective. The radar axes show the mean model performance across test water years.}
    \label{fig:wtd_cv_drainmod_performance}
\end{figure}

\begin{figure}[H]
    \centering
     \includegraphics[width=\textwidth]{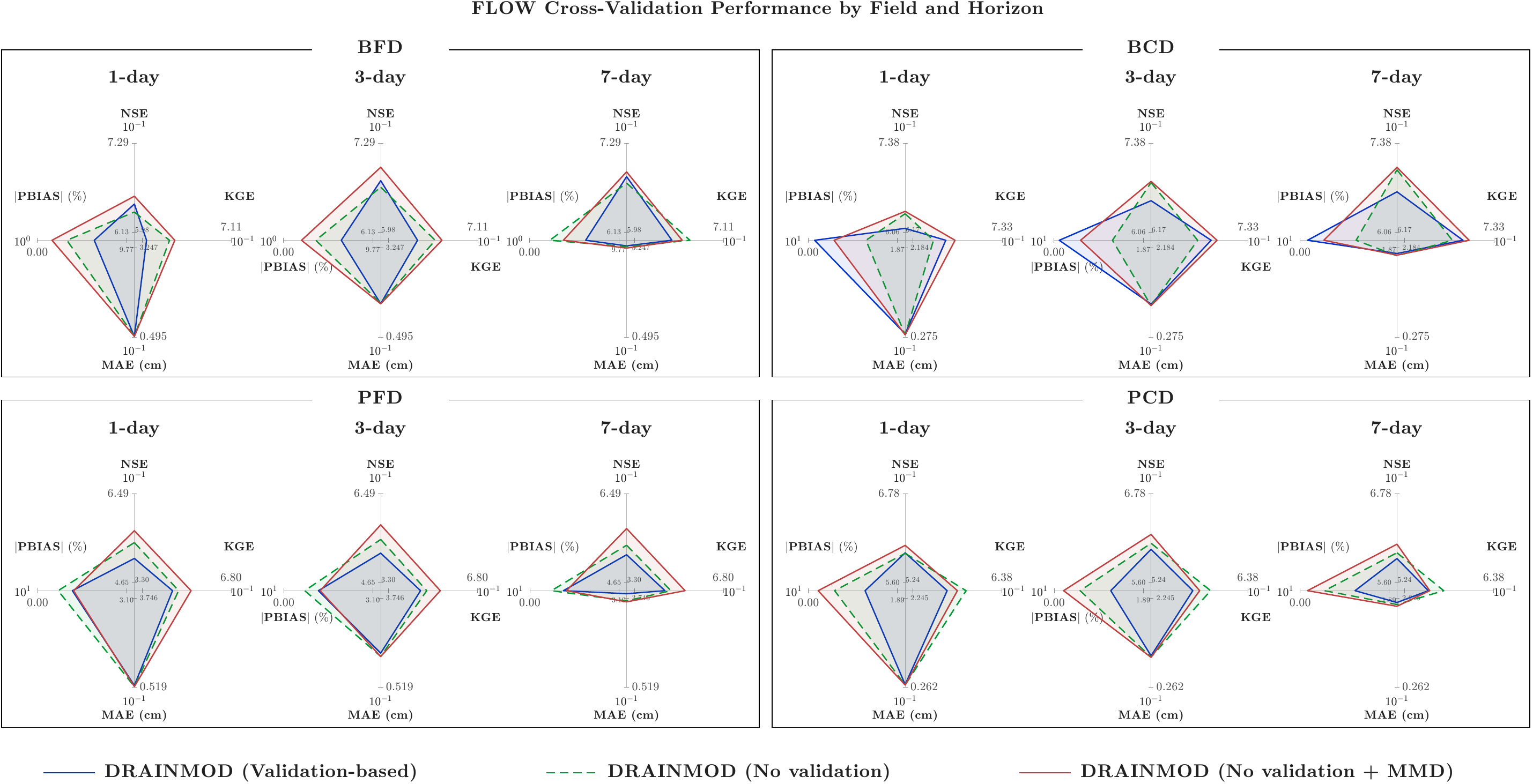} 
    \caption{WY-blocked cross-validation performance of DRAINMOD for flow prediction at the BFD, BCD, PFD, and PCD fields across the 1-, 3-, and 7-day forecast horizons. DRAINMOD (Validation-based) denotes calibration using a separate validation period for model selection, DRAINMOD (No validation) denotes calibration using all available training data without a separate validation period, and DRAINMOD (No validation + MMD) denotes the same no-validation configuration with maximum mean discrepancy (MMD) included in the calibration objective. The radar axes show the mean model performance across the test water years.}
    \label{fig:flow_cv_drainmod_performance}
\end{figure}

Mean WY-blocked cross-validation performance of DRAINMOD on the independent test years is presented for WTD and flow in Figures~\ref{fig:wtd_cv_drainmod_performance} and~\ref{fig:flow_cv_drainmod_performance}, respectively. Three calibration schemes were evaluated: the Validation-based scheme in which one water year was used to select the best GA generation, the No validation scheme that minimized calibration MSE, and the No validation + MMD scheme that minimized both calibration MSE and the MMD regularization term described in Section~\ref{sec:drainmod_cv}.

Overall, DRAINMOD performance ranged from acceptable to excellent for flow prediction, whereas WTD performance ranged from unsatisfactory to acceptable, depending on the field, prediction horizon, and performance metric (Figures ~\ref{fig:wtd_cv_drainmod_performance} and ~\ref{fig:flow_cv_drainmod_performance}). Flow performance was generally more consistent across the fields and test years, while WTD performance showed greater variability. In particular, BFD had the lowest WTD NSE values (Figure ~\ref{fig:wtd_cv_drainmod_performance}). Differences in field rankings among NSE, KGE, MAE, and PBIAS further indicate that model performance depended on the evaluation metric.

For flow, NSE and KGE generally remained stable or improved slightly as the prediction horizon increased (Figure ~\ref{fig:flow_cv_drainmod_performance}). However, MAE increased from the 1-day to the 7-day horizon because flow was represented as cumulative drainage over progressively longer periods. Therefore, the increase in flow MAE does not necessarily indicate a proportional reduction in predictive skill. In contrast, WTD MAE generally decreased at longer horizons because WTD was averaged over the prediction period, which reduced short-term fluctuations and the influence of individual daily errors.

The No validation and No validation + MMD schemes generally produced higher average performance than the validation-based scheme. This indicates that including all available years in calibration did not result in an evident loss of generalization or model overfitting. Instead, the additional data exposed DRAINMOD to a wider range of meteorological and hydrologic conditions, allowing the optimized parameters to represent a greater portion of the variability observed in the independent test years. This finding is consistent with the recommendation of \citet{Skaggs2012} that DRAINMOD calibration periods should span the range of wet periods, dry periods, and WTD conditions normally experienced at the site. Moreover, the GA search was restricted to physically meaningful and field-specific parameter ranges. These constraints likely reduced the potential for selecting unrealistic parameter combinations that performed well during calibration but poorly under new conditions.

Between the No validation and No validation + MMD schemes, including MMD regularization generally improved the overall balance of model performance. Minimizing calibration MSE alone may cause the optimization to be influenced more strongly by water years with larger errors or more extreme hydrologic responses. The MMD regularization term encouraged the model to produce more similar residual distributions across groups containing different water years. Consequently, the optimized parameter set was less strongly influenced by a particular subset of conditions and provided more consistent performance across the independent test years.

Although the No validation + MMD scheme did not produce the best result for every field and metric, it generally improved model generalization across the evaluated conditions. Overall, the results indicate that using all available years for calibration improved or maintained DRAINMOD performance compared with reserving one year for model selection. Adding MMD regularization further promoted consistent performance across water years. Therefore, the No validation + MMD scheme was selected for the subsequent comparison with the DNN models.

\subsubsection{Comparison of DNN and DRAINMOD}
\label{sec:dnn_drainmod_comparison}

The predictive performance of the DNN and DRAINMOD models was evaluated separately in Sections~\ref{sec:dnn_development} and~\ref{sec:drainmod_results}, respectively. For WTD, the DNN consistently outperformed DRAINMOD across all fields and forecast horizons. Mean NSE ranged from 0.70 to 0.91 for the DNN, compared with 0.29 to 0.60 for DRAINMOD, while KGE ranged from 0.83 to 0.92 and from 0.57 to 0.76, respectively (Figures ~\ref{fig:wtd_cv_dnn_performance} and ~\ref{fig:wtd_cv_drainmod_performance}). The DNN also produced substantially lower prediction errors, with MAE ranging from 3.2 to 7.0~cm compared with 5.6 to 17.6~cm for DRAINMOD. Thus, the WTD MAE of DRAINMOD was generally approximately twice that of the DNN.

For drainage flow, differences between the two models were less pronounced. DRAINMOD produced slightly lower MAE for several field--horizon combinations, whereas the DNN generally achieved higher NSE and KGE and lower absolute PBIAS (Figures ~\ref{fig:flow_cv_dnn_performance} and ~\ref{fig:flow_cv_drainmod_performance}). Mean NSE ranged from 0.64 to 0.78 for the DNN and from 0.58 to 0.71 for DRAINMOD, while KGE ranged from 0.68 to 0.75 and from 0.54 to 0.70, respectively. Therefore, although DRAINMOD provided comparable absolute errors in some cases, the DNN generally provided a better representation of the observed temporal variability and overall flow dynamics.

\begin{figure}[H]
    \centering
    \includegraphics[width=\textwidth]{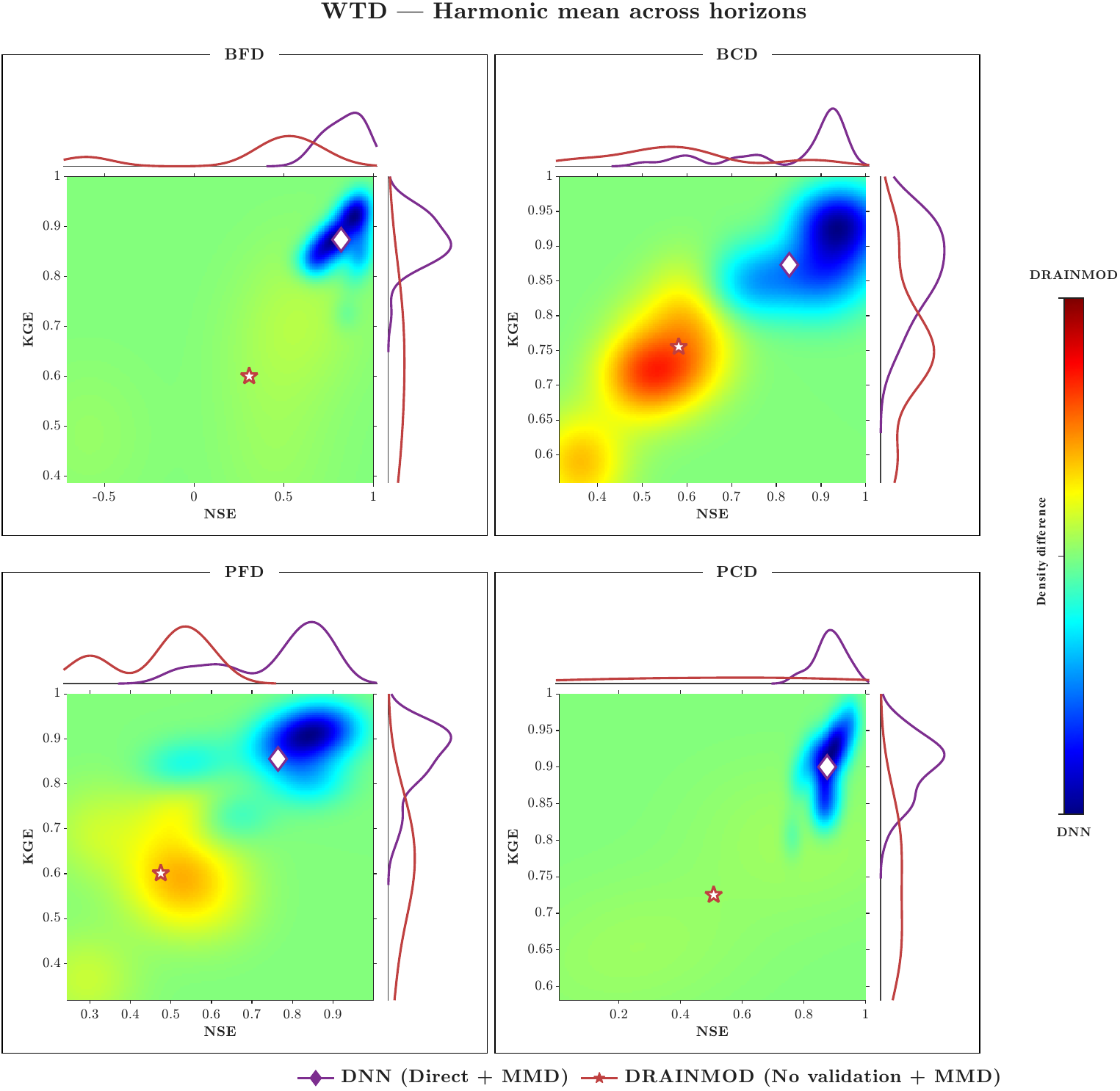}
     \caption{Joint distributions of cross-horizon harmonic-mean NSE and KGE for WTD prediction at the BFD, BCD, PFD, and PCD fields. The DNN uses the Direct approach with MMD regularization, while DRAINMOD represents the no-validation calibration configuration with MMD regularization. Marginal distributions show the NSE and KGE distributions across independent test water years. The markers indicate the mean performance of the DNN and DRAINMOD. The background color represents the difference in joint density between the two models, with warmer colors indicating greater DRAINMOD density and cooler colors indicating greater DNN density.}
    \label{fig:wtd_cv_performance}
\end{figure}

\begin{figure}[H]
    \centering
    \includegraphics[width=\textwidth]{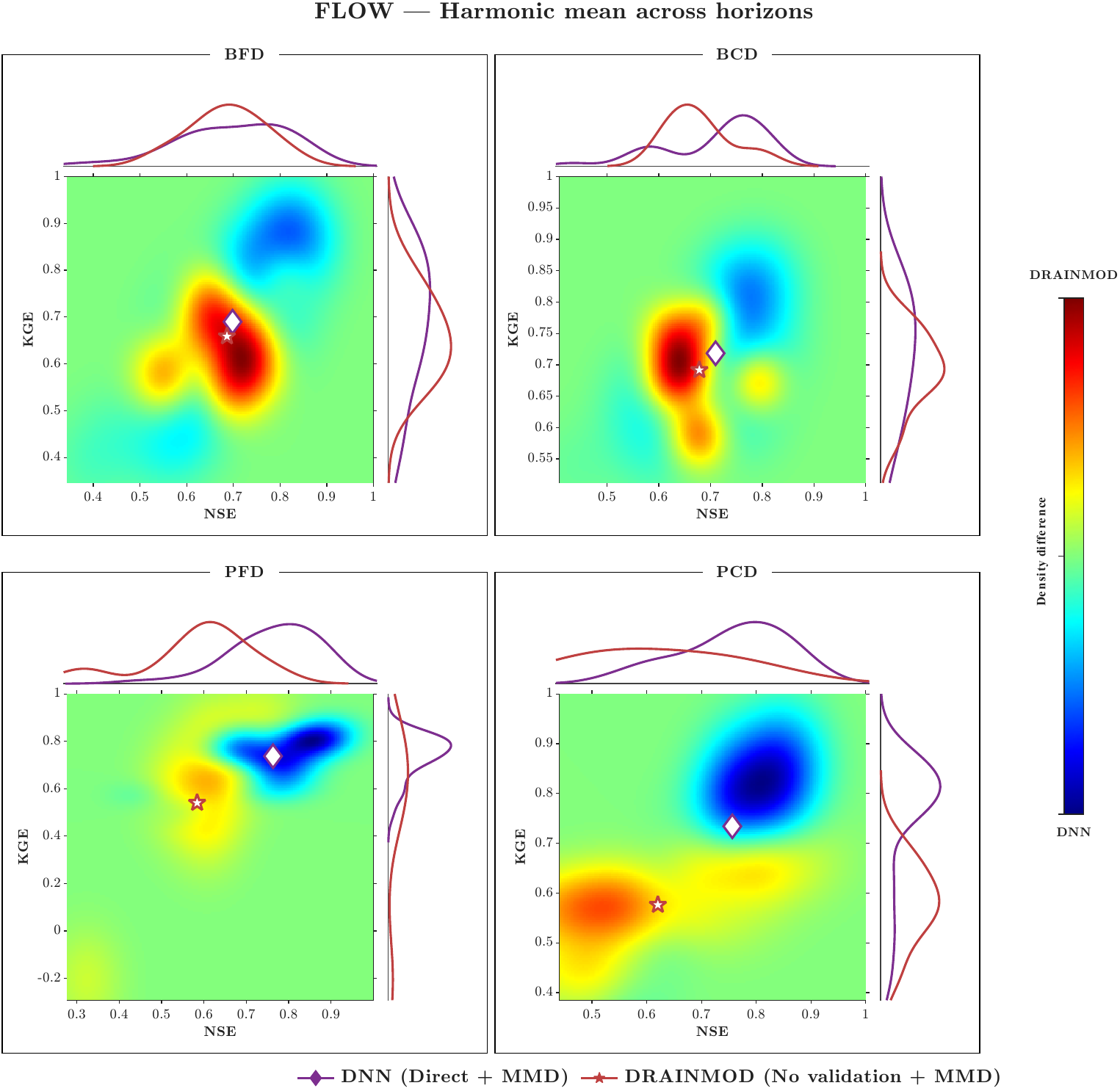}
    \caption{Joint distributions of cross-horizon harmonic-mean NSE and KGE for flow prediction at the BFD, BCD, PFD, and PCD fields. The DNN uses the Direct approach with MMD regularization, while DRAINMOD represents the no-validation calibration configuration with MMD regularization. Marginal distributions show the NSE and KGE distributions across independent test water years. The markers indicate the mean performance of the DNN and DRAINMOD. The background color represents the difference in joint density between the two models, with warmer colors indicating greater DRAINMOD density and cooler colors indicating greater DNN density.}
    \label{fig:flow_cv_performance}
\end{figure}

For a focused descriptive comparison between the two modeling approaches, the Direct + MMD DNN and No validation + MMD DRAINMOD configurations were retained because they generally provided the strongest average performance in the preceding analyses. To further evaluate cross-horizon harmonic-mean performance across the 1-, 3-, and 7-day forecast horizons, the harmonic mean of NSE and KGE was calculated across horizons, and its distribution across the WY-blocked cross-validation folds was examined (Figures~\ref{fig:wtd_cv_performance} and~\ref{fig:flow_cv_performance}).

For WTD, a clear separation between the DNN and DRAINMOD performance distributions was observed across all four fields (Figure~\ref{fig:wtd_cv_performance}). The DNN joint distributions were consistently concentrated toward the upper-right region of the NSE--KGE space, corresponding to simultaneously higher NSE and KGE values. In contrast, the DRAINMOD distributions were shifted toward lower values of both metrics. The mean cross-horizon harmonic-mean NSE values for the DNN ranged from 0.76 to 0.87, with corresponding KGE values of 0.85 to 0.90, compared with NSE values of 0.47 to 0.58 and KGE values of 0.60 to 0.76 for DRAINMOD. The marginal density distributions further demonstrate that the superior DNN performance was consistently observed across the test WYs rather than being driven by a single test period. These results confirm that the DNN maintained substantially stronger WTD predictive performance across all forecast horizons.

For drainage flow, the separation between the two models was smaller (Figure~\ref{fig:flow_cv_performance}). Considerable overlap in the joint NSE--KGE distributions was observed for BFD and BCD, consistent with the comparable performance identified in the individual-horizon analysis. In contrast, the DNN distributions for PFD and PCD were shifted toward higher NSE and KGE values, indicating stronger performance across both metrics. Across the four fields, cross-horizon harmonic-mean NSE values ranged from 0.69 to 0.76 for the DNN and from 0.62 to 0.69 for DRAINMOD, while KGE ranged from 0.69 to 0.74 and from 0.58 to 0.69, respectively. The marginal density distributions similarly indicate that the improvement was associated with an overall shift in model performance across the test WYs rather than an isolated high-performing test WY.

The stronger predictive performance of the DNN is consistent with other hydrologic applications in which LSTM-based models have compared favorably with process-based approaches. \citet{Sabzipour2023} reported greater short-term streamflow forecast skill for an LSTM than for a distributed process-based model, while \citet{Arsenault2023} found that LSTM-based streamflow predictions generally outperformed traditional hydrologic-model approaches across a large set of catchments. The present results extend this evidence to field-scale subsurface drainage, where the DNN was evaluated against DRAINMOD in both FD fields (BFD and PFD) and CD fields (BCD and PCD).

The larger DNN advantage for WTD than for drainage flow suggests that the relative benefit of the data-driven approach was response dependent. One possible explanation is that the DNN directly used antecedent WTD and other field-state information, allowing it to learn short-term temporal dependence from observations. LSTM models have similarly reproduced groundwater-depth dynamics in previous applications \citep{Gholizadeh2023}. In contrast, DRAINMOD derives WTD through process-based representations of soil-water balance and hydraulic relationships whose performance depends on the representation and calibration of field-effective properties \citep{Skaggs2012}. The direct use of observed antecedent states may therefore have provided the DNN with a particular advantage for WTD prediction, although this remains a mechanistic interpretation because individual predictor and process contributions were not isolated.

Overall, both the individual-horizon and cross-horizon analyses demonstrate that the DNN provided stronger and more consistent predictive performance than DRAINMOD. The improvement was particularly pronounced for WTD, whereas the two models were more comparable for drainage flow, especially at BFD and BCD. The cross-horizon harmonic-mean performance analysis further indicates that the DNN maintained stronger performance across multiple forecast horizons, supporting its suitability for short-term field-scale prediction of both WTD and drainage flow.

\subsection{DNN performance under real-world conditions}
\label{sec:real_world_performance}

\subsubsection{Analysis of uncertainty in weather forecast input data}
\label{sec:weather_forecast_uncertainty}

The distributions of normalized weather-forecast residuals were approximately centered at zero and near-Gaussian, with their spread varying among weather variables and forecast lead times (Supplementary Figure~\ref*{sfig:forecast_errors}). Accordingly, random Gaussian noise was added to the forecast-related model inputs, with the variance of the injected noise matched to the empirical variance of the corresponding normalized forecast residuals. This analysis was intended to represent the uncertainty expected when measured future weather data are replaced by weather forecasts in operational applications.

For the individual daily forecasts, uncertainty generally increased with forecast lead time for precipitation and minimum and maximum air temperature. This pattern indicates that forecasts for more distant days were less certain than 1-day-ahead forecasts. The cumulative 3- and 7-day precipitation forecasts also showed increasing error because errors from individual days accumulated when precipitation was summed. In contrast, the error distributions of the 3- and 7-day average temperatures were comparable to those of the shorter forecast horizons. Averaging temperature over multiple days smoothed daily fluctuations and allowed errors of opposite directions to partially offset each other.

\begin{figure}[H]
    \centering
    \includegraphics[width=\textwidth]{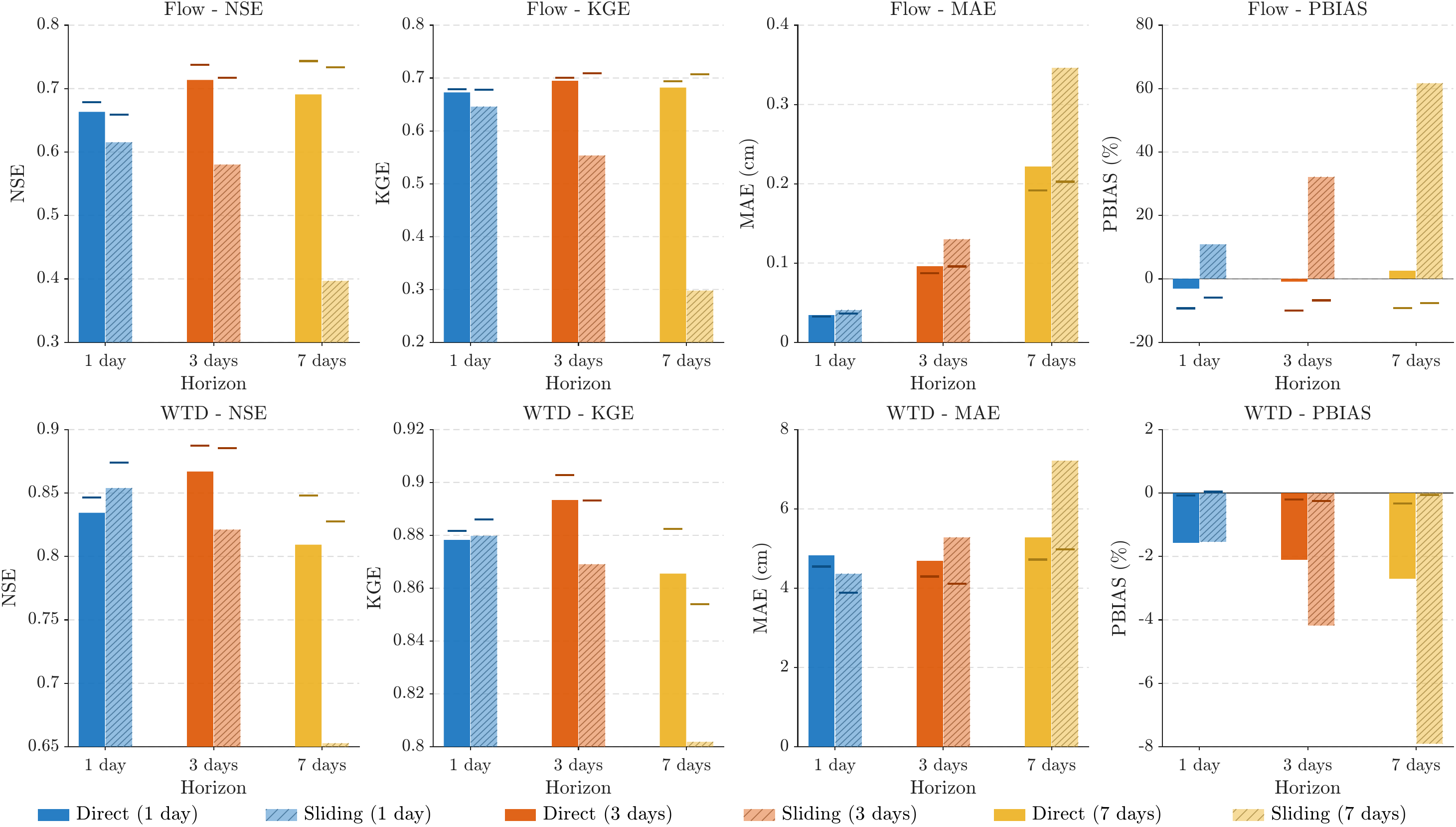}
    \caption{Comparison of the average performance of the Direct multi-horizon and Sliding one-step DNN approaches for flow and water-table-depth (WTD) prediction at the PCD field across 1-, 3-, and 7-day forecast horizons. Bars represent model performance when noise is added to the weather-forecast inputs in the test set, while the horizontal markers indicate the corresponding performance under ideal conditions, where the weather-forecast inputs are represented by measured weather data without added noise.}
    \label{fig:pcd_direct_vs_recursive}
\end{figure}

Introducing weather-forecast noise reduced the predictive performance of all DNN configurations, but the magnitude of the reduction differed between the direct multi-horizon and sliding one-step approaches (Figure~\ref{fig:pcd_direct_vs_recursive}). The direct multi-horizon models were generally more robust and experienced a smaller performance decline than the sliding one-step models. Under noisy inputs, the direct multi-horizon models mostly maintained acceptable to excellent performance. In contrast, sliding one-step model performance decreased substantially, particularly at the longer forecast horizons, and some flow metrics reached unsatisfactory levels. For example, at the 7-day horizon, the sliding one-step flow predictions showed a pronounced reduction in NSE and KGE and a substantial increase in MAE and PBIAS relative to their performance under measured weather inputs.

The greater sensitivity of the sliding one-step approach reflects sequential error propagation, as errors associated with uncertain weather inputs and predicted states are carried into subsequent forecast steps. Sensitivity also increased with forecast horizon and was greater for cumulative flow than for mean WTD, reflecting both increasing meteorological uncertainty and the accumulation of precipitation errors over multi-day periods. Although evaluated at larger spatial and temporal scales, this behavior is consistent with \citet{Liu2026}, who identified increasing precipitation-forecast error as a major source of streamflow-prediction uncertainty at longer lead times.

Similar patterns were observed for the remaining fields (Supplementary Section \ref*{ssec:direct_recursive}). Overall, direct multi-horizon prediction was more robust when weather-forecast uncertainty was substantial, whereas sliding one-step prediction may remain useful under lower uncertainty because it provides continuous daily flow and WTD trajectories for evaluating future hydrologic conditions and drainage-management strategies.

\begin{figure}[H]
    \centering
    \includegraphics[width=\textwidth]{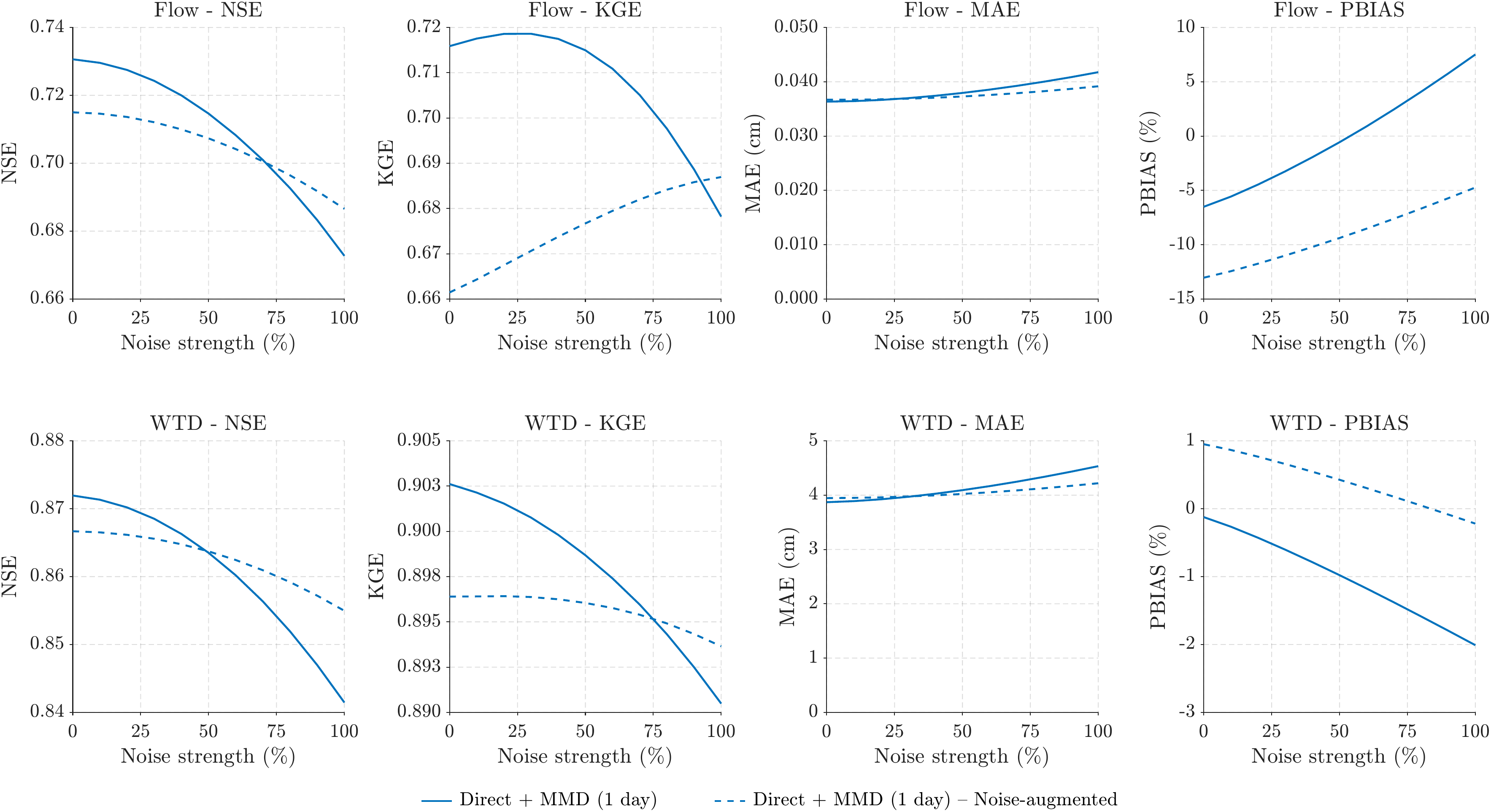}
    \caption{Sensitivity of the Direct model regularized with MMD to increasing noise strength in weather-forecast inputs for flow and water-table-depth (WTD) prediction at the PCD field for the 1-day forecast horizon. Solid lines represent the standard training configuration, whereas dashed lines represent noise-augmented training.}
    \label{fig:pcd_noise_train_1d}
\end{figure}

To reduce the loss of predictive performance caused by uncertainty in weather-forecast inputs, Gaussian noise was introduced into the forecast-related variables during model training. The noise distributions were parameterized using the variances of the normalized forecast residuals described in Section~\ref{sec:weather_uncertainty_methods}. This procedure exposed the model to perturbed weather inputs during training and encouraged it to predict the same flow and WTD targets despite uncertainty in the input data. After training, the models were evaluated by increasing the test-set noise from 0\% to 100\% of the observed forecast-error variance. The resulting performance in PCD field for 1-day ahead prediction is presented in Figure~\ref{fig:pcd_noise_train_1d}.

The model trained with noise was generally more robust as the strength of the test-set noise increased (Figure ~\ref{fig:pcd_noise_train_1d}). The model trained under ideal conditions showed steeper reductions in NSE and KGE and larger increases in MAE for both flow and WTD. At 100\% of the observed noise strength, the noise-trained model achieved higher NSE and lower MAE than the model trained with measured weather inputs. For flow, NSE was 0.69 for the noise-trained model and 0.67 for the ideal-condition model, while MAE was 0.039 and 0.042~cm, respectively. For WTD, the corresponding NSE values were 0.86 and 0.84, and MAE values were 4.2 and 4.5~cm. The noise-trained model also maintained smaller absolute PBIAS at the highest noise level.

The improved robustness of the noise-trained model can be attributed to its exposure to a wider range of weather-input conditions during training. Training only with measured weather may cause the model to rely on small variations in the meteorological inputs that are not reproduced accurately by operational forecasts. Introducing noise broadens the range of conditions encountered during training and therefore acts as a form of data augmentation and regularization. A similar benefit was reported by \citet{Luo2025}, who found that adding a small amount of random noise during LSTM training improved generalization for river-water-level prediction. In the present study, however, the perturbations were parameterized from empirical forecast-error distributions for precipitation and air temperature rather than introduced as arbitrary random noise. The augmentation therefore represented both a regularization strategy and the level of meteorological uncertainty expected during operational forecasting.

This improvement in robustness involved a modest trade-off under ideal conditions. At zero test-set noise, the noise-trained model generally showed slightly lower performance than the model trained with unperturbed weather inputs, particularly for flow NSE and KGE. This indicates that excessive training noise may reduce the model's ability to reproduce relationships present when weather inputs are highly accurate. The magnitude of the injected noise should therefore be selected to balance predictive accuracy under low-uncertainty conditions with robustness under realistic forecast uncertainty. Similar responses were observed for the remaining fields and forecast horizons (Supplementary Section \ref*{ssec:noise_training}).

\subsubsection{Predictive performance of DNN and DRAINMOD under limited field-data availability}
\label{sec:limited_training_data}

Long-term field observations are not always available for model development, and collecting several years of hydrologic data can be costly and delay operational implementation. Therefore, the feasibility of predicting short-term drainage flow and WTD using only two years of observations was evaluated. Two data-partitioning schemes were examined for each model using a two-year rolling-origin evaluation. For DRAINMOD, the first scheme used one year for calibration and one year for validation, whereas the second scheme used the full two-year period for calibration without a separate validation period. For the DNN, the first scheme used one year for training and one year for validation, whereas the second scheme used 1.5 years for training and six months for validation, with the validation block selected using the rotation procedure described in Section~\ref{sec:limited_data_methods}.

\begin{figure}[H]
    \centering
    \includegraphics[width=\textwidth]{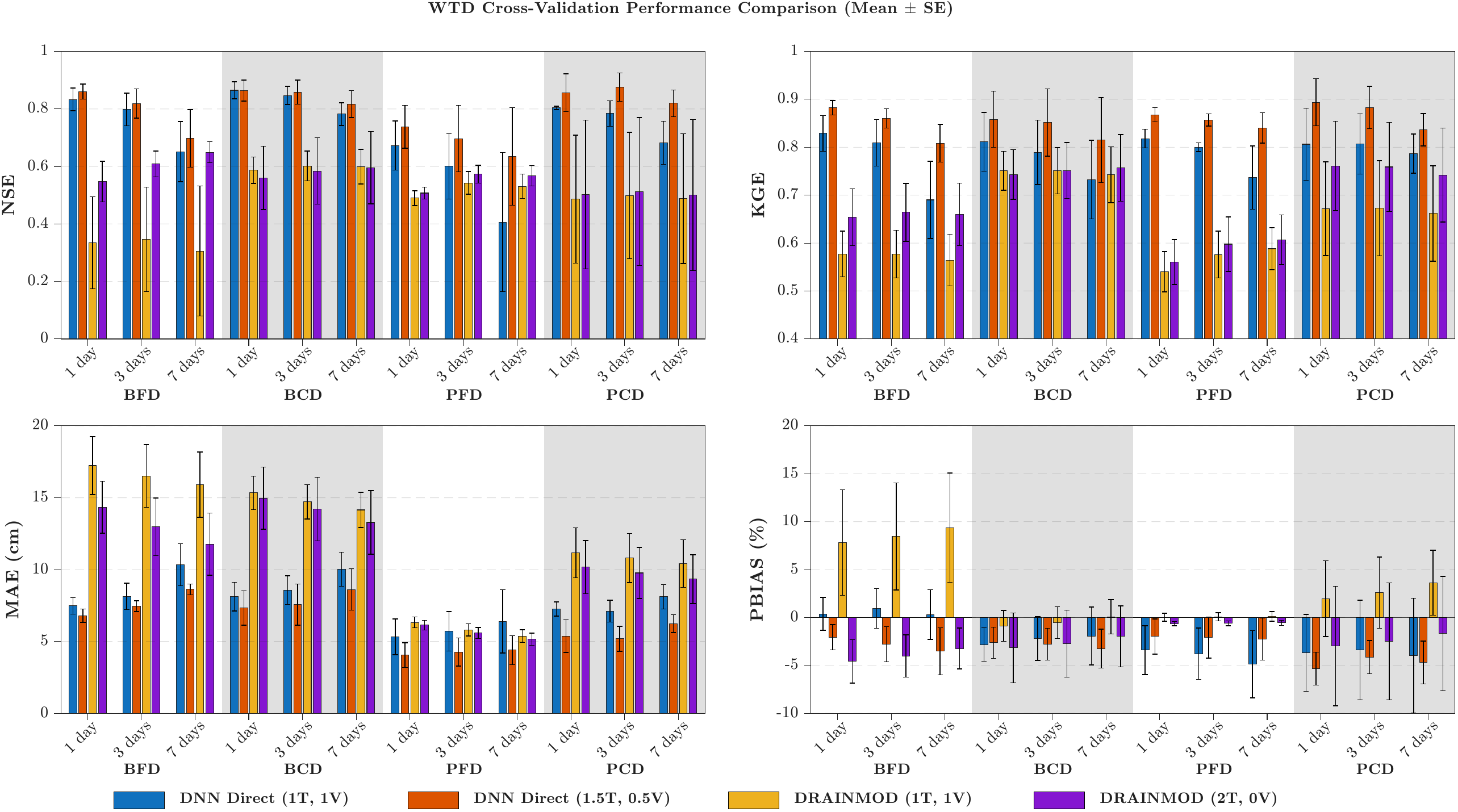}
    \caption{Cross-validation performance of DNN and DRAINMOD for predicting water-table depth (WTD) across the BFD, BCD, PFD, and PCD fields at 1-, 3-, and 7-day forecast horizons. Bars show mean performance across cross-validation folds, with error bars representing standard error (SE). DNN Direct (1T, 1V) denotes the direct DNN trained with 1 water year and validated with 1 water year, whereas DNN Direct (1.5T, 0.5V) uses 1.5 water years for training and 0.5 water year for validation. DRAINMOD (1T, 1V) represents calibration using 1 water year and validation using 1 water year, while DRAINMOD (2T, 0V) represents calibration using the full 2-year period without a separate validation period.}
    \label{fig:2year_data_wtd}
\end{figure}

\begin{figure}[H]
    \centering
    \includegraphics[width=\textwidth]{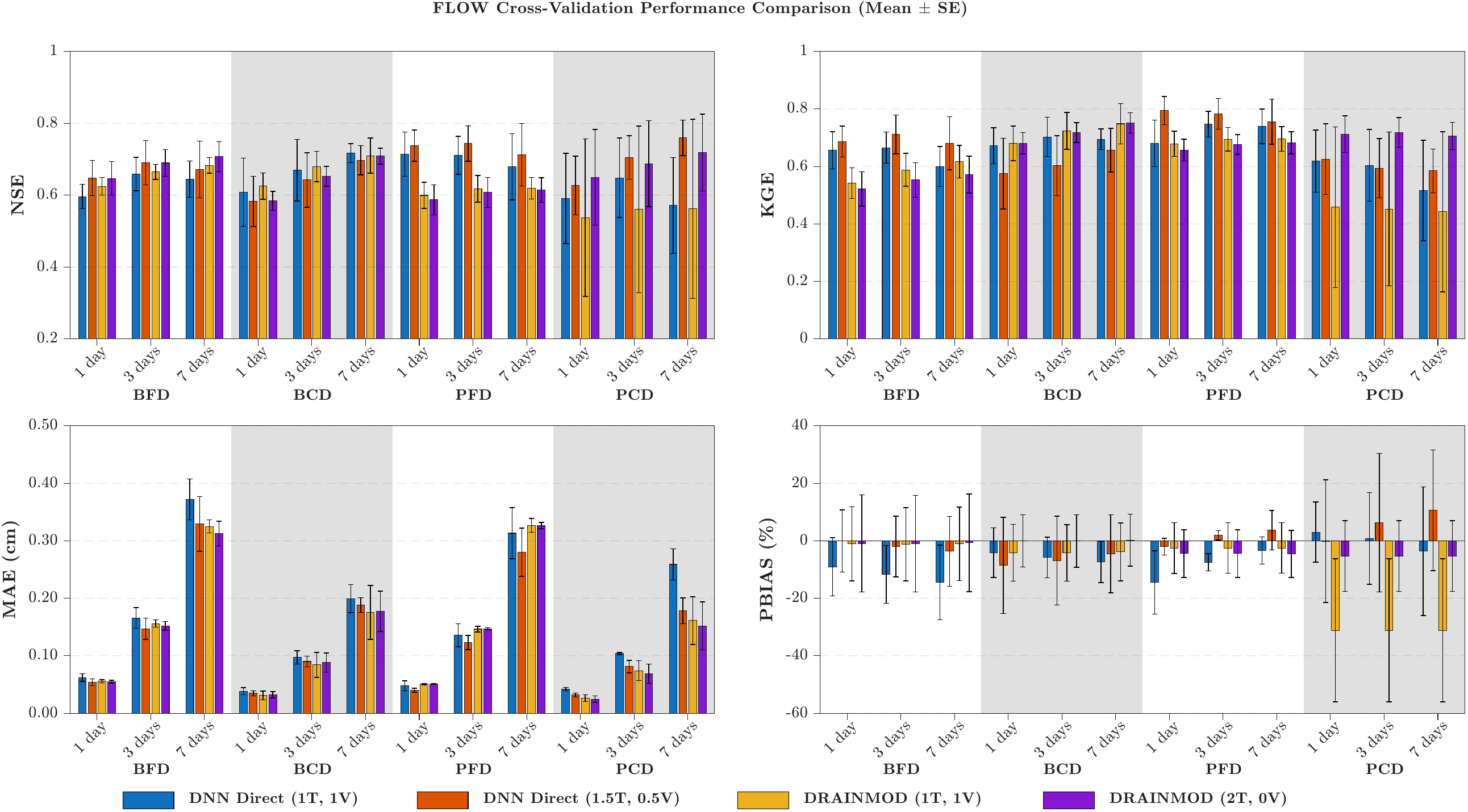}
    \caption{Cross-validation performance of DNN and DRAINMOD for predicting flow across the BFD, BCD, PFD, and PCD fields at 1-, 3-, and 7-day forecast horizons. Bars show mean performance across cross-validation folds, with error bars representing standard error (SE). DNN Direct (1T, 1V) denotes the direct DNN trained with 1 water year and validated with 1 water year, whereas DNN Direct (1.5T, 0.5V) uses 1.5 water years for training and 0.5 water year for validation. DRAINMOD (1T, 1V) represents calibration using 1 water year and validation using 1 water year, while DRAINMOD (2T, 0V) represents calibration using the full 2-year period without a separate validation period.}
    \label{fig:2year_data_flow}
\end{figure}

 The mean test-set performance of DRAINMOD and the DNN under the two-year rolling-origin evaluation is presented for WTD and flow in Figures~\ref{fig:2year_data_wtd} and~\ref{fig:2year_data_flow}, respectively. DRAINMOD performance ranged from unsatisfactory to excellent for WTD, depending on the field, horizon, metric, and calibration scheme, while its flow performance generally ranged from acceptable to excellent. As observed in longer-data conditions, DRAINMOD reproduced drainage flow more consistently than WTD. The performance of WTD showed greater variability between the test periods, particularly for BFD and PCD, as indicated by the larger standard errors in NSE, MAE, and PBIAS.
 
For DRAINMOD, using both available years for calibration generally improved or maintained test-period performance relative to the one-year calibration and one-year validation scheme. The improvement was particularly evident for WTD, for which the two-year calibration scheme generally produced higher NSE and KGE and lower MAE. This result indicates that, when data availability is limited, reserving half of the observations for validation may remove hydrological information from the calibration. Including both years exposed the model to a wider range of precipitation, drainage, and WTD conditions and allowed the optimized parameters to represent the test-period conditions more effectively. The use of narrow, physically meaningful, and field-specific parameter bounds was also important because it constrained the optimization and reduced the likelihood of obtaining unrealistic parameter combinations despite the absence of a separate validation period.

All DNN training schemes produced acceptable to excellent performance for both WTD and flow (Figures ~\ref{fig:2year_data_wtd} and ~\ref{fig:2year_data_flow}). The 1.5T--0.5V scheme generally produced higher NSE and KGE and lower MAE than the 1T--1V scheme, particularly for WTD and at longer forecast horizons. Overall, the 1.5T--0.5V partitioning strategy was more effective than the 1T--1V scheme under the evaluated two-year data constraint. This response is consistent with \citet{Fathi2025}, who found that LSTM rainfall--runoff performance improved as the length of the training record increased. Although substantially longer training periods were evaluated in their study, both findings highlight the benefit of exposing LSTM models to a wider range of hydrologic conditions during training.

The improved performance of the 1.5-year training scheme may reflect both the increased training duration and the validation-window selection procedure, although their individual contributions cannot be distinguished. A six-month period associated with higher validation errors may reflect distinct hydrologic conditions, measurement uncertainty, or patterns insufficiently represented in the remaining training data. Incorporating such periods into the training dataset may improve the model's ability to capture hydrologic variability, while a separate six-month validation period remains available for early stopping. Consequently, the selected partition increased the amount of training data while maintaining an independent validation period, with its predictive effectiveness evaluated using the subsequent test WY.

The comparison between DNN and DRAINMOD followed a pattern similar to that observed with longer records. The DNN substantially outperformed DRAINMOD for WTD across fields and forecast horizons, whereas differences were smaller for flow, particularly at BFD and BCD. These results demonstrate that useful short-term flow and WTD predictions can be developed from two years of field observations when a larger proportion of the available data is allocated to model training or calibration. However, DNN performance remained lower than that of models trained with longer field records, indicating that the amount and diversity of field-specific training data remain important constraints. Similar limitations under data-scarce conditions were reported by \citet{Ouyang2025}, who found that transfer learning from a larger hydrologic dataset improved streamflow prediction relative to locally trained LSTM models. Among the approaches evaluated here, the DNN with 1.5 years of training and six months of validation provided the most consistent performance and was therefore used in the subsequent multi-field analysis.

\subsubsection{DNN with pooled data}
\label{sec:multiple_field_training}

\begin{figure}[H]
    \centering
    \includegraphics[width=\textwidth]{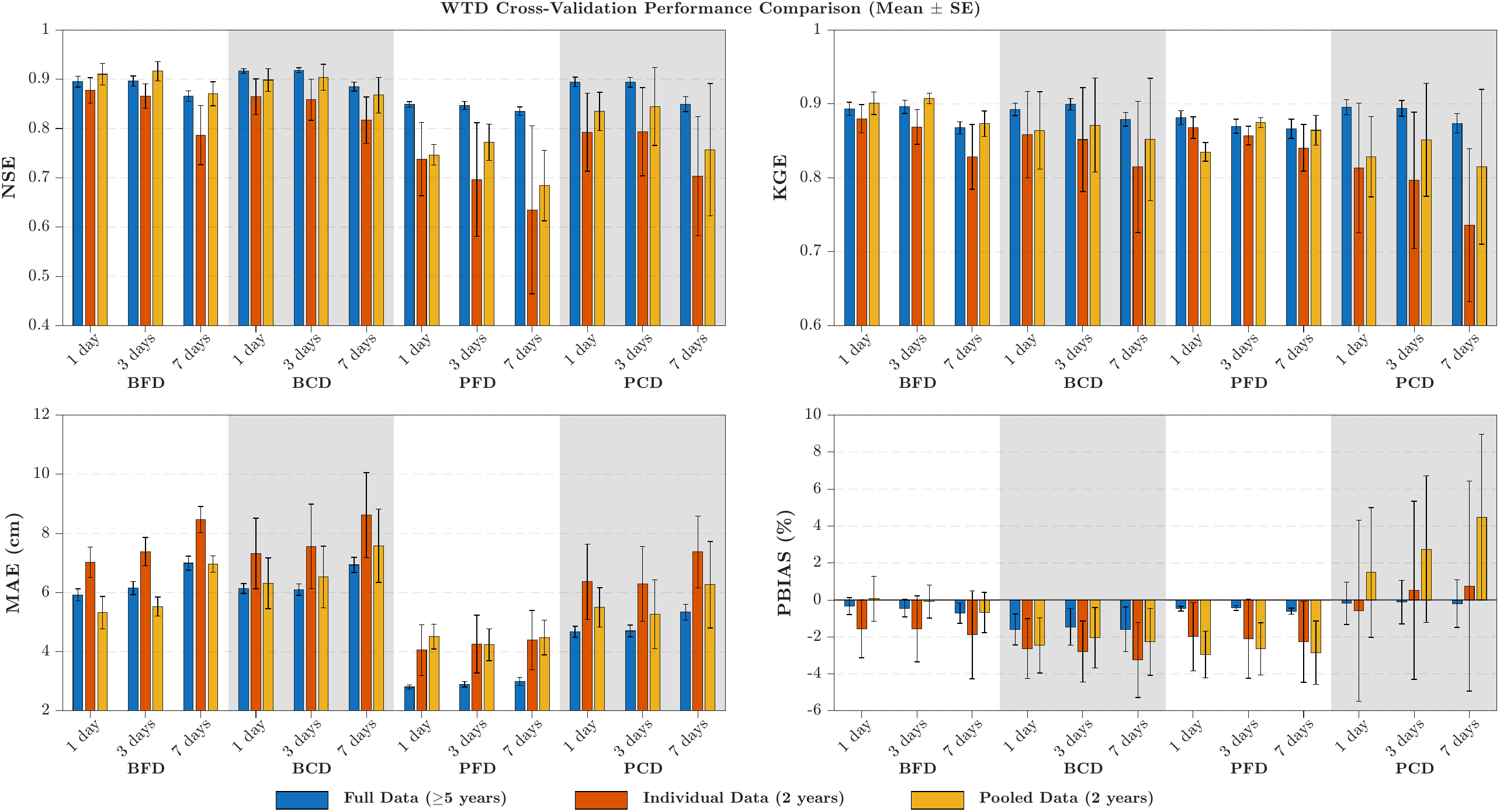}
    \caption{Cross-validation performance of DNNs for predicting water-table depth (WTD) across the BFD, BCD, PFD, and PCD fields at 1-, 3-, and 7-day forecast horizons. Bars show mean performance across matched test water years, with error bars representing standard error (SE). Full data denotes the field-specific direct DNN developed with at least five water years of data (five training and one validation year for FD fields; four training and one validation year for CD fields); individual data denotes the field-specific direct DNN trained using 1.5 years and validated using 0.5 year of data; and pooled data denotes the shared direct DNN trained on pooled two-year datasets from all four fields, with 1.5-year training and 0.5-year validation allocation per field.}
    \label{fig:global_wtd}
\end{figure}

\begin{figure}[H]
    \centering
    \includegraphics[width=\textwidth]{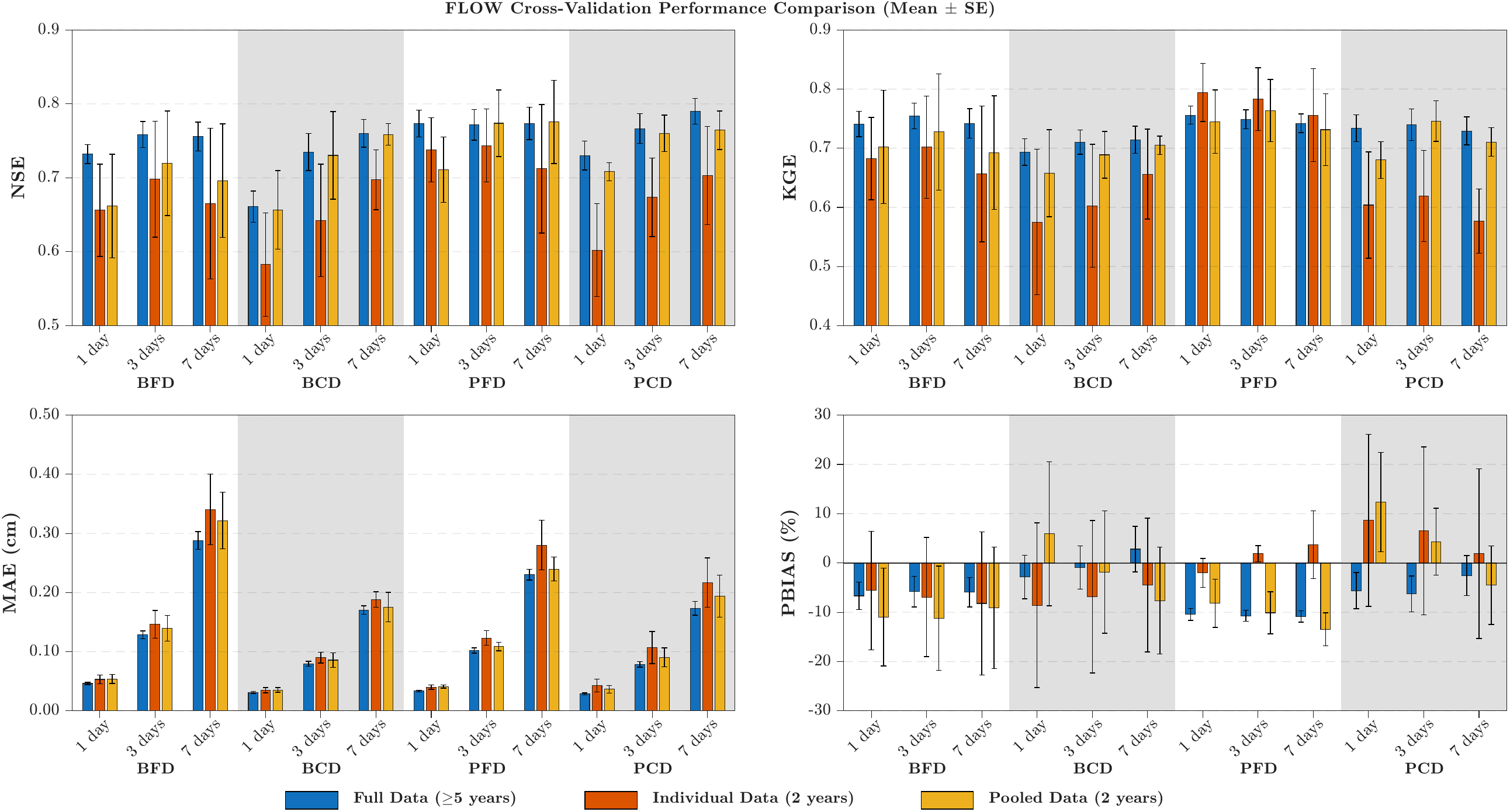}
    \caption{Cross-validation performance of DNNs for predicting flow across the BFD, BCD, PFD, and PCD fields at 1-, 3-, and 7-day forecast horizons. Bars show mean performance across matched test water years, with error bars representing standard error (SE). Full data denotes the field-specific direct DNN developed with at least five water years of data (five training and one validation year for FD fields; four training and one validation year for CD fields); individual data denotes the field-specific direct DNN trained using 1.5 years and validated using 0.5 year of data; and pooled data denotes the shared direct DNN trained on pooled two-year datasets from all four fields, with 1.5-year training and 0.5-year validation allocation per field.}
    \label{fig:global_flow}
\end{figure}

Although the preceding analysis demonstrated that short-term predictions could be obtained using only two years of field observations, models trained on limited data generally exhibited lower predictive performance than those trained on longer records. To investigate whether pooling observations across fields could compensate for limited field-specific data, the two-year datasets from all four fields were combined to train a single pooled-data DNN. The Pooled-data DNN was evaluated against the individual-data DNNs trained separately for each field with two years of data and the full-data DNNs  developed using longer field-specific records (Figures~\ref{fig:global_wtd} and~\ref{fig:global_flow}).

The Pooled-data DNN generally outperformed the individual-data DNN (Figures~\ref{fig:global_wtd} and~\ref{fig:global_flow}). Improvements were particularly evident for WTD predictions, with the pooled model generally achieving higher NSE and KGE values and lower MAE across fields and prediction horizons. The largest gains occurred for field–horizon combinations where limited training data led to greater performance declines, particularly at longer prediction horizons for PFD and PCD. In many cases, the pooled-data DNN approached the predictive performance of the full-data DNNs. These findings indicate that pooling observations across fields can substantially reduce the performance gap associated with limited field-specific data availability.

This improvement indicates that the pooled datasets contained transferable information about the relationships among meteorological conditions, antecedent hydrologic states, drainage flow, and WTD. Rather than learning these relationships from only two years of field-specific observations, the pooled-data DNN learned a shared representation across fields. This benefit is consistent with \citet{Kratzert2024}, who showed that LSTM rainfall--runoff models trained across multiple basins can outperform models trained independently for individual basins, partly because multi-basin training exposes the network to greater hydrologic diversity. Although the spatial scale and hydrologic processes differ, a similar mechanism may have contributed here, while the field embeddings allowed the shared representation to retain persistent differences among fields.

Field embeddings enabled the shared DNN to distinguish among fields while learning from pooled observations, allowing it to account for field-specific differences in drainage flow and WTD responses. Similarly, \citet{Khoshkalam2025} found that grouping watersheds based on shared hydrologic and ecological characteristics improved LSTM transfer learning under limited-data conditions. However, unlike their approach, the present DNN used trainable field embeddings rather than predefined site characteristics to distinguish fields and develop field-specific predictions within a shared modeling framework.

Overall, pooling observations across fields with limited datasets improved model performance and produced results close to those of field-specific models developed from substantially longer records. The pooled-data DNN framework therefore reduced the field-specific data requirement by transferring shared hydrologic information while preserving differences among fields. These findings highlight the potential of multi-field learning for developing reliable short-term drainage flow and WTD prediction models when long-term field-specific observations are unavailable.

\subsection{Practical applications, implications, and future work}
\label{sec:applications_future_work}

\subsubsection{Agricultural management applications}

The results demonstrate the potential of DNNs for short-term prediction of field-scale drainage flow and WTD under both FD and CD conditions. Reliable forecasts of these variables can support several research and monitoring applications. At monitored research sites, the models could be used to estimate short gaps in flow or WTD records when sensor measurements are temporarily unavailable. Short-term predictions can also provide advance information on field wetness and drainage response, which may improve the timing of water-quality sampling and help researchers capture hydrologically important periods.

For agricultural management, predicted WTD and drainage flow can provide farmers with information on field wetness, trafficability, and the suitability of the field for machinery operations, planting, and harvest. These predictions may also support decisions regarding fertilizer-application timing. Nutrient transport through subsurface drainage is strongly related to drainage-flow magnitude, particularly when fertilizer application is followed by substantial rainfall and drainage \citep{williams2025hydrologic}. Therefore, identifying periods with predicted elevated drainage could help avoid fertilizer application immediately before conditions associated with increased nutrient-loss risk \citep{MUMBI2025109606}. This application could reduce nutrient losses while improving fertilizer-management efficiency; however, operational decisions should also consider crop nutrient demand, soil conditions, forecast uncertainty, and existing nutrient-management recommendations.

The proposed framework has additional potential for CD systems because the weir setting can be included as a management input. \citet{Miller2022} demonstrated that automated CD systems can alter field hydrologic responses, including delaying peak tile discharge following rainfall events. Short-term predictions of drainage flow and WTD could provide advance information on field hydrologic conditions to inform future CD management decisions. However, the present study focused on evaluating predictive performance under recorded drainage-management conditions rather than assessing alternative weir adjustments or their management outcomes. Further development and validation would therefore be needed before the framework could be used to evaluate different outlet-management strategies.

\subsubsection{Future research and development}

Future research should integrate the predictive framework with optimization algorithms for adaptive (active) management of weir settings in automated CD structures and evaluate multiple objectives, including crop yield, field trafficability, drainage reduction, nutrient-loss mitigation, and water availability for reuse. Such systems could initially collect field observations over a monitoring period, such as the two years evaluated in this study, to learn field hydrologic behavior and subsequently use field measurements and weather forecasts to predict future flow and WTD, informing automated weir adjustments. Development of user-oriented decision-support tools could allow farmers, drainage managers, and researchers to evaluate predicted field conditions, compare alternative management actions, and select strategies that balance agricultural production and water-quality goals. Additional field-scale validation across a wider range of soils, climates, crops, and drainage-system designs will be necessary to evaluate the transferability and operational reliability of the proposed approach.

Automated CD systems could incorporate predicted flow and WTD into an optimization framework to improve water-quality management by identifying weir settings that reduce peak flow or retain water during periods of elevated nutrient-loss risk. For example, controlled pre-event water-table drawdown could be evaluated as a strategy for increasing available soil-water storage before a major rainfall event, followed by water retention after the event to reduce drainage and associated nutrient losses. In drainage-water-recycling systems, predicted drainage volumes could also support decisions regarding diversion of drainage water to a storage pond and management of available pond storage. Advance estimates of incoming drainage flow could help ensure sufficient storage capacity before high-flow periods while retaining water for later irrigation use.

Future studies should also evaluate multiple management objectives, including crop yield, field trafficability, drainage reduction, nutrient-loss mitigation, and water availability for reuse. Development of user-oriented decision-support tools could allow farmers, drainage managers, and researchers to evaluate predicted field conditions, compare alternative management actions, and select strategies that balance agricultural production and water-quality goals. Additional field-scale validation across a wider range of soils, climates, crops, and drainage-system designs will be necessary to evaluate the transferability and operational reliability of the proposed approach.

\section{Conclusions}

This study developed and evaluated an LSTM-based DNN for short-term prediction of drainage flow and WTD in field-scale subsurface drainage systems under free- and controlled-drainage conditions. Predictions were evaluated at 1-, 3-, and 7-day horizons and compared with DRAINMOD, while additional analyses examined performance under conditions more representative of operational applications, including meteorological forecast uncertainty and limited field-specific observations. Under ideal conditions, the DNN provided consistently strong performance for both flow and WTD. Direct multi-horizon and sliding one-step prediction produced broadly comparable accuracy when measured future weather was available, while MMD regularization generally improved performance across test years. The DNN advantage over DRAINMOD was most pronounced for WTD, with mean NSE ranging from 0.70 to 0.91 compared with 0.29 to 0.60 for DRAINMOD, and KGE ranging from 0.83 to 0.92 compared with 0.57 to 0.76. Differences were smaller for flow, with mean NSE ranging from 0.64 to 0.78 for the DNN and from 0.58 to 0.71 for DRAINMOD, and KGE ranging from 0.68 to 0.75 and from 0.54 to 0.70, respectively.

Meteorological forecast uncertainty reduced DNN performance, particularly at longer horizons. Sliding one-step prediction was more sensitive than direct multi-horizon prediction because errors in weather inputs and predicted states accumulated across successive forecast steps. However, noise-augmented training improved model resilience to uncertain weather inputs. Short-term predictions were also evaluated using only two years of field observations. Results showed that allocating a larger portion of the available data to training improved DNN performance, with the 1.5-year-training/0.5-year-validation scheme generally outperforming the 1-year-training/1-year-validation scheme. Pooling the two-year datasets from multiple fields further improved performance relative to individually trained limited-data models and approached that of field-specific models trained with longer records, suggesting that the pooled-data DNN captured transferable predictive information while retaining field-specific differences.

Overall, the findings demonstrate the potential of LSTM-based DNNs for short-term field-scale prediction of drainage flow and WTD, providing advance information relevant to drainage management, field operations, and hydrologic monitoring. Evaluation across a broader range of soils, climates, cropping systems, and drainage designs is needed to assess transferability beyond the study fields. Future research should investigate the integration of short-term predictions with weir optimization and automated drainage control structures.

\section*{CRediT authorship contribution statement}

\textbf{Ashkan Tehrani:} Writing -- Original draft; Writing -- Review and editing; Conceptualization; Methodology; Formal Analysis; Visualization; Data curation. \textbf{Ramin Akbari:} Writing -- Review and editing; Conceptualization; Methodology; Visualization; Investigation. \textbf{Ehsan Ghane:} Writing -- Review and editing; Data curation; Investigation; Supervision; Funding acquisition. \textbf{Jiyoon Yi:} Writing -- Review and editing; Investigation.

\section*{Acknowledgment}

This work was funded by the Michigan Department of Agriculture and Rural Development (MDARD, Grant No: 791N7700580). The authors express gratitude to Babak Dialameh, Jason Piwarski, Joseph Letavis, Samantha Smith, Sami Shokrana, Yousef Abdalaal, and Emeka Aniekwensi for data collection and processing.The authors also acknowledge the computational resources and technical support provided by the Institute for Cyber-Enabled Research (ICER) and the High Performance Computing Center (HPCC) at Michigan State University, which supported deep learning model development.

\section*{Declaration of competing interests}

The authors have no competing interests to declare that are relevant to the content of this article.

\section*{Declaration of generative AI and AI-assisted technologies in the writing process}

During the preparation of this work, the author(s) used AI tools to improve the readability of the paper. After using this tool/service, the author(s) reviewed and edited the content as needed and take(s) full responsibility for the content of the published article.

\pagebreak

\bibliographystyle{elsarticle-harv}
\bibliography{references}

\end{spacing}
\end{document}


{\raggedright
{\bfseries\fontsize{16}{19}\selectfont \papertitle\par}
\vspace{18pt}

{\bfseries \fontsize{12}{14} \selectfont
Ashkan Tehrani$^{a}$,
Ramin Akbari$^{b}$,
Ehsan Ghane$^{a,*}$,
and Jiyoon Yi$^{a}$\par}
\vspace{6pt}

{\fontsize{10}{12}\selectfont
$^{a}$Michigan State University, Department of Biosystems and Agricultural Engineering,
East Lansing, MI 48824, USA\par
$^{b}$Michigan State University, Department of Computer Science and Engineering,
East Lansing, MI 48824, USA\par}
\vspace{12pt}
}

{\noindent\footnotesize
\textbf{*}Corresponding author:
\href{mailto:ghane@msu.edu}{ghane@msu.edu}
\par}

\newpage
\vspace{16pt}

{\small
\tableofcontents

\vspace{8pt}

\listoftables

\vspace{8pt}

\listoffigures
}

\newpage

\section*{Table S1}

\begin{table}[H]
\centering
\caption[DRAINMOD parameters included in the genetic-algorithm calibration, with\ldots]{DRAINMOD parameters included in the genetic-algorithm calibration, with field-specific search ranges and optimization increments. BL ranges applied to BFD and BCD, and PA ranges applied to PFD and PCD fields.}
\label{stab:drainmod_parameters}
\scriptsize

\resizebox{\textwidth}{!}{\begin{tabular}{p{2.8cm}p{8.2cm}p{1.5cm}cccc}
\hline
Parameter & Definition & Unit & BL range & PA range & BL step & PA step \\
\hline

Maximum surface-storage depth &
Maximum depth of surface depressional storage before excess water is removed as surface runoff. &
cm & 0.50--2.00 & 0.50--2.00 & 0.05 & 0.05 \\

Kirkham depth &
Surface-ponding depth parameter used for the Kirkham drainage solution under ponded conditions. &
cm & 0.25--1.00 & 0.25--1.00 & 0.05 & 0.05 \\

\(K_{\mathrm{lat},1}\) &
Effective lateral saturated hydraulic conductivity assigned to soil layer 1. &
cm h\(^{-1}\) & 0.01--3.00 & 1.00--10.00 & 0.05 & 0.20 \\

\(K_{\mathrm{lat},2}\) &
Effective lateral saturated hydraulic conductivity assigned to soil layer 2. &
cm h\(^{-1}\) & 0.01--3.00 & 1.00--10.00 & 0.05 & 0.20 \\

\(K_{\mathrm{lat},3}\) &
Effective lateral saturated hydraulic conductivity assigned to soil layer 3. &
cm h\(^{-1}\) & 0.01--2.00 & 1.00--10.00 & 0.05 & 0.20 \\

\(K_{\mathrm{lat},4}\) &
Effective lateral saturated hydraulic conductivity assigned to soil layer 4. &
cm h\(^{-1}\) & 0.01--2.00 & 5.00--50.00 & 0.05 & 0.20 \\

\(K_{\mathrm{lat},5}\) &
Effective lateral saturated hydraulic conductivity assigned to soil layer 5. &
cm h\(^{-1}\) & 0.01--1.00 & 5.00--50.00 & 0.05 & 0.20 \\

\(H_r\) &
Hydraulic head (water level) at the lateral seepage boundary. &
cm & 10--100 & 10--100 & 10 & 10 \\

\(L_r\) &
Horizontal distance from the modeled field to the lateral seepage boundary. &
cm & 1000--9000 & 1000--9000 & 100 & 100 \\

\(K_{\mathrm{lat,LS}}\) &
Effective lateral saturated hydraulic conductivity. &
cm h\(^{-1}\) & 0--10 & 3--20 & 0.10 & 0.20 \\

\(\Delta VD_{0-30}\) &
Increment in cumulative drainable-water volume per unit area as WTD changes from 0 to 30 cm. &
cm & 0.30--2.40 & 1.20--3.60 & 0.10 & 0.10 \\

\(\Delta VD_{30-60}\) &
Increment in cumulative drainable-water volume per unit area as WTD changes from 30 to 60 cm. &
cm & 0.30--2.40 & 1.20--3.60 & 0.10 & 0.10 \\

\(\Delta VD_{60-90}\) &
Increment in cumulative drainable-water volume per unit area as WTD changes from 60 to 90 cm. &
cm & 0.30--2.40 & 1.20--3.60 & 0.10 & 0.10 \\

\(\Delta VD_{90-120}\) &
Increment in cumulative drainable-water volume per unit area as WTD changes from 90 to 120 cm. &
cm & 0.30--2.40 & 1.20--3.60 & 0.10 & 0.10 \\

\(\Delta VD_{120-160}\) &
Increment in cumulative drainable-water volume per unit area as WTD changes from 120 to 160 cm. &
cm & 0.40--3.20 & 1.60--4.80 & 0.10 & 0.10 \\

\(b_1\) &
Scale coefficient in the exponential upward-flux relationship, equal to the modeled upward flux at \(W=0\). &
cm h\(^{-1}\) & 0.10--1.00 & 0.10--1.00 & 0.005 & 0.005 \\

\(b_2\) &
Exponential decay coefficient controlling the decrease in upward flux with increasing WTD in \(UF(W)=b_1\exp(b_2W)\). &
cm\(^{-1}\) & -0.20-- -0.03 & -0.20-- -0.03 & 0.005 & 0.005 \\

\hline
\end{tabular}}
\end{table}

\newpage

\section*{Figure S1}

\begin{figure}[H]
\centering
\includegraphics[width=\textwidth]{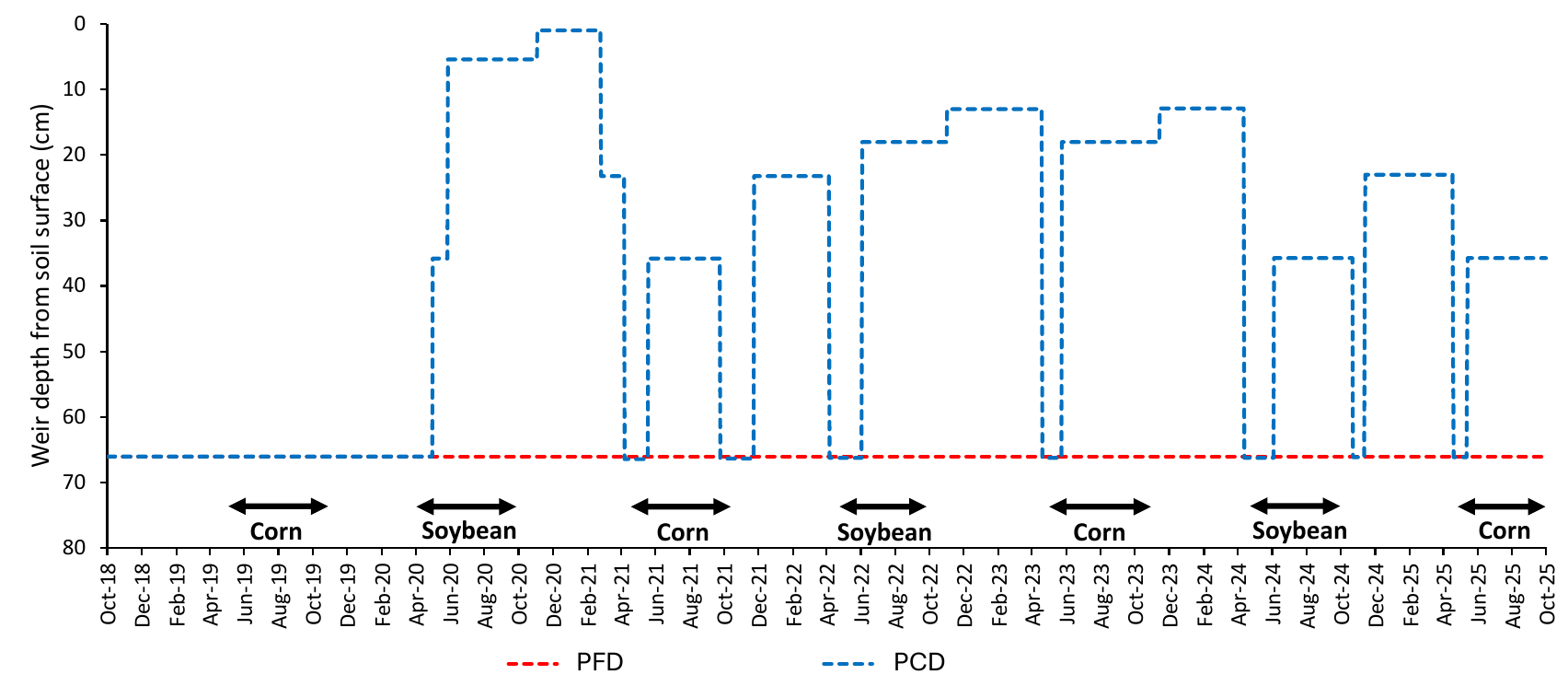}
\caption[Weir management and cropping at the PA site, including the free drainage\ldots]{Weir management and cropping at the PA site, including the free drainage (PFD) and controlled drainage (PCD) fields. The zero depth is at the ground surface.}
\label{sfig:pa_weir_management}
\end{figure}

\newpage

\section*{Figure S2}

\begin{figure}[H]
\centering
\includegraphics[width=\textwidth]{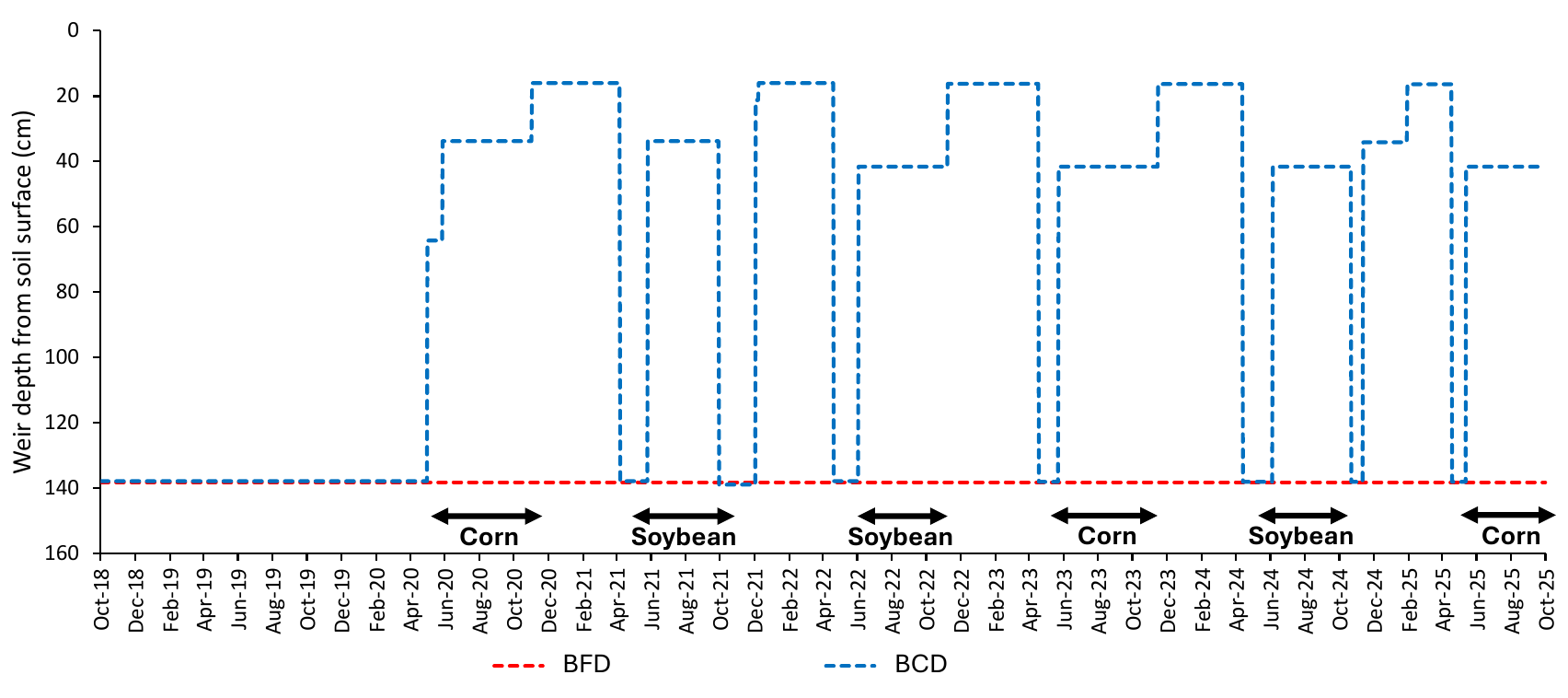}
\caption[Weir management and cropping at the BL site, including the free drainage\ldots]{Weir management and cropping at the BL site, including the free drainage (BFD) and controlled drainage (BCD) fields. The zero depth is at the ground surface.}
\label{sfig:bl_weir_management}
\end{figure}

\newpage

\section*{Figure S3}

\begin{figure}[H]
\centering
\includegraphics[width=0.8\textwidth]{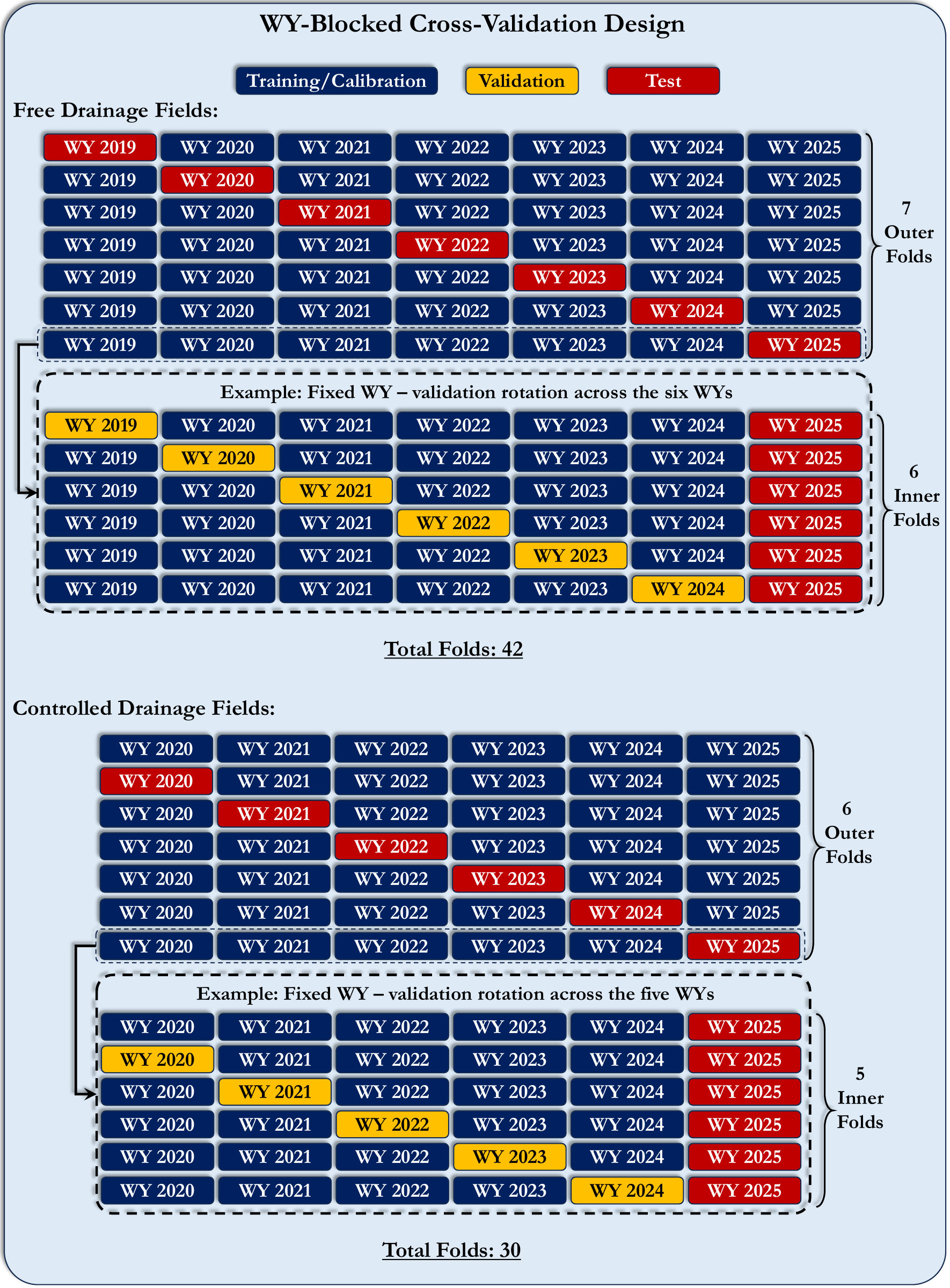}
\caption[WY-blocked cross-validation design for the free-drainage (FD) and\ldots]{WY-blocked cross-validation design for the free-drainage (FD) and controlled-drainage (CD) fields. For each test water year (WY), the validation WY was rotated across all remaining WYs, while the remaining WYs were used for model development. This resulted in 42 folds per FD field (7 test WYs $\times$ 6 validation WYs) and 30 folds per CD field (6 test WYs $\times$ 5 validation WYs). For performance summarization, folds sharing the same test WY were first averaged before variability across independent test WYs was calculated.}
\label{sfig:wy_blocked_cv}
\end{figure}

\newpage

\section*{Figure S4}

\begin{figure}[H]
\centering
\includegraphics[width=\textwidth]{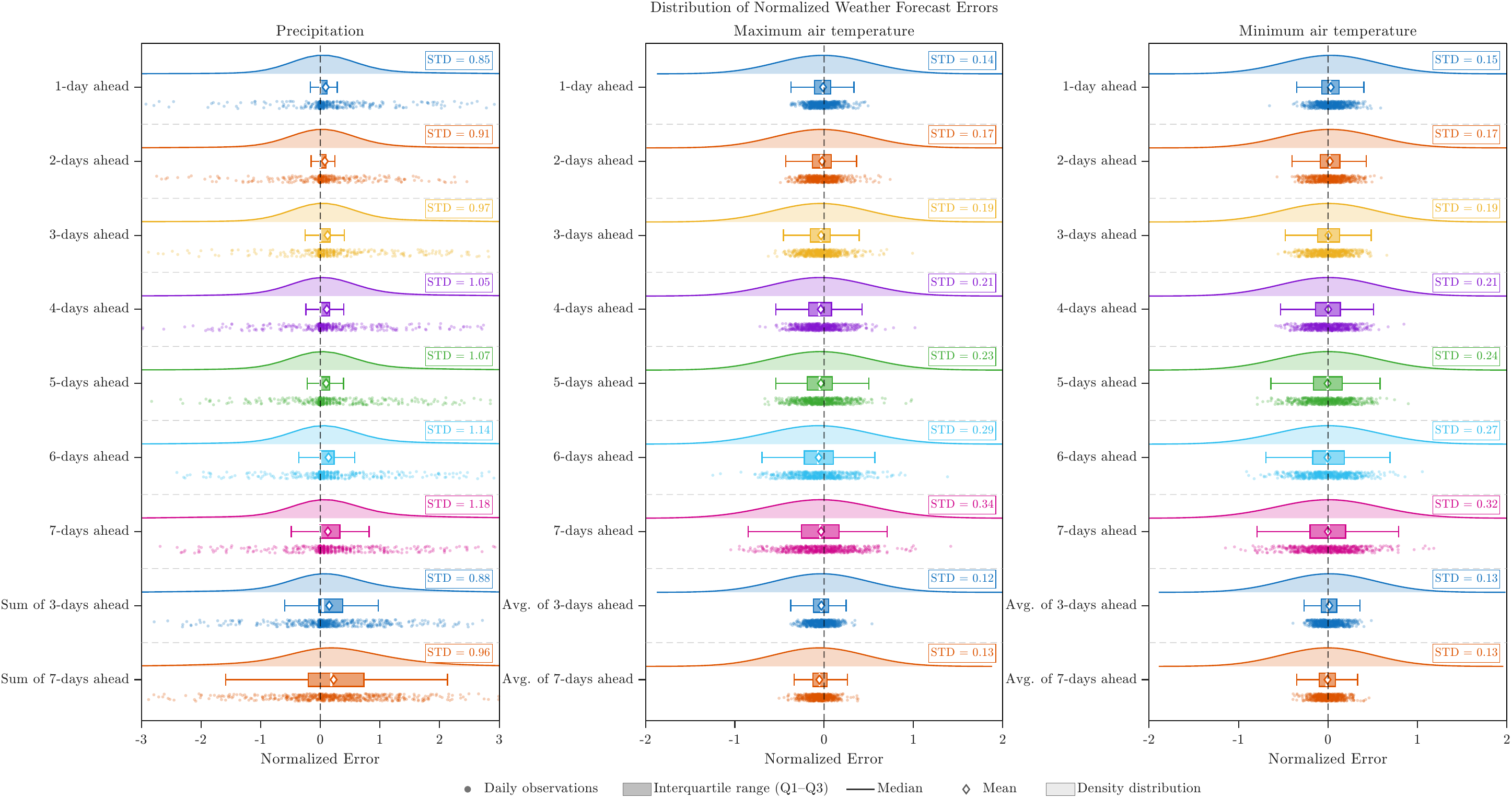}
\caption{Distribution of normalized weather-forecast residuals.}
\label{sfig:forecast_errors}
\end{figure}

\newpage

\section*{Figure S5}

\begin{figure}[H]
\centering
\includegraphics[width=0.9\textwidth]{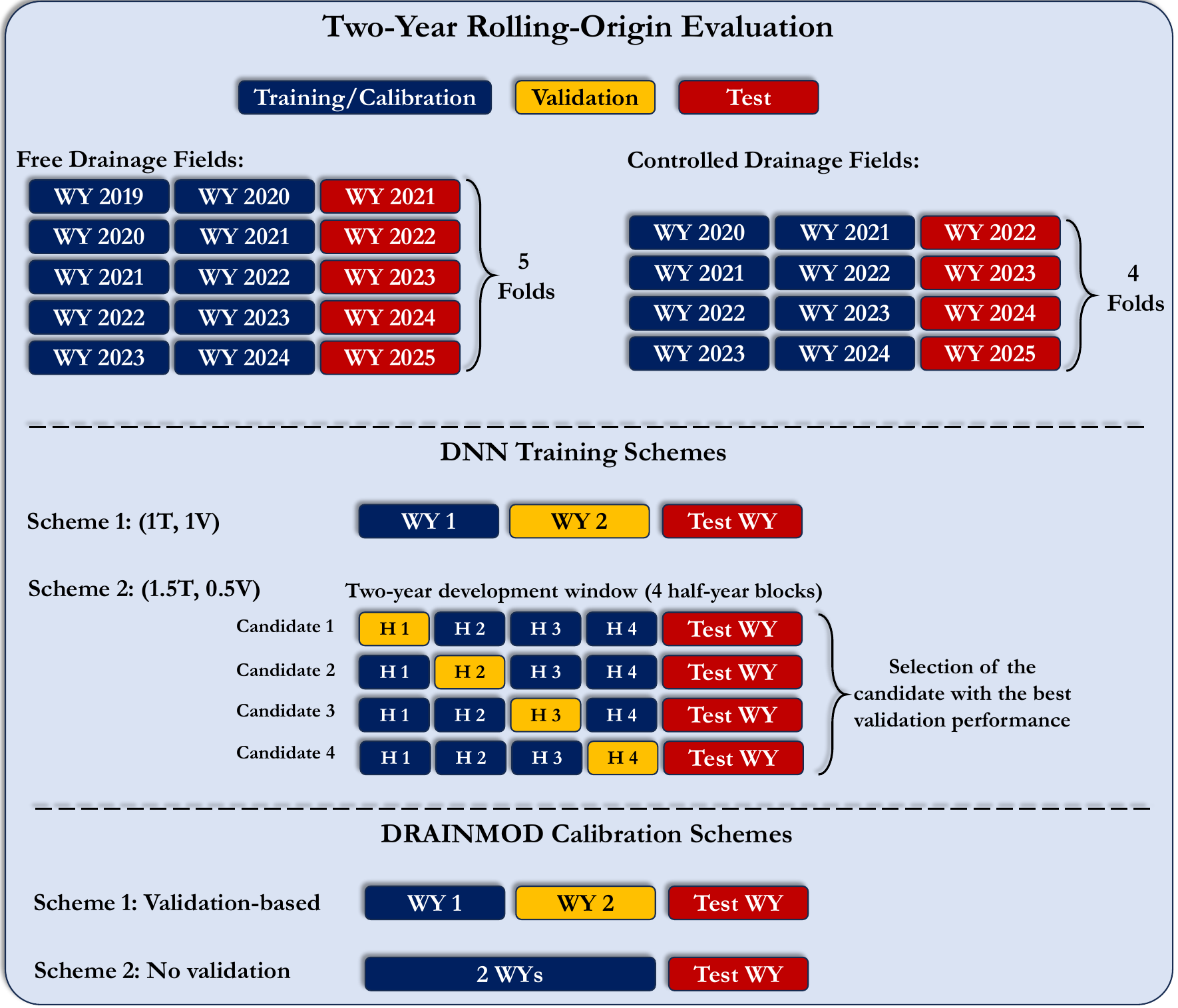}
\caption[Two-year rolling-origin evaluation and model-development schemes used\ldots]{Two-year rolling-origin evaluation and model-development schemes used under limited field-data availability. For each test water year (WY), the two preceding WYs formed the model-development window and the following WY was retained as the independent test period. For the deep neural network (DNN), the 1T--1V scheme used one WY for training and one WY for validation, whereas the 1.5T--0.5V scheme used 1.5 years for training and a rotating six-month validation block selected based on validation performance. For DRAINMOD, the validation-based scheme used one WY for calibration and one WY for validation, whereas the no-validation scheme used the full two-year development window for calibration.}
\label{sfig:two_year_evaluation}
\end{figure}

\newpage

\refstepcounter{section}
\label{ssec:direct_recursive}
\section*{Section \thesection. Direct and recursive DNN performance under weather-forecast uncertainty}
\addcontentsline{toc}{section}{\protect\numberline{Section~\thesection}Direct and recursive DNN performance under weather-forecast uncertainty}

\begin{figure}[H]
\centering
\includegraphics[width=\textwidth]{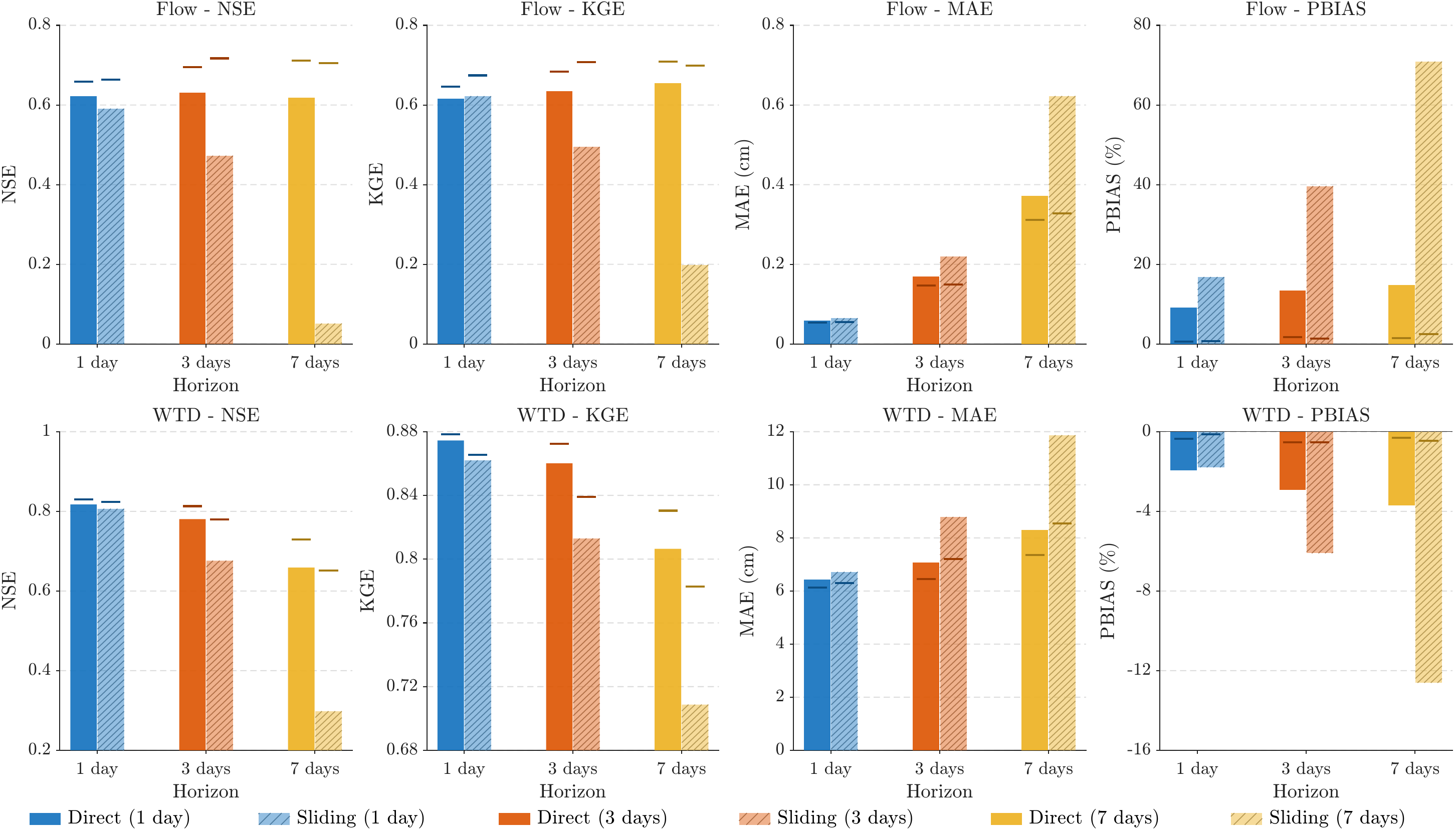}
\caption[Comparison between average performance of DNN's direct multi-horizon\ldots]{Comparison between average performance of DNN's direct multi-horizon and rolling one-step approaches for BFD field across prediction horizons. The lines over each bar represents model performance in ideal conditions whereas the bars represent performance with noise in weather forecast inputs.}
\label{sfig:bfd_direct_recursive}
\end{figure}

\begin{figure}[H]
\centering
\includegraphics[width=\textwidth]{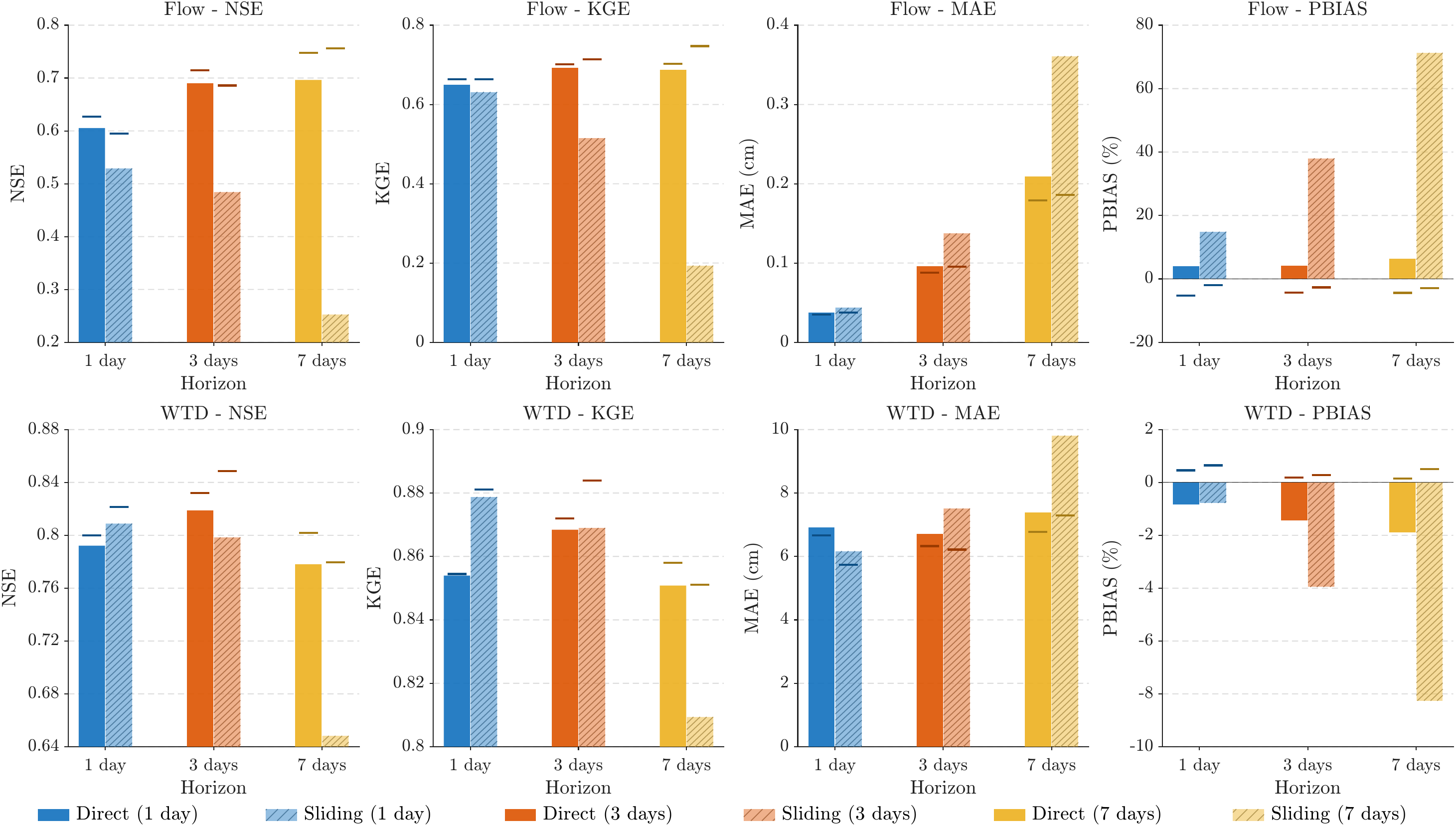}
\caption[Comparison between average performance of DNN's direct multi-horizon\ldots]{Comparison between average performance of DNN's direct multi-horizon and rolling one-step approaches for BCD field across prediction horizons. The lines over each bar represents model performance in ideal conditions whereas the bars represent performance with noise in weather forecast inputs.}
\label{sfig:bcd_direct_recursive}
\end{figure}

\begin{figure}[H]
\centering
\includegraphics[width=\textwidth]{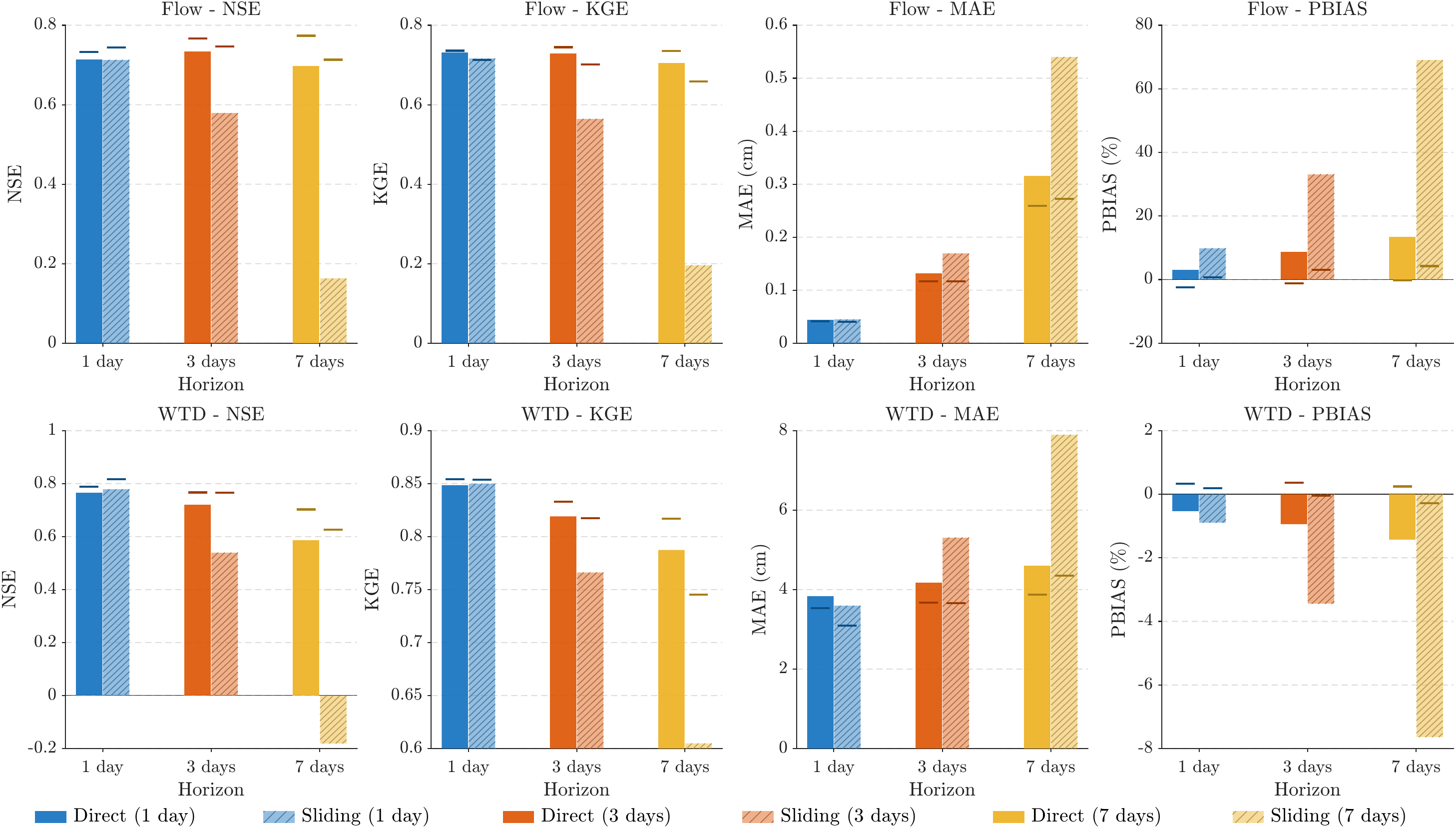}
\caption[Comparison between average performance of DNN's direct multi-horizon\ldots]{Comparison between average performance of DNN's direct multi-horizon and rolling one-step approaches for PFD field across prediction horizons. The lines over each bar represents model performance in ideal conditions whereas the bars represent performance with noise in weather forecast inputs.}
\label{sfig:pfd_direct_recursive}
\end{figure}

\begin{figure}[H]
\centering
\includegraphics[width=\textwidth]{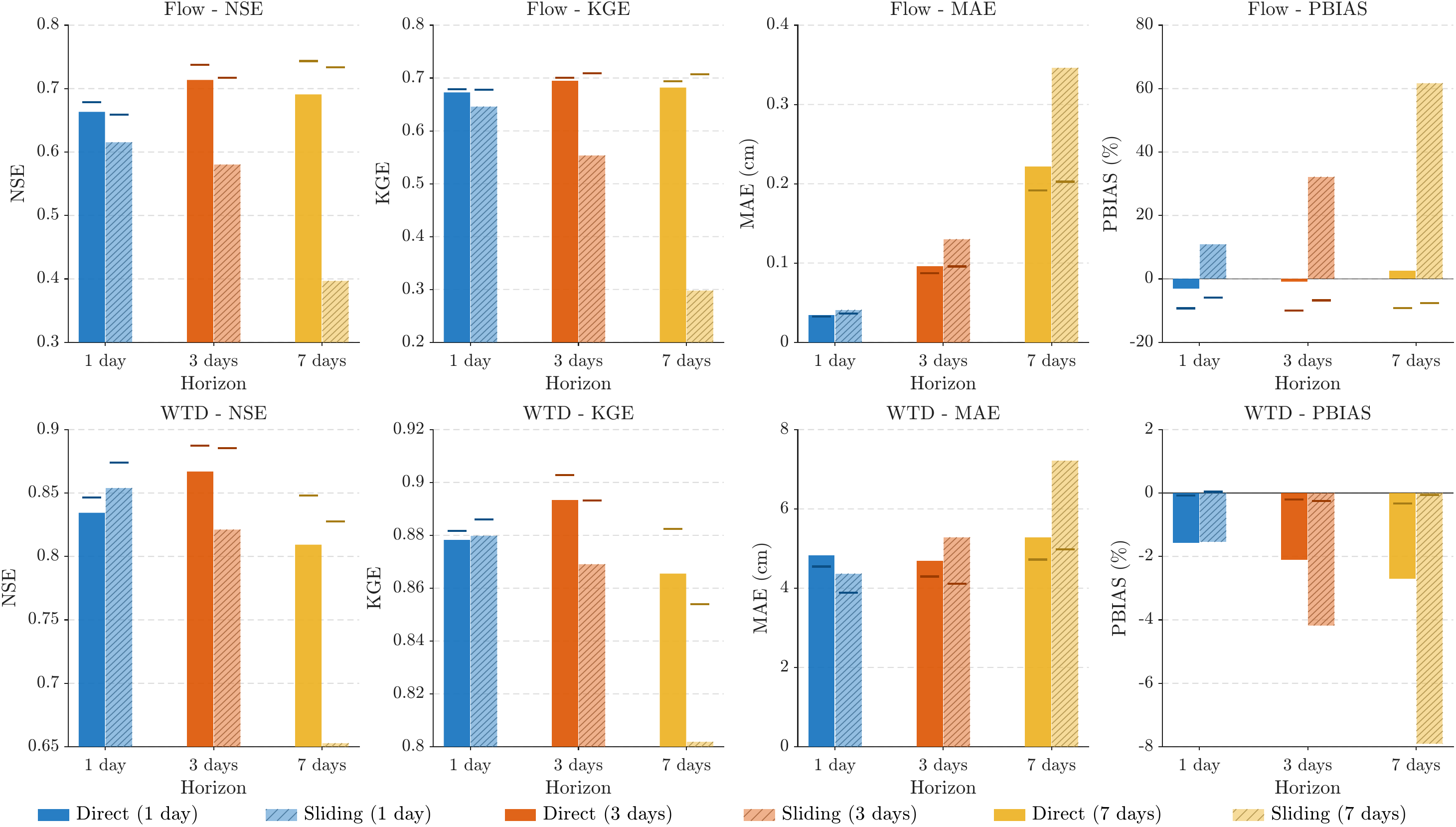}
\caption[Comparison between average performance of DNN's direct multi-horizon\ldots]{Comparison between average performance of DNN's direct multi-horizon and rolling one-step approaches for PCD field across prediction horizons. The lines over each bar represents model performance in ideal conditions whereas the bars represent performance with noise in weather forecast inputs.}
\label{sfig:pcd_direct_recursive}
\end{figure}

\newpage

\refstepcounter{section}
\label{ssec:noise_training}
\section*{Section \thesection. Effect of noise-augmented training under weather-forecast uncertainty}
\addcontentsline{toc}{section}{\protect\numberline{Section~\thesection}Effect of noise-augmented training under weather-forecast uncertainty}

\begin{figure}[H]
    \centering
    \includegraphics[width=\textwidth]{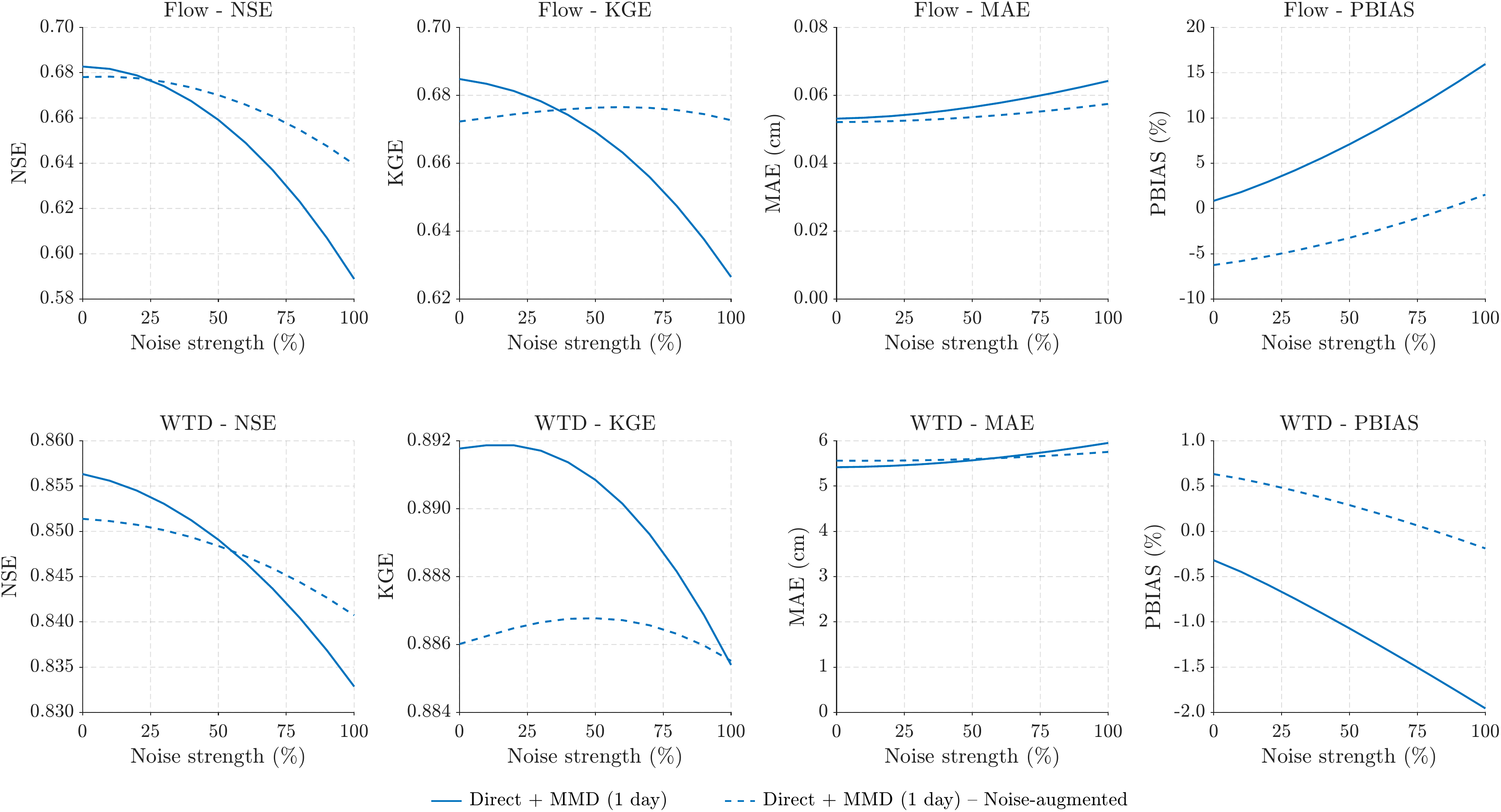}
    \caption[Sensitivity of the Direct model regularized with MMD to increasing\ldots]{Sensitivity of the Direct model regularized with MMD to increasing input noise strength for flow and water-table-depth (WTD) prediction at the BFD field for the 1-day forecast horizon, comparing standard and noise-augmented training.}
    \label{sfig:bfd_noise_train_1d}
\end{figure}

\begin{figure}[H]
    \centering
    \includegraphics[width=\textwidth]{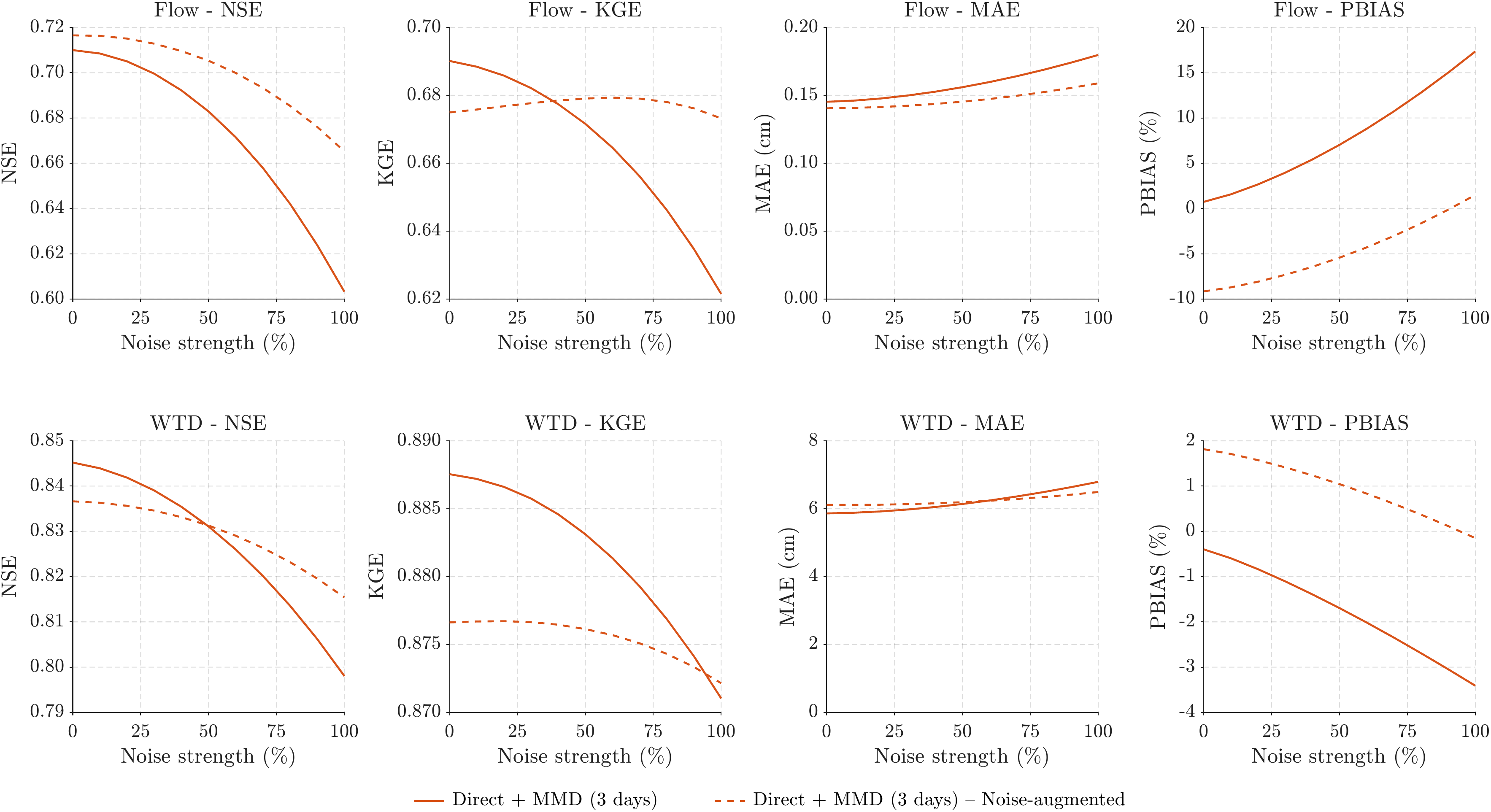}
    \caption[Sensitivity of the Direct model regularized with MMD to increasing\ldots]{Sensitivity of the Direct model regularized with MMD to increasing input noise strength for flow and water-table-depth (WTD) prediction at the BFD field for the 3-day forecast horizon, comparing standard and noise-augmented training.}
    \label{sfig:bfd_noise_train_3d}
\end{figure}

\begin{figure}[H]
    \centering
    \includegraphics[width=\textwidth]{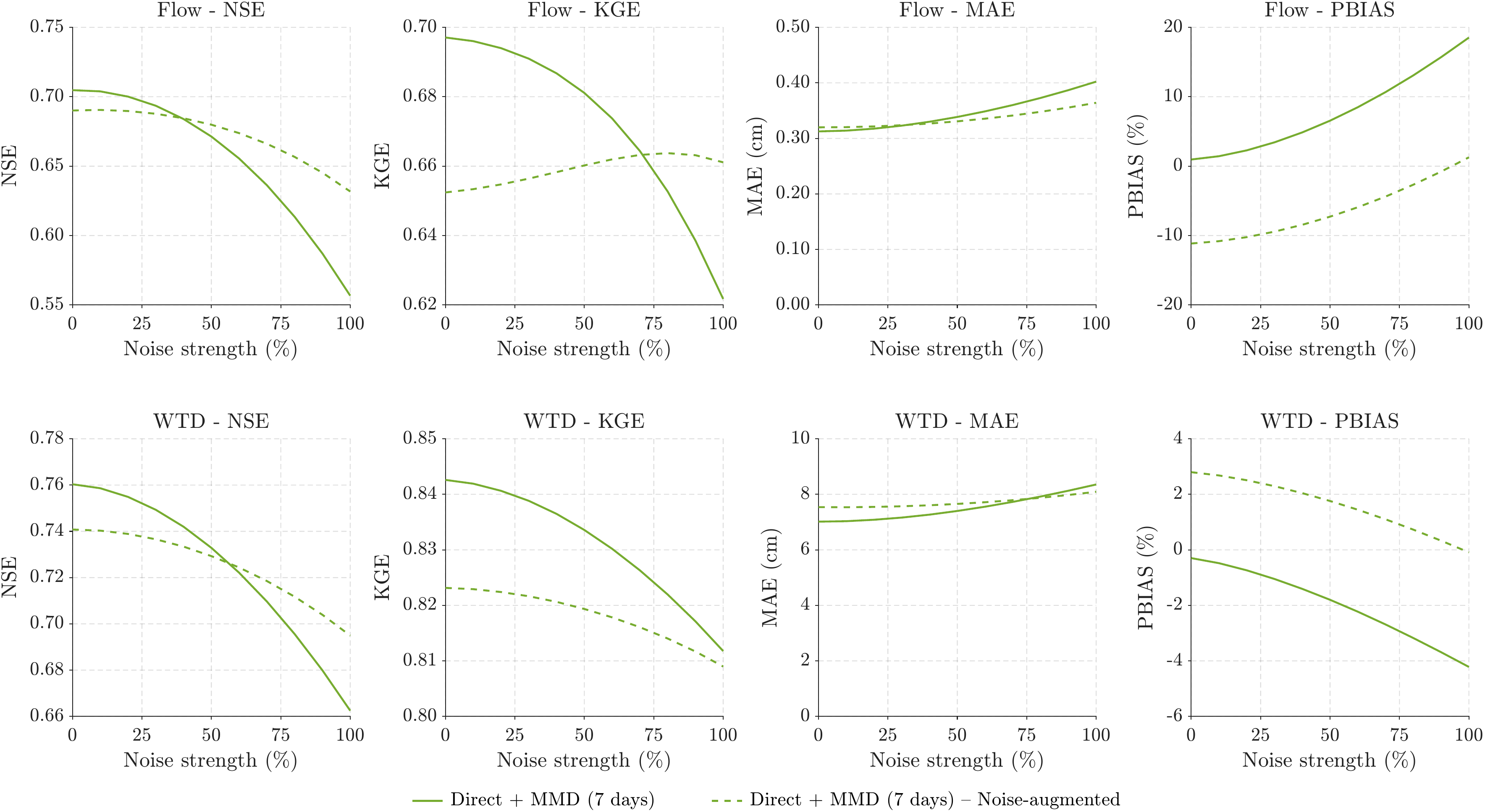}
    \caption[Sensitivity of the Direct model regularized with MMD to increasing\ldots]{Sensitivity of the Direct model regularized with MMD to increasing input noise strength for flow and water-table-depth (WTD) prediction at the BFD field for the 7-day forecast horizon, comparing standard and noise-augmented training.}
    \label{sfig:bfd_noise_train_7d}
\end{figure}

\begin{figure}[H]
    \centering
    \includegraphics[width=\textwidth]{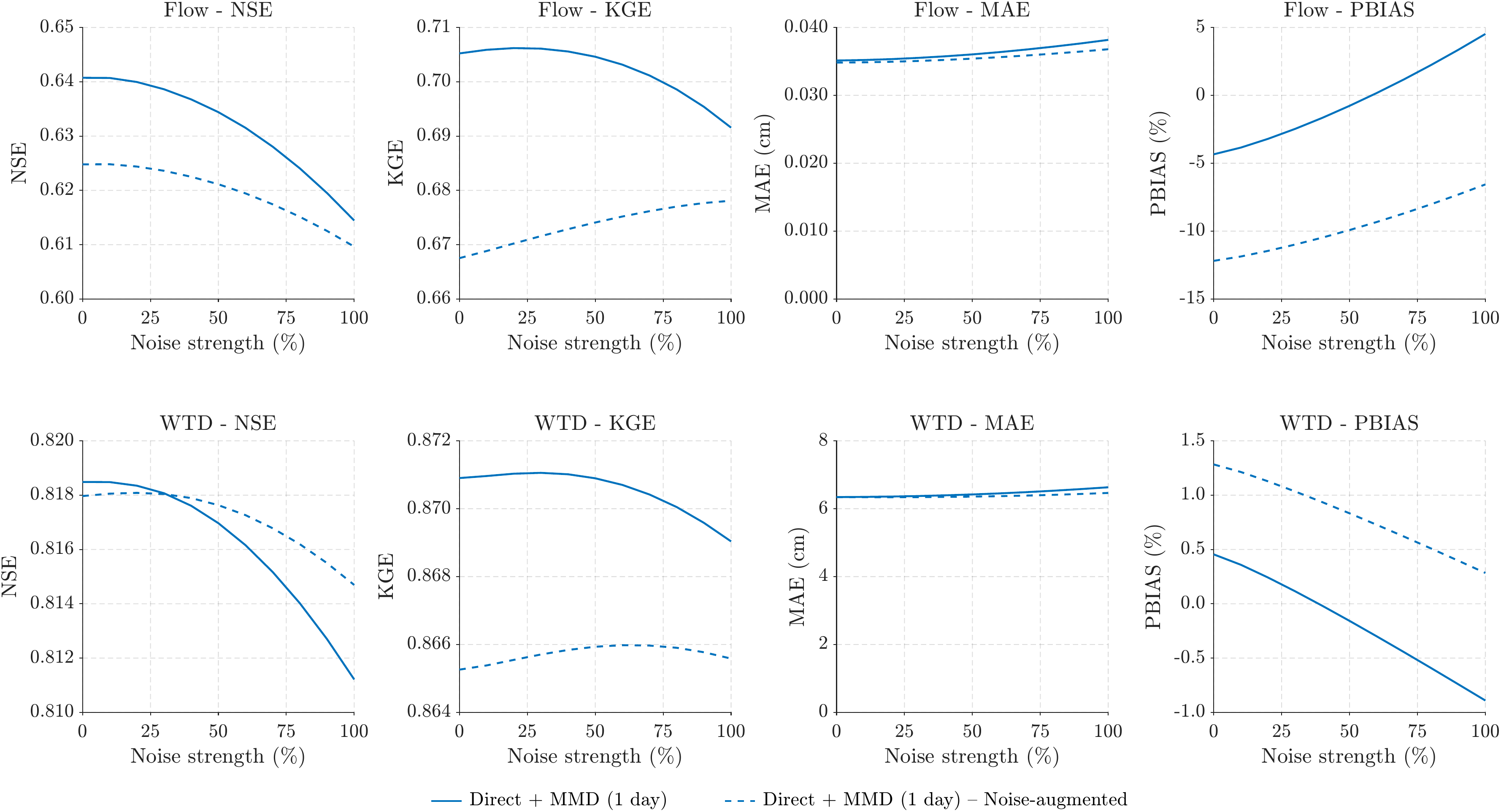}
    \caption[Sensitivity of the Direct model regularized with MMD to increasing\ldots]{Sensitivity of the Direct model regularized with MMD to increasing input noise strength for flow and water-table-depth (WTD) prediction at the BCD field for the 1-day forecast horizon, comparing standard and noise-augmented training.}
    \label{sfig:bcd_noise_train_1d}
\end{figure}

\begin{figure}[H]
    \centering
    \includegraphics[width=\textwidth]{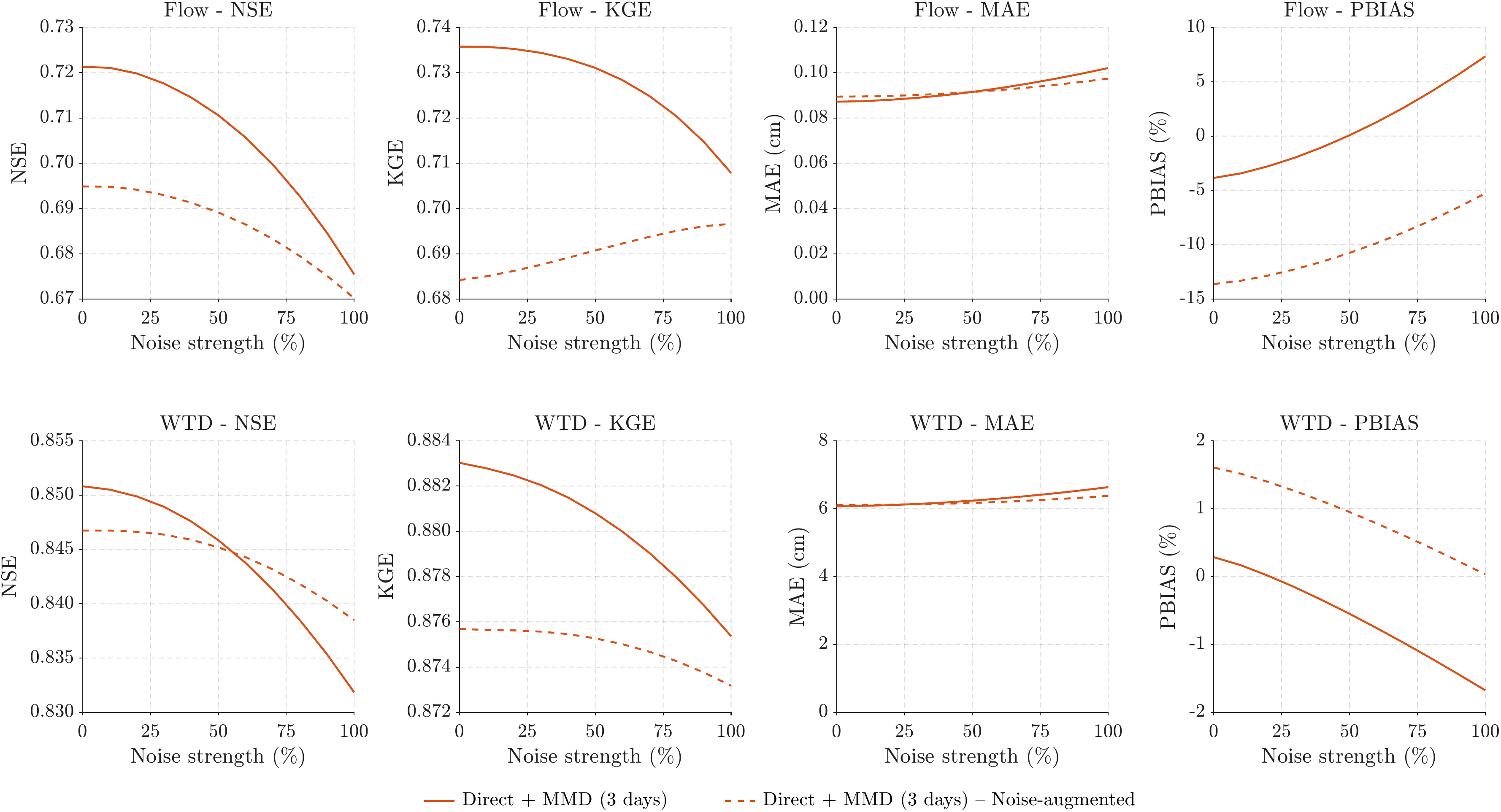}
    \caption[Sensitivity of the Direct model regularized with MMD to increasing\ldots]{Sensitivity of the Direct model regularized with MMD to increasing input noise strength for flow and water-table-depth (WTD) prediction at the BCD field for the 3-day forecast horizon, comparing standard and noise-augmented training.}
    \label{sfig:bcd_noise_train_3d}
\end{figure}

\begin{figure}[H]
    \centering
    \includegraphics[width=\textwidth]{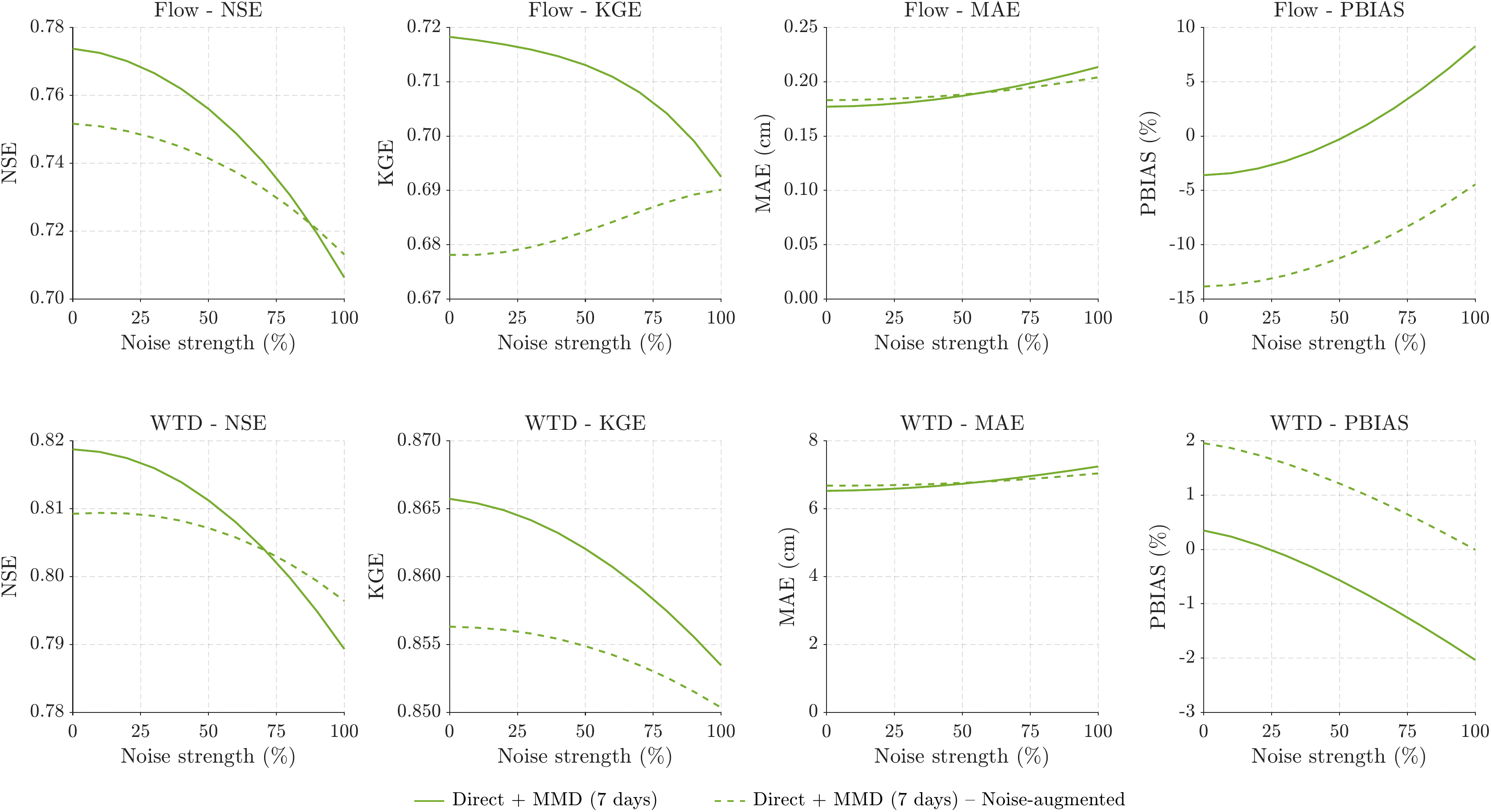}
    \caption[Sensitivity of the Direct model regularized with MMD to increasing\ldots]{Sensitivity of the Direct model regularized with MMD to increasing input noise strength for flow and water-table-depth (WTD) prediction at the BCD field for the 7-day forecast horizon, comparing standard and noise-augmented training.}
    \label{sfig:bcd_noise_train_7d}
\end{figure}

\begin{figure}[H]
    \centering
    \includegraphics[width=\textwidth]{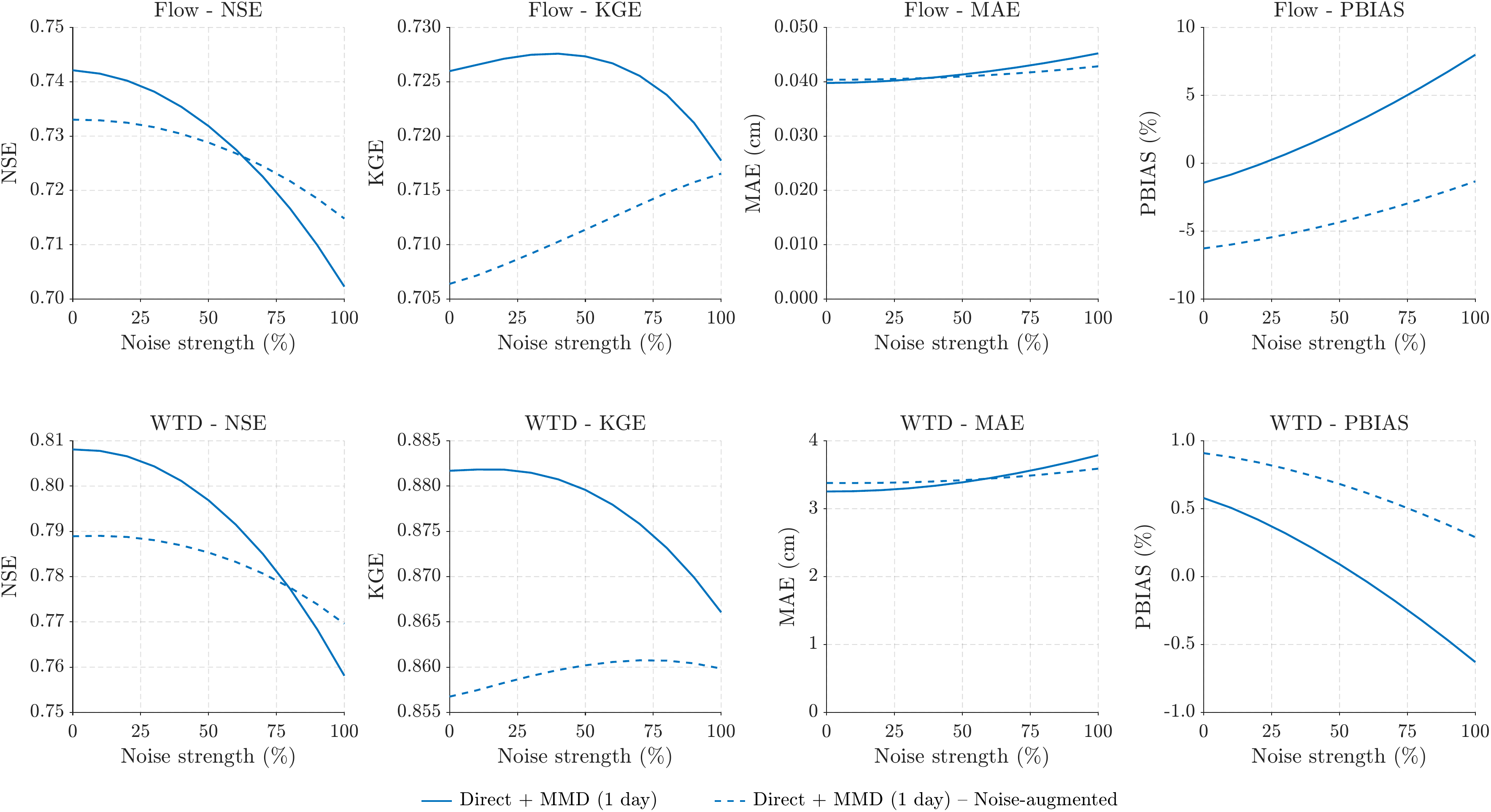}
    \caption[Sensitivity of the Direct model regularized with MMD to increasing\ldots]{Sensitivity of the Direct model regularized with MMD to increasing input noise strength for flow and water-table-depth (WTD) prediction at the PFD field for the 1-day forecast horizon, comparing standard and noise-augmented training.}
    \label{sfig:pfd_noise_train_1d}
\end{figure}

\begin{figure}[H]
    \centering
    \includegraphics[width=\textwidth]{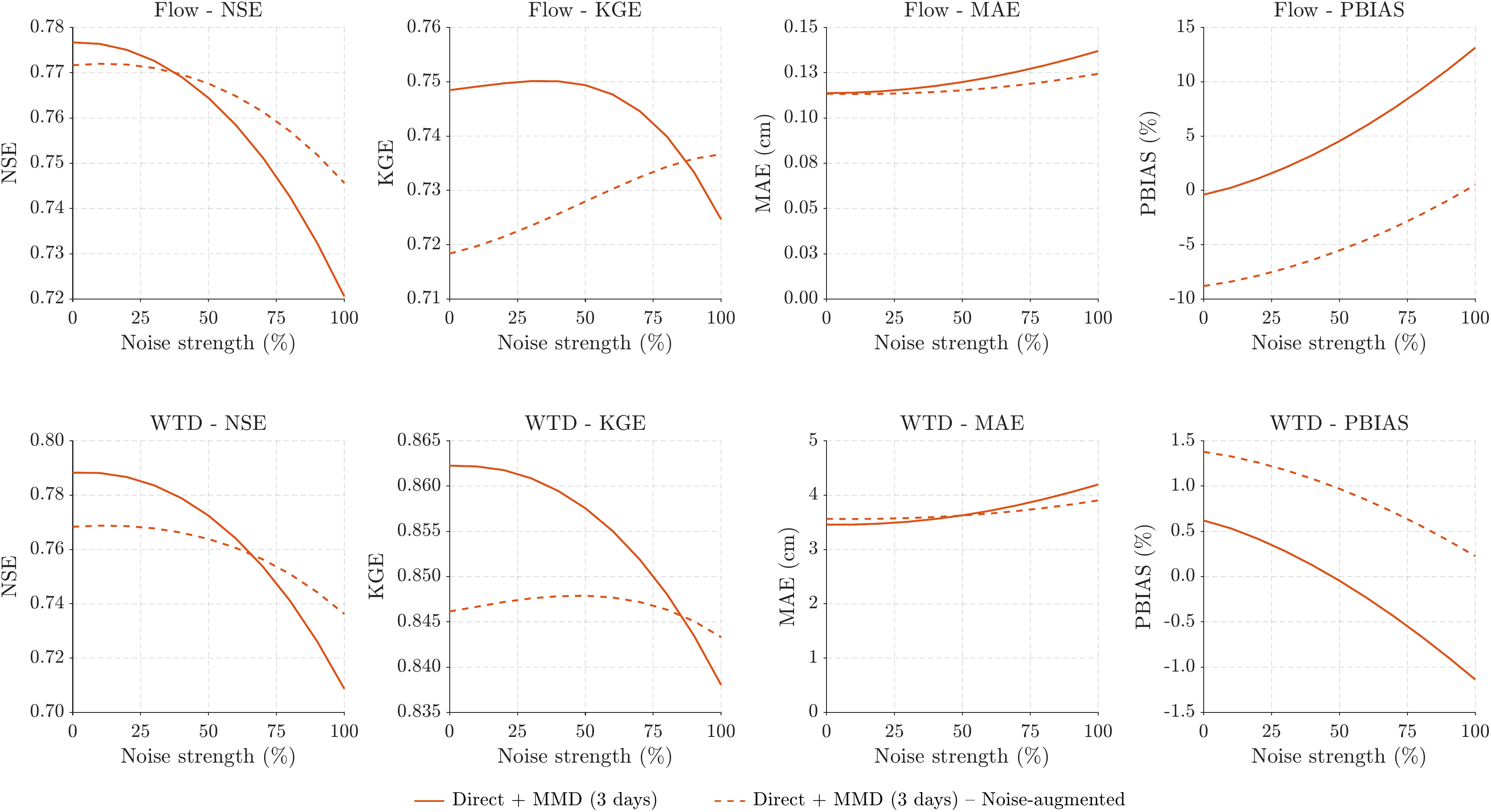}
    \caption[Sensitivity of the Direct model regularized with MMD to increasing\ldots]{Sensitivity of the Direct model regularized with MMD to increasing input noise strength for flow and water-table-depth (WTD) prediction at the PFD field for the 3-day forecast horizon, comparing standard and noise-augmented training.}
    \label{sfig:pfd_noise_train_3d}
\end{figure}

\begin{figure}[H]
    \centering
    \includegraphics[width=\textwidth]{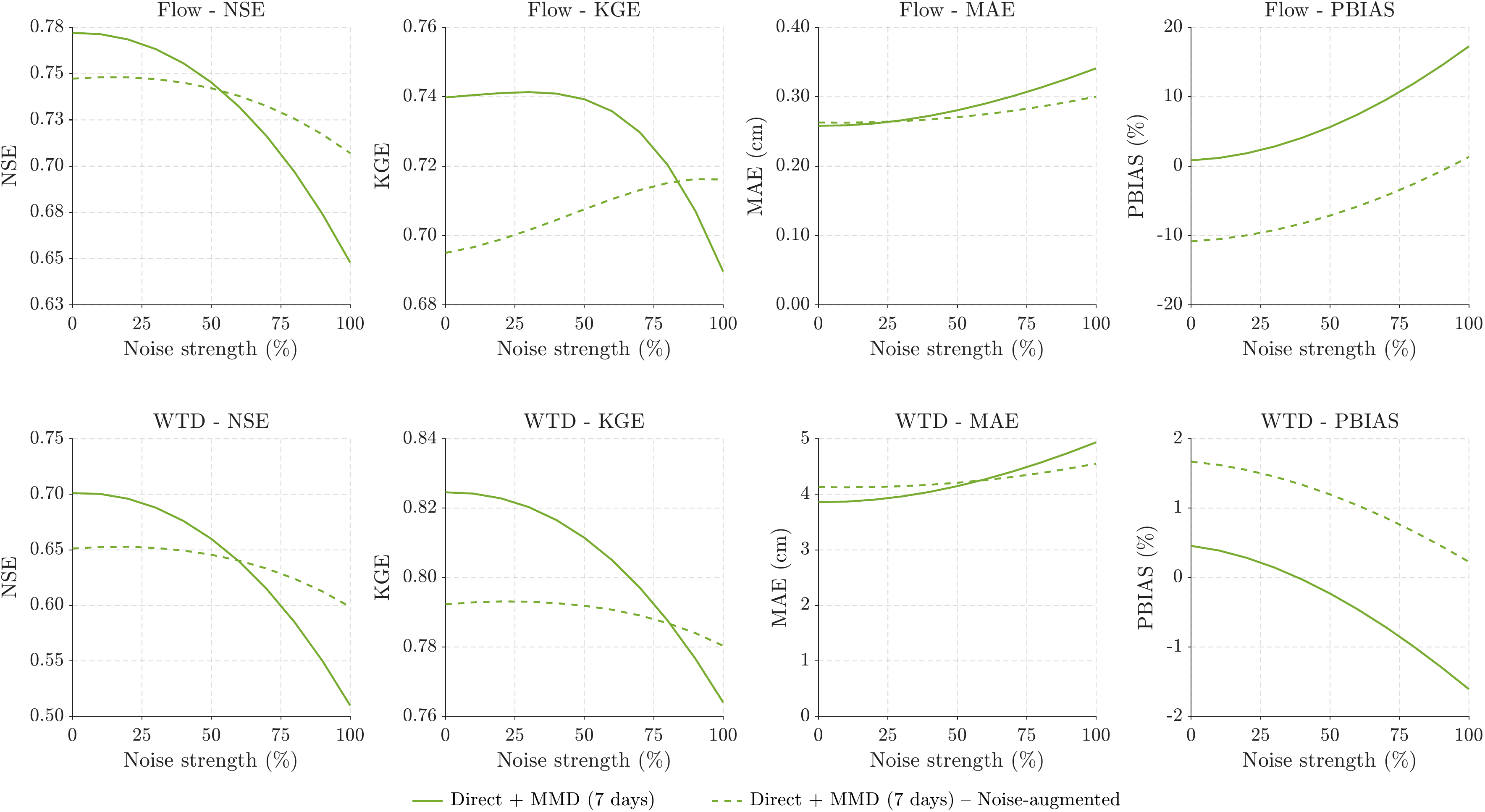}
    \caption[Sensitivity of the Direct model regularized with MMD to increasing\ldots]{Sensitivity of the Direct model regularized with MMD to increasing input noise strength for flow and water-table-depth (WTD) prediction at the PFD field for the 7-day forecast horizon, comparing standard and noise-augmented training.}
    \label{sfig:pfd_noise_train_7d}
\end{figure}

\begin{figure}[H]
    \centering
    \includegraphics[width=\textwidth]{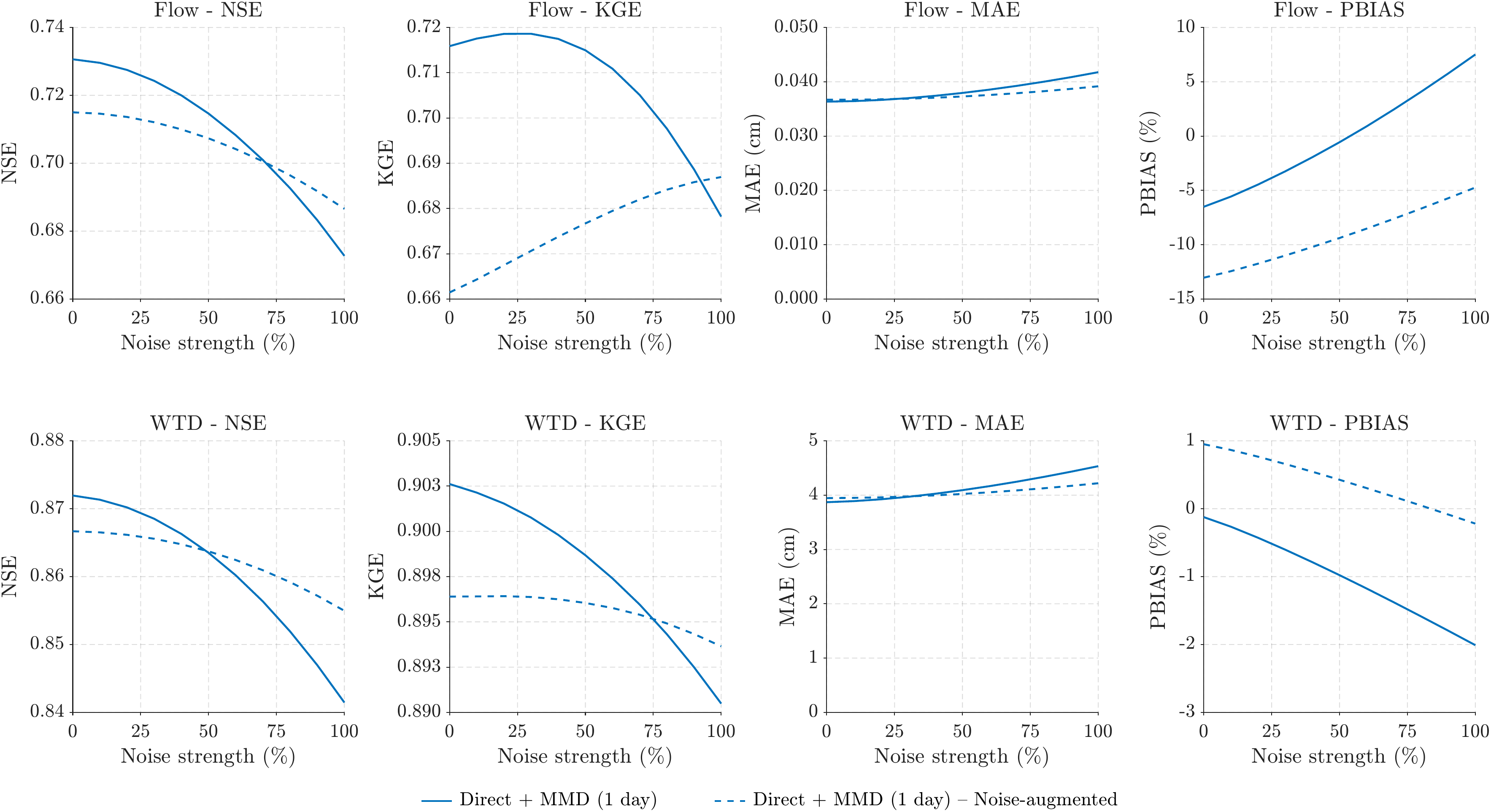}
    \caption[Sensitivity of the Direct model regularized with MMD to increasing\ldots]{Sensitivity of the Direct model regularized with MMD to increasing input noise strength for flow and water-table-depth (WTD) prediction at the PCD field for the 1-day forecast horizon, comparing standard and noise-augmented training.}
    \label{sfig:pcd_noise_train_1d}
\end{figure}

\begin{figure}[H]
    \centering
    \includegraphics[width=\textwidth]{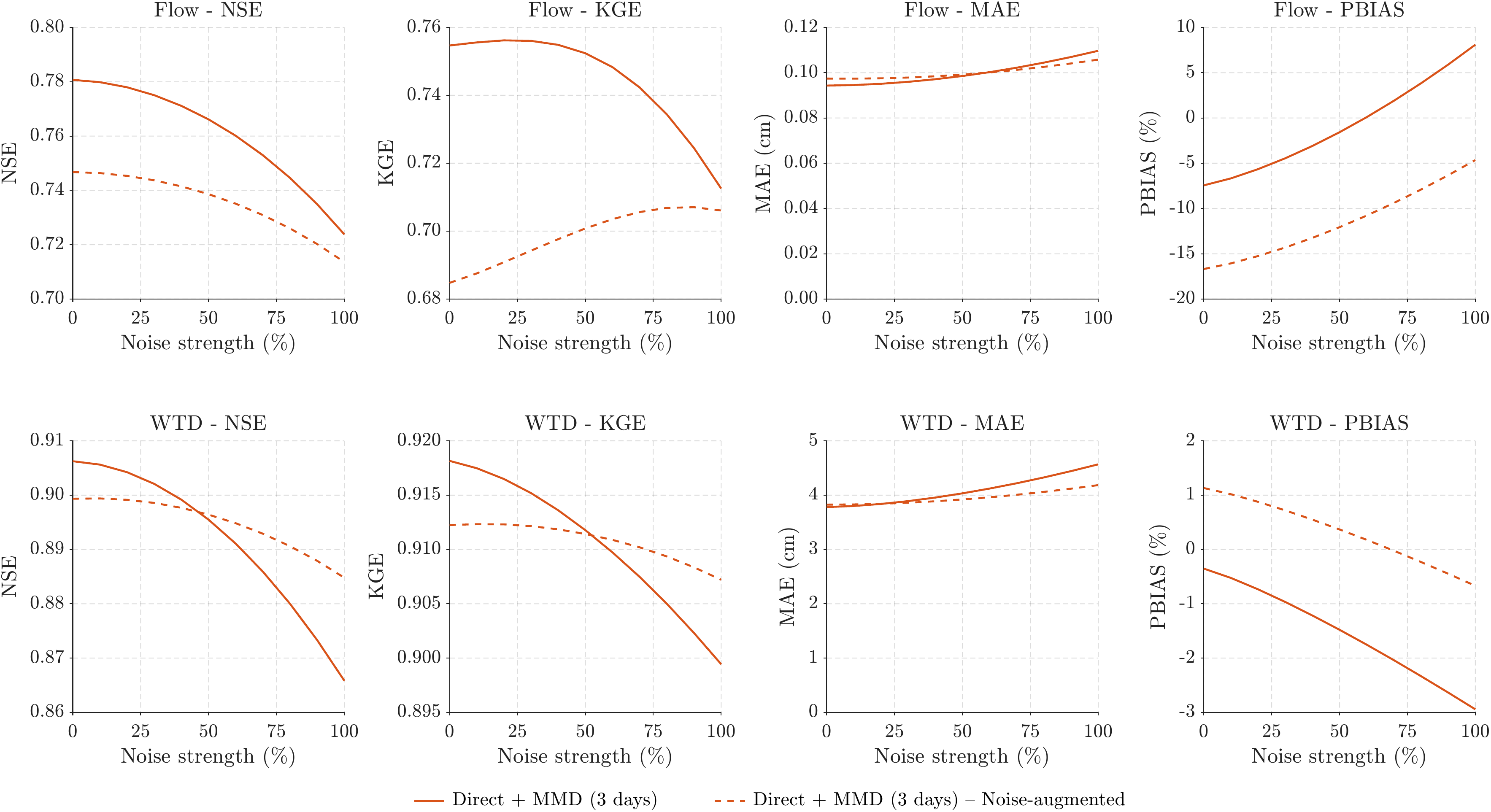}
    \caption[Sensitivity of the Direct model regularized with MMD to increasing\ldots]{Sensitivity of the Direct model regularized with MMD to increasing input noise strength for flow and water-table-depth (WTD) prediction at the PCD field for the 3-day forecast horizon, comparing standard and noise-augmented training.}
    \label{sfig:pcd_noise_train_3d}
\end{figure}

\begin{figure}[H]
    \centering
    \includegraphics[width=\textwidth]{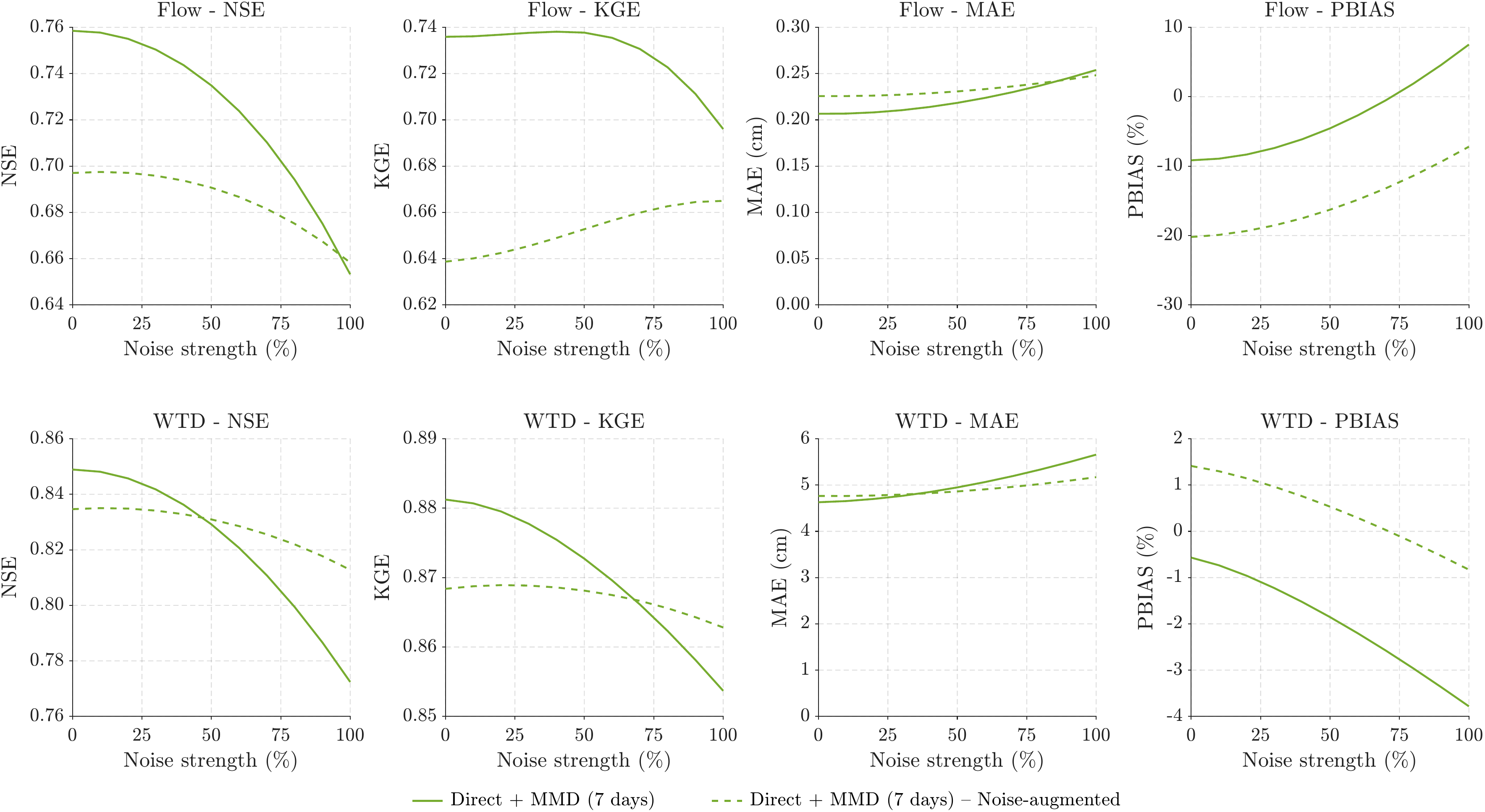}
    \caption[Sensitivity of the Direct model regularized with MMD to increasing\ldots]{Sensitivity of the Direct model regularized with MMD to increasing input noise strength for flow and water-table-depth (WTD) prediction at the PCD field for the 7-day forecast horizon, comparing standard and noise-augmented training.}
    \label{sfig:pcd_noise_train_7d}
\end{figure}